\documentclass[lettersize,journal]{IEEEtran}
\usepackage{amsmath,amsfonts}
\usepackage{algorithmic}
\usepackage{algorithm}
\usepackage{array}
\usepackage[caption=false,font=normalsize,labelfont=sf,textfont=sf]{subfig}
\usepackage{textcomp}
\usepackage{stfloats}
\usepackage{url}
\usepackage{verbatim}
\usepackage{graphicx}
\usepackage{cite}
\usepackage{tabularx}
\usepackage{booktabs}
\usepackage{multirow}
\usepackage[table]{xcolor}
\usepackage[colorlinks=true,linkcolor=blue,citecolor=blue,urlcolor=blue]{hyperref}
\usepackage[nameinlink,noabbrev]{cleveref}

\newcommand{\best}[1]{\textbf{#1}}
\newcommand{\second}[1]{\underline{#1}}
\newcommand{\rot}[1]{\rotatebox[origin=c]{90}{#1}}

\usepackage{microtype}
\usepackage{graphicx}
\usepackage{rotating}
\usepackage{xcolor}
\definecolor{tab_others}{RGB}{225, 235, 246}
\definecolor{tab_ours}{RGB}{240, 240, 240}
\definecolor{mygreen}{RGB}{0,90,0}
\definecolor{myyellow}{RGB}{208,158,0}
\usepackage{amsmath}
\usepackage{amssymb}
\usepackage{mathtools}
\usepackage{amsthm}
\usepackage{diagbox}
\usepackage{graphicx}

\usepackage{algorithm}
\usepackage{makecell}
\usepackage[mathscr]{eucal}
\usepackage{float}   
\usepackage{ragged2e} 
\usepackage{bbm}
\usepackage{bm}
\usepackage{orcidlink}
\usepackage{tikz}
\usepackage{mathrsfs}
\usepackage{dsfont}
\usepackage{graphicx}
\usepackage{multirow}

\definecolor{cvprblue}{RGB}{232, 241, 250}
\definecolor{cvprgreen}{RGB}{238, 250, 242}
\definecolor{cvprgold}{RGB}{255, 248, 220}
\definecolor{lightgreen}{RGB}{227, 239, 219}
\definecolor{cvprpurple}{RGB}{237, 234, 252}

\definecolor{cvprgray}{RGB}{235, 235, 235}
\definecolor{lightblue}{RGB}{240, 246, 255}

\usepackage[table]{xcolor}

\definecolor{oursM}{RGB}{246,250,255}
\definecolor{oursMF}{RGB}{241,242,255}
\definecolor{oursMH}{RGB}{233,242,250}

\providecommand{\oursm}[1]{}
\renewcommand{\oursm}[1]{\cellcolor{oursM}#1}

\providecommand{\oursmf}[1]{}
\renewcommand{\oursmf}[1]{\cellcolor{oursMF}#1}

\providecommand{\ourmh}[1]{}
\renewcommand{\ourmh}[1]{\cellcolor{oursMH}#1}

\providecommand{\rowoursm}{}
\renewcommand{\rowoursm}{\rowcolor{oursM}}

\providecommand{\rowoursmf}{}
\renewcommand{\rowoursmf}{\rowcolor{oursMF}}

\colorlet{oursMabl}{oursM}
\colorlet{oursMFabl}{oursMF}

\providecommand{\rowoursmfabl}{}
\renewcommand{\rowoursmfabl}{\rowcolor{oursMFabl}}

\providecommand{\synacellm}[1]{}
\renewcommand{\synacellm}[1]{\cellcolor{oursM}#1}

\providecommand{\synacellmf}[1]{}
\renewcommand{\synacellmf}[1]{\cellcolor{oursMF}#1}

\providecommand{\oursc}[1]{}
\renewcommand{\oursc}[1]{\cellcolor{gray!1}#1}

\colorlet{oursMabl}{oursM}
\colorlet{oursMFabl}{oursMF}

\providecommand{\rowoursmfabl}{}
\renewcommand{\rowoursmfabl}{\rowcolor{oursMFabl}}

\providecommand{\synacellm}[1]{}
\renewcommand{\synacellm}[1]{\cellcolor{oursM}#1}

\providecommand{\synacellmf}[1]{}
\renewcommand{\synacellmf}[1]{\cellcolor{oursMF}#1}

\usepackage{pifont}
\newcommand{\cmark}{\ding{51}}

\usepackage{etoolbox}

\newcommand{\metricbox}[1]{%
  \ifstrequal{#1}{--}
    {\makebox[1.74em][c]{--}}
    {\makebox[1.74em][r]{#1}}%
}

\newcommand{\metricsep}{\hspace{0.25em}/\hspace{0.25em}}

\newcommand{\rvals}[4]{%
\begingroup\renewcommand{\arraystretch}{0.70}%
\begin{tabular}{@{}r@{\metricsep}r@{\metricsep}r@{\metricsep}r@{}}
\metricbox{#1} & \metricbox{#2} & \metricbox{#3} & \metricbox{#4}
\end{tabular}%
\endgroup}

\newcommand{\tvals}[3]{%
\begingroup\renewcommand{\arraystretch}{0.70}%
\begin{tabular}{@{}r@{\metricsep}r@{\metricsep}r@{}}
\metricbox{#1} & \metricbox{#2} & \metricbox{#3}
\end{tabular}%
\endgroup}

\newcommand{\vsep}{\hspace{1.4pt}\vrule width 0.35pt\hspace{1.4pt}}

\definecolor{FSOneFill}{HTML}{F6E3A1}
\definecolor{FSOneEdge}{HTML}{A97A12}
\definecolor{FSMultiFill}{HTML}{F2C1B0}
\definecolor{FSMultiEdge}{HTML}{B4553D}
\definecolor{ZSOVRFill}{HTML}{BFE4E8}
\definecolor{ZSOVREdge}{HTML}{3F858E}
\definecolor{ZSCrossFill}{HTML}{CEC9EA}
\definecolor{ZSCrossEdge}{HTML}{655E9F}

\newlength{\AccessBadgeSize}
\newlength{\MethodBadgeGap}
\newlength{\InterBadgeGap}
\usepackage{tabularx}

\newcolumntype{R}{>{\hsize=1.22\hsize\centering\arraybackslash}X}
\newcolumntype{T}{>{\hsize=.89\hsize\centering\arraybackslash}X}

\usepackage{tabularx}
\newcolumntype{Y}{>{\centering\arraybackslash}X}

\def\BibTeX{{\rm B\kern-.05em{\sc i\kern-.025em b}\kern-.08em
    T\kern-.1667em\lower.7ex\hbox{E}\kern-.125emX}}
\usepackage{balance}
\begin{document}

\title{Generalized Multimodal Industrial Anomaly Detection}

\author{
Zhe Zhang\hspace{-1.2mm}$^{~\orcidlink{0009-0000-0298-5497}}$, Mingxiu Cai\hspace{-1.2mm}$^{~\orcidlink{0000-0003-2769-1916}}$, Gaochang Wu\hspace{-1.2mm}$^{~\orcidlink{0000-0002-5149-2995}}$,~\IEEEmembership{Member,~IEEE}, Jing Zhang\hspace{-1.0mm}$^{~\orcidlink{0000-0001-6595-7661}}$,~\IEEEmembership{Senior Member,~IEEE}, \\ Dacheng~Tao\hspace{-1.0mm}$^{~\orcidlink{0000-0001-7225-5449}}$,~\IEEEmembership{Fellow,~IEEE}, Tianyou Chai\hspace{-1.2mm}$^{~\orcidlink{0000-0002-4623-1483}}$,~\IEEEmembership{Life Fellow,~IEEE}, Xiatian Zhu\hspace{-1.2mm}$^{~\orcidlink{0000-0002-9284-2955}}$
\thanks{
\IEEEcompsocthanksitem This work was supported in part by the Research Program of the Liaoning Liaohe Laboratory under Grant LLL23ZZ-05-01, in part by the Major Program of the National Natural Science Foundation of China under Grant 61991404.
\IEEEcompsocthanksitem Zhe Zhang, Mingxiu Cai, Gaochang Wu, and Tianyou Chai are with the State Key Laboratory of Synthetical Automation for Process Industries, Northeastern University, Shenyang, China. Email: zhangzhe17@stumail.neu.edu.cn, 2410285@stu.neu.edu.cn, wugc@mail.neu.edu.cn, tychai@mail.neu.edu.cn.
 \IEEEcompsocthanksitem Jing Zhang is with the School of Computer Science, Wuhan University, China. E-mail: jingzhang.cv@gmail.com.
  \IEEEcompsocthanksitem Dacheng Tao is with the College of Computing \& Data Science, Nanyang Technological University, Singapore. E-mail: dacheng.tao@gmail.com.
 \IEEEcompsocthanksitem Xiatian Zhu is with the Surrey Institute for People-Centred Artificial Intelligence, and the Centre for Vision, Speech and Signal Processing, University of Surrey, Guildford, UK. E-mail: Eddy.zhuxt@gmail.com.
 \IEEEcompsocthanksitem Corresponding authors: Gaochang Wu and Tianyou Chai.
}
}

\markboth{Journal of \LaTeX\ Class Files,~Vol.~14, No.~8, December~2026}%
{Shell \MakeLowercase{\textit{et al.}}: A Sample Article Using IEEEtran.cls for IEEE Journals}

\maketitle

\begin{abstract}
Multimodal industrial anomaly detection (MIAD) aims to detect
and localize subtle defects from sensor inputs (e.g., RGB images (R), point clouds (P)), and/or text descriptions (T).
Despite great advances, a couple of limitations remain:
(1) Separate investigation of individual problem settings (e.g., distinct inputs), leading to minimal knowledge transfer and sharing of technical insights in between. 
(2) Limited study of generalizable detectors able to tackle varying settings all together.
In response, we put forward the 
\textit{generalized MIAD} task, a unified perspective characterized by (1) maximizing the joint use of whatever data are available for model training;
(2) maximizing the usability and harnessing of such a trained model across diverse deployment settings.
As the first attempt to address this,
we introduce \textit{GemiAD}, a generalized MIAD framework that
supports a variety of input configurations (e.g., R, P, R+P, R+T, R+P+T) in a single architecture.
This is made possible by learning per-modality representations and learning to aggregate
heterogeneous matching cues from whatever input modalities are in place end to end.
To enhance optimization, we generate synthetic anomalies spatially aligned across images and point clouds in the feature space of training data, and derive a modality dropout scheme.
Extensive experiments on two standard benchmarks, MVTec 3D-AD and Eyecandies, show that
GemiAD consistently outperforms state-of-the-art methods across a variety of input configurations and evaluation conditions (e.g., full-shot single-class and multiclass learning, zero-shot cross-class and cross-dataset transfer).
Code and models will be publicly available.

\end{abstract}


\section{Introduction}

\IEEEPARstart{I}{ndustrial} anomaly detection aims to identify defective
products and localize subtle defects where anomalous examples are scarce,
diverse, and often unavailable during training~\cite{survey0,survey1}.
Appearance, geometry, and semantics provide complementary cues:
RGB image-based methods detect changes in texture or
color~\cite{patchcore,uniad,dinomaly,pami1}, geometry-based methods
identify geometric deviations~\cite{btf,3dst,easynet,lsfa}, and text
descriptions provide semantic references for normal and abnormal states~\cite{clipsurvey}.
Existing multimodal industrial anomaly detection (MIAD) methods combine
RGB appearance with point-cloud geometry~\cite{m3dm,cfm,g2sf} or
text-derived semantic references~\cite{winclip,adaclip,anomalyclip}.
Both research lines seek to distinguish defects from normal variation.

\begin{figure}[!t]
\centering
\captionsetup[subfloat]{
  font=footnotesize,
  labelfont=rm,
  textfont=rm,
  skip=1pt,
  nearskip=0pt,
  farskip=0pt
}

\subfloat[Representative method coverage under generalized MIAD.]{%
  \includegraphics[width=\linewidth]{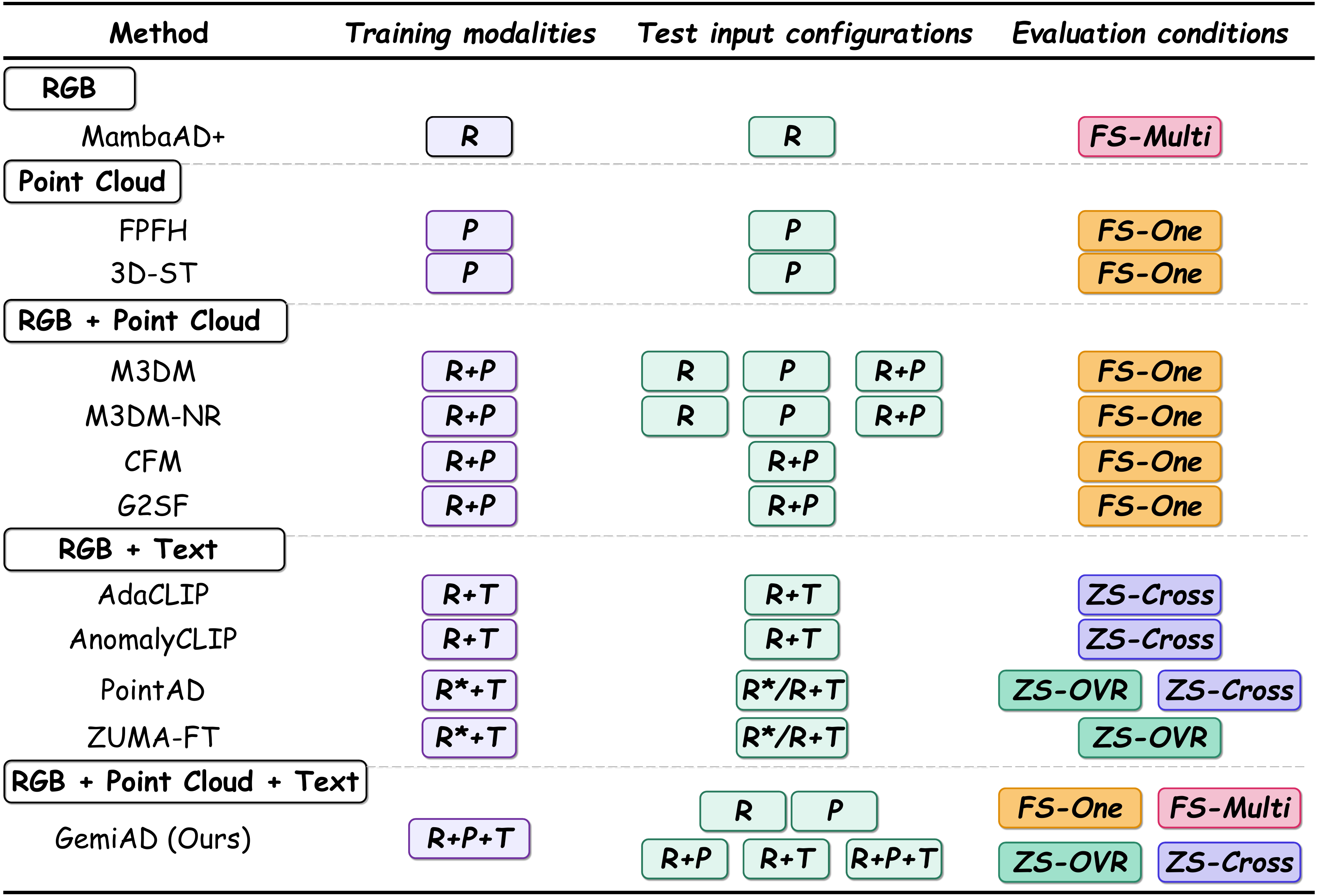}%
  \label{fig:fig1_methods_cls}}
\par\vspace{1mm}

\subfloat[Four data-availability settings considered under generalized MIAD.]{%
  \includegraphics[width=\linewidth]{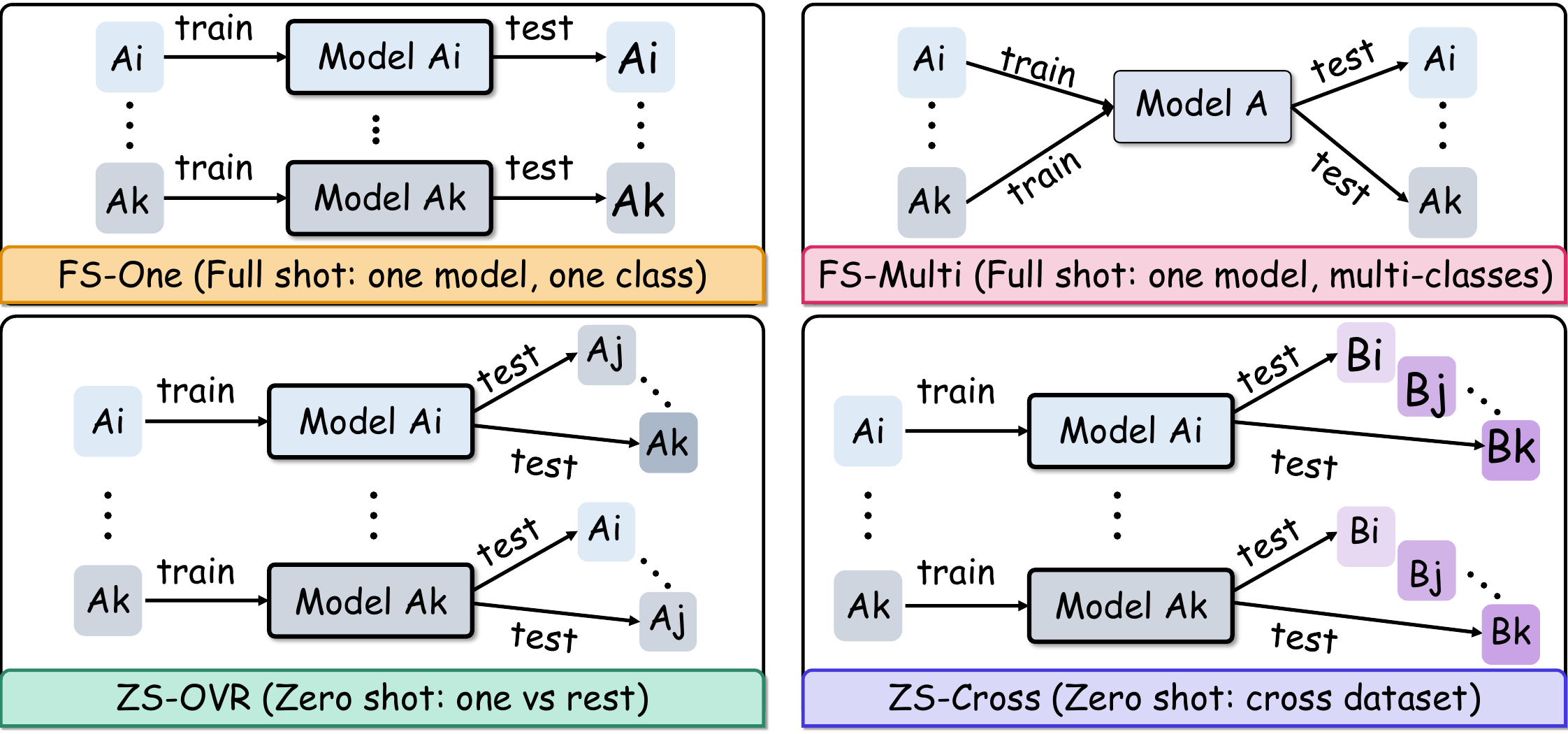}%
  \label{fig:fig1_teaser_shot}}

\caption{Generalized MIAD: method coverage and data availability.
(a) \(R/R^{*}\), \(P\), and \(T\) denote RGB images/2D point-cloud
renderings, native point clouds, and text references,
respectively. Each RPT-trained GemiAD model supports five
test-input configurations within its data-availability setting.
(b) The four settings specify the samples and references available
for model construction and the evaluation targets.
\(A/B\) denote datasets and \(i,j,k,\ldots\) object categories.}
\label{fig:generalized_miad}
\vspace{-3mm}
\end{figure}

Despite this common goal, RGB--Point and RGB--Text studies remain
largely separate across problem settings and evaluation
conditions~\cite{survey0,survey1,survey3}
(Fig.~\ref{fig:generalized_miad}), limiting insights into jointly
exploiting \textbf{appearance}, \textbf{geometry}, and \textbf{semantics}.
Unified frameworks that exploit \textit{richer training information}
across learning settings and support \textit{detector reuse}
with complete and reduced inputs remain largely underexplored.
For example, training may use paired RGB--Point observations and
text-derived semantics, while only RGB sensor observations are
available at deployment.
Restricting training to deployment-available modalities leaves
this additional information unused.
Although recent methods support single-input or incomplete-input
inference~\cite{pointad,zuma}, they operate under different training
and data-access assumptions.
Differences in training samples, reference access, and test inputs
consequently make \textit{modeling gains} difficult to distinguish from
differences in available information.
Together, these gaps limit the transfer of insights across settings
and hinder further progress in MIAD.

\begin{figure}[!t]
\centering
\includegraphics[width=0.48\textwidth]{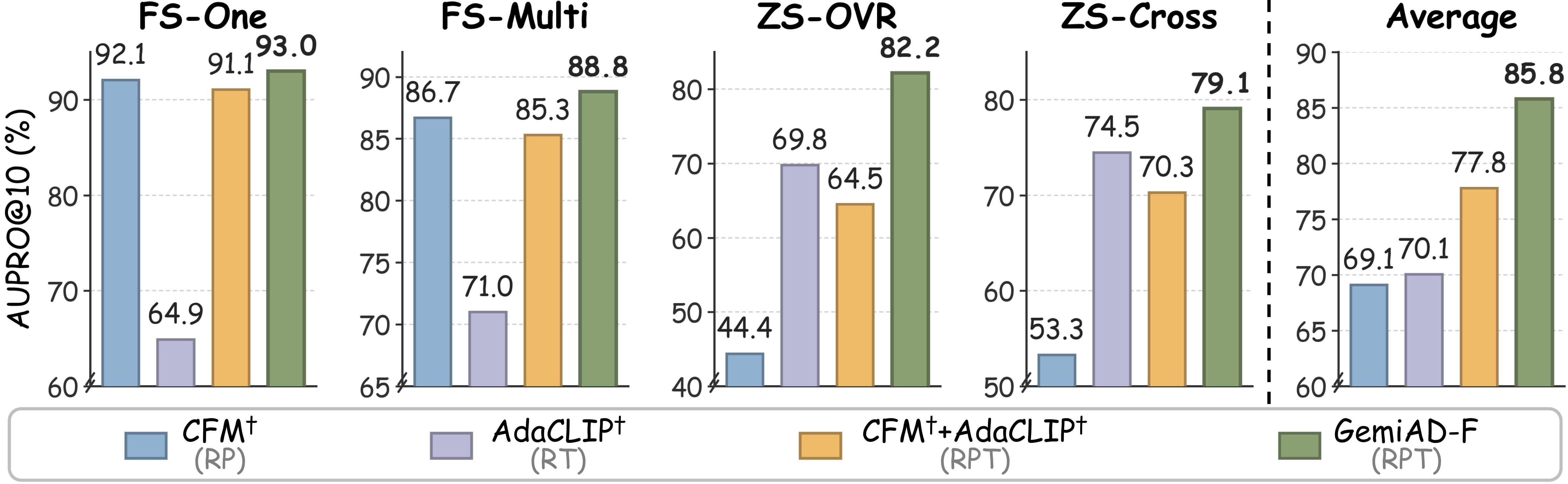}
\par\vspace{-2mm}
\caption{Diagnostic AUPRO@10\% comparison on MVTec 3D-AD
across four data-availability settings.
CFM$^{\dagger}$~\cite{cfm} and
AdaCLIP$^{\dagger}$~\cite{adaclip} exhibit setting-dependent
strengths. Their direct RPT combination outperforms both on
average but trails the stronger detector in each setting.
GemiAD-F (RPT) performs best in all four settings.
ZS-Cross transfers from Eyecandies. ${\dagger}$: retrained baselines.}
\label{fig:fig_zhibiao_aupro10}
\vspace{-5mm}
\end{figure}

This motivates \textbf{generalized MIAD}, a unified task for jointly
exploiting training information and reusing trained detectors
across deployment inputs.
It jointly considers \textbf{data availability}, which specifies the
categories, datasets, and information permitted for learning and
evaluation; \textbf{training modalities} used for learning; and
\textbf{test-input configurations} specifying the modalities
available at inference.
Comparing methods given the same available information and comparing
training strategies using the same test input configurations help clarify how
detector design and richer training information affect performance.
Across four data-availability settings covering full-shot and
zero-shot evaluation conditions
(Fig.~\ref{fig:generalized_miad}\subref{fig:fig1_teaser_shot}),
we study how RGB+Point+Text training supports detector reuse
for three-, two-, and single-modality inference.

To explore whether existing detectors can jointly exploit complete RPT
information across settings, we retrain CFM~\cite{cfm} and
AdaCLIP~\cite{adaclip} as an RPT pipeline and average their
anomaly maps equally.
The performance comparison in Fig.~\ref{fig:fig_zhibiao_aupro10}
reveals setting-dependent strengths: the combination outperforms
both detectors on average across four data-availability settings
but trails the stronger detector in each setting.
This limitation motivates integrating complementary appearance,
geometry, and semantic cues in a common matching representation
for shared prediction across input configurations.

As the first attempt to address this task, we introduce
\textbf{GemiAD}, a generalized MIAD framework (Fig.~\ref{fig:overview}).
It learns modality-specific representations and aggregates available
matching cues into a common representation for complete- and
reduced-input inference.
Bidirectional RGB--Point matching uses optimal transport to assess
appearance--geometry compatibility through soft correspondences.
These correspondences accommodate potential sampling mismatches
between dense RGB image grids and sparse point clouds.
RGB--Text matching compares local RGB features with normal and
abnormal semantic references, while same-modality normal-reference
matching measures deviations in appearance or geometry.
To unify heterogeneous comparisons with different meanings and candidate counts,
a shared encoder uses matching-type and direction information to
encode and pool candidates into type-specific representations.
At each query location, a learned aggregator weights and combines
valid representations supported by the current test-input configuration
and references permitted by the data-availability setting.
The resulting fixed-dimensional representation supports jointly trained
GemiAD and GemiAD-F, each reused across input configurations.
GemiAD predicts anomaly maps directly, and GemiAD-F applies spatial
filtering with residual guidance from the direct matching response.

To provide consistent localization supervision for complete and
reduced inputs, we introduce \textit{Synchronized Soft Mixing (SyncSoftMix)}.
Using normal samples and annotated anomaly sources permitted by
the data-availability setting, SyncSoftMix randomly shifts and softly
mixes defect features into normal RGB and Point feature maps.
RGB and Point share the spatial shift, defect mask, and mixing strength,
while Text references remain unchanged.
Soft mixing with hard binary labels encourages sensitivity to subtle defects.
Complete-to-reduced training uses modality dropout, jointly supervising
GemiAD and GemiAD-F under RPT and a randomly sampled reduced-input
configuration with the same query and localization label.
Within its data-availability setting, each RPT-trained model supports RPT,
RGB--Point, RGB--Text, RGB-only, and Point-only inference without
retraining.

Our contributions are fourfold.
(1) We formulate \textbf{generalized MIAD} as a unified task for
jointly exploiting training information and reusing trained detectors,
with three explicit dimensions: training modalities,
test-input configurations, and data availability.
(2) We propose \textbf{GemiAD}, a generalized framework that learns
a common matching representation for shared prediction across
complete and reduced inputs.
The shared encoder interprets heterogeneous matching cues using
type and direction information, while candidate pooling and learned
aggregation accommodate varying candidate counts and matching types.
(3)  We develop \textit{SyncSoftMix} for spatially consistent localized
anomaly synthesis in RGB and Point feature spaces.
Complete-to-reduced training with modality dropout jointly optimizes
GemiAD and GemiAD-F end to end, yielding a single model that
provides both predictions across all five test-input configurations
without retraining.
(4) Across four data-availability settings and five test-input configurations
on MVTec 3D-AD~\cite{mvtec3d} and Eyecandies~\cite{eyecan},
GemiAD generally outperforms the RPT pipelines with complete
inputs and state-of-the-art baselines with reduced inputs.
Variants trained only with test-available modalities outperform
same-input baselines, while complete-to-reduced training generally
yields further gains, showing GemiAD's effectiveness for
generalized MIAD.

\section{Related Work}

\subsection{Single-Modality Industrial Anomaly Detection}
\label{sec:rw_single}

Single-modality methods commonly use RGB appearance or
3D geometry for anomaly detection~\cite{survey0,survey3}.
For example, RGB approaches use reconstruction~\cite{pami1},
teacher--student discrepancies~\cite{distillationad},
normal-feature statistics or feature bank
retrieval~\cite{padim,patchcore}, and synthetic anomaly
supervision~\cite{draem,glass}.
Geometric approaches detect anomalies in depth maps or point clouds
using classical~\cite{fpfh,btf} or deep~\cite{3dst} geometric
descriptors, learned 3D networks, or self-supervised feature
adaptation~\cite{easynet,lsfa}.
Some RGB--Point methods also evaluate single-modality variants in
ablation studies~\cite{m3dm,g2sf}, with noticeably lower performance than their multimodal counterparts.
Within generalized MIAD, we evaluate how richer multimodal
training benefits single-modality inference.

\vspace{-1mm}

\subsection{Multimodal Industrial Anomaly Detection}
\label{sec:rw_multimodal}

MIAD research has largely focused on RGB--Point fusion in
full-shot settings and RGB--Text semantic transfer in zero-shot
settings~\cite{survey0,survey1}.
With paired RGB--Point inputs, methods combine appearance and
geometry through hybrid fusion~\cite{m3dm}, memory-guided
fusion~\cite{pc2d1}, or cross-modal fusion~\cite{pc2d2}, while
CFM learns cross-modal feature mappings~\cite{cfm}.
Other methods use multimodal denoising~\cite{pami2} or reverse
distillation~\cite{mmrd}, while geometric priors guide modeling and
score fusion~\cite{g2sf,pc2d3}.
Recent studies explore fusion architecture search~\cite{adnas},
multi-view feature fusion~\cite{pc2d4}, and shared RGB--depth
modeling~\cite{depth2d6}.
RGB--Text methods obtain semantic references from
vision--language models (CLIP~\cite{clipac})
for zero- and few-shot detection~\cite{winclip,aprilgan}.
Related designs use object-agnostic or adaptive
prompts~\cite{anomalyclip,adaclip}, learn anomaly-aware
representations~\cite{aaclip}, or adapt CLIP for universal
detection~\cite{adaptclip}.
These complementary RGB--Point and RGB--Text lines remain
largely separate.

Rendering-based methods connect 3D inspection to vision--language
models through multi-view point-cloud projections.
PointAD uses point--pixel correspondence for zero-shot 3D anomaly
detection~\cite{pointad}.
ZUMA enables training-free multimodal inference via rendered
point-cloud views, and ZUMA-FT adds auxiliary-category
fine-tuning~\cite{zuma}.
However, these methods use rendered views that may discard native
geometric details~\cite{btp2026}.
For generalized MIAD, we unify RGB and Text cues with
\textit{native} Point features rather than rendered views \(R^{*}\).

\subsection{Data Availability and Test-Time Input Configuration}
\label{sec:rw_data_modality}

Data availability specifies the categories and datasets used
for training and testing, as well as permitted sources of
normal references and anomalies.
Full-shot methods train on normal samples from test categories,
with category-specific~\cite{patchcore,draem} or shared
detectors~\cite{uniad}.
Unseen-category zero-shot methods use pretrained priors or learn
from auxiliary categories without target-category training~\cite{anomalyclip,pointad,pointadplus,adaptclip,aaclip},
while cross-dataset zero-shot methods transfer without
target-dataset training~\cite{zuma}.
These settings are largely studied in isolation, limiting cross-setting insights.
In parallel, test input configurations specify usable modalities at inference,
as sensing costs or sensor configurations may restrict
inputs. CMDIAD uses cross-modal distillation from paired RGB--Point training
for single-modality inference~\cite{depth2d2}, while RADAR handles
missing RGB or Point inputs during training and testing~\cite{radar}.
ZUMA supports training-free incomplete-input inference~\cite{zuma},
whereas MuSc-V2 scores RGB-only, Point-only, or paired inputs using
groups of unlabeled target samples~\cite{muscv2}.
Even under identical test input configurations, these methods may
differ in training information and access to target samples or
references.
This motivates \textit{generalized MIAD}, which jointly considers
data availability, training modalities, and test-input configurations
to leverage richer training information and enable detector reuse.

\subsection{Reference Matching for Anomaly Prediction}
\label{sec:rw_matching}

Cost volumes represent candidate-wise comparison costs before
aggregation in tasks such as stereo matching~\cite{stereo2}
and light-field rendering~\cite{geoni}.
Anomaly detection also derives evidence from comparisons with
normal-feature distributions~\cite{padim}, retrieved normal
features~\cite{patchcore}, or reconstructed features~\cite{dinomaly}.
CostFilter-AD~\cite{costfilter} and RAID~\cite{raid} further filter
cost volumes to suppress localization noise, but primarily
focus on RGB-only anomaly detection.
GemiAD unifies heterogeneous RGB--Point, RGB--Text, and same-modality
normal-reference matches into type- and direction-aware candidates
for generalized MIAD.

\begin{figure*}[!t]
  \centering
  \includegraphics[width=\textwidth]{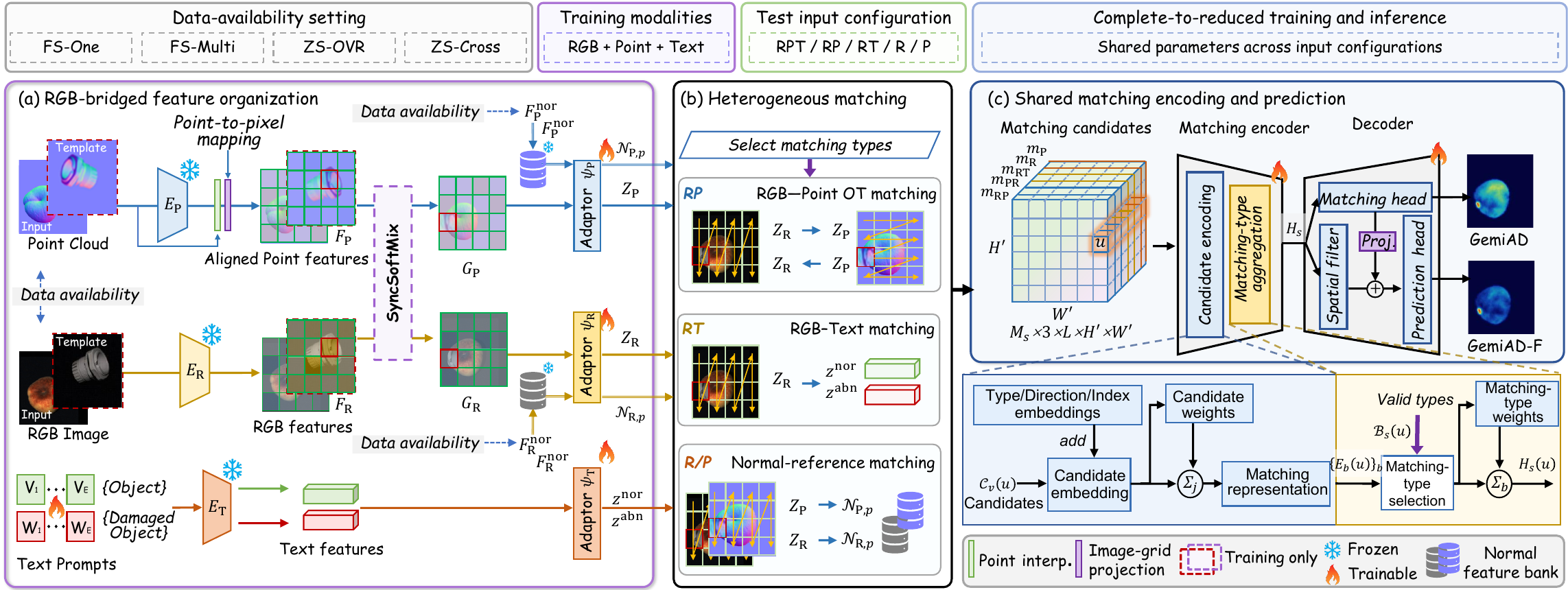}
  \par\vspace{-2mm}
\caption{Overview of GemiAD for generalized MIAD.
Within each data-availability setting \(p\), an RPT-trained model
supports complete and reduced test-input configurations \(s\)
without retraining.
(a) RGB and native Point features are aligned on the image grid,
while Text provides normal and abnormal semantic references
shared across samples.
SyncSoftMix constructs paired RGB--Point training queries through
synchronized soft feature mixing with shared binary localization targets.
Modality-specific adaptors map query and reference features
to a common matching space.
(b) \(s\) selects matching types.
RP uses bidirectional RGB--Point matching via optimal transport (OT),
RT uses RGB--Text matching, and RPT combines both.
R and P use RGB and Point normal-reference matching, respectively.
(c) At each location \(u\) and each of \(L\) feature levels,
\(M_s\) candidate embeddings combine three matching attributes
\((d,\omega,r)\) with type, direction, and index information.
Shared encoding, candidate pooling, and learned aggregation
over valid matching types produce a fixed-dimensional
representation \(H_s\).
GemiAD predicts anomaly maps from \(H_s\), while GemiAD-F applies
spatial filtering with residual guidance from GemiAD's matching logits.}
  \label{fig:overview}
  \vspace{-3.0mm}
\end{figure*}

\section{Method}
\label{sec:method}

\subsection{Generalized MIAD Formulation}
\label{sec:formulation}
\label{sec:generalized_miad}

We formulate \textit{generalized MIAD} as a unified task for image-level
anomaly detection and pixel-level localization with three explicit dimensions:
data availability, training modalities, and test-input configurations
(Fig.~\ref{fig:generalized_miad}).
Data availability determines permitted training samples and
evaluation targets, along with the sources of normal references
and anomalies.
Training modalities and test-input configurations specify
which modalities are used for learning and which combinations
are available at inference, respectively.
This separation allows training to exploit richer information
than deployment inputs alone provide.
We present the first systematic study of this task and propose
the generalized framework \textit{GemiAD}.

The four data-availability settings \(p\) span
full-shot (FS) learning and zero-shot (ZS) transfer
(Fig.~\ref{fig:generalized_miad}\subref{fig:fig1_teaser_shot}).
FS uses all available normal training samples
from the target categories.
FS-One trains one detector per category, while FS-Multi shares
a detector across categories.
ZS training uses an auxiliary category without target-category
training, with transfer to other categories in the same dataset
(ZS-OVR) or to another dataset (ZS-Cross).
Neither ZS setting permits using target-side data for adaptation
or normal-reference construction.
Section~\ref{sec:datasets_data_availability} specifies
permitted sources and setting-specific protocols.

GemiAD uses three modalities: RGB images (R), point clouds (P),
and Text (T).
R and P are paired, sample-specific observations, while T provides
normal and abnormal semantic references shared across samples.
With RGB+Point+Text (RPT) training, each model supports
five test-input configurations \(s\): RPT, RGB--Point (RP),
RGB--Text (RT), RGB-only (R), and Point-only (P).
To assess the benefit of richer training information, we also compare
RPT-trained models with variants trained only with test-available
modalities, under the same data-availability setting and
test-input configuration.

\subsection{Overview of GemiAD}
\label{sec:overview}

GemiAD learns a common representation of heterogeneous matching
cues for shared prediction across complete and reduced inputs.
In Fig.~\ref{fig:overview}(a), RGB and native Point features are
aligned on the image grid, while Text supplies semantic references.
Normal-reference banks store features from normal samples
permitted by the data-availability setting.
Using permitted annotated anomaly sources, SyncSoftMix
randomly shifts paired defect features and their mask together,
then softly mixes the shifted features into normal RGB and Point
feature maps during training.
These queries share a binary localization target.
Modality-specific adaptors then map query and reference features
to a common matching space, with each adaptor shared across matching
types and input configurations.

In Fig.~\ref{fig:overview}(b), each local RGB or Point query is
compared with reference features.
Bidirectional RGB--Point matching uses feature distances and soft
correspondence weights from optimal transport to measure
appearance--geometry compatibility.
RGB--Text matching compares RGB features with normal and abnormal
semantic references, while RGB and Point normal-reference matching
measure deviations from normal appearance and geometry, respectively.
Each candidate records one such query--reference comparison
in a common format.
RPT combines both cross-modal matching types, while RP and RT use
RGB--Point and RGB--Text matching, respectively.
R and P use same-modality normal-reference matching.

In Fig.~\ref{fig:overview}(c), the matching encoder forms candidate
embeddings from the matching candidates
and learned type, direction, and index embeddings.
A shared candidate encoder transforms and pools variable-length
sequences per direction using learned weights.
Direction representations are then averaged within each matching type.
At each location, learned aggregation combines the type
representations supported by the input configuration
and feature references.
GemiAD's matching head predicts anomaly maps from the resulting
fixed-dimensional representation \(H_s\).
GemiAD-F adds projected matching logits to the spatial filter's
output before its prediction head.
Complete-to-reduced training uses modality dropout to jointly
supervise both outputs under RPT and one randomly sampled reduced
configuration, using the same query and localization label.
Each RPT-trained model supports all five test-input configurations
within its data-availability setting without retraining.

\subsection{Feature Preparation for Matching}
\label{sec:features}
\label{sec:features_softmix}

GemiAD prepares features for heterogeneous matching through spatial
RGB--Point alignment and modality-specific adaptation
(Fig.~\ref{fig:overview}(a)).
For paired RGB and Point observations, an RGB encoder
(CLIP~\cite{clipac}, DINOv1~\cite{dino}, or DINOv3~\cite{dinov3})
extracts appearance features, while PointMAE~\cite{pointmae}
extracts group-level geometric features.
Following CFM and M3DM~\cite{cfm,m3dm}, we interpolate these
geometric features to the input points and map the resulting
point features onto the RGB image grid using known
point-to-pixel correspondences.
GemiAD thus retains native point-cloud features on the image grid,
rather than extracting features from rendered pseudo-RGB
views~\cite{zuma,pointad} that may discard native point-set structure.
We interpolate both feature maps to the \(H\times W\)
label grid, yielding spatially aligned
\(F_\mu\in\mathbb R^{D_\mu\times H\times W}\) for
\(\mu\in\{\mathrm R,\mathrm P\}\).

\begin{figure}[!t]
  \centering
  \includegraphics[width=\columnwidth]{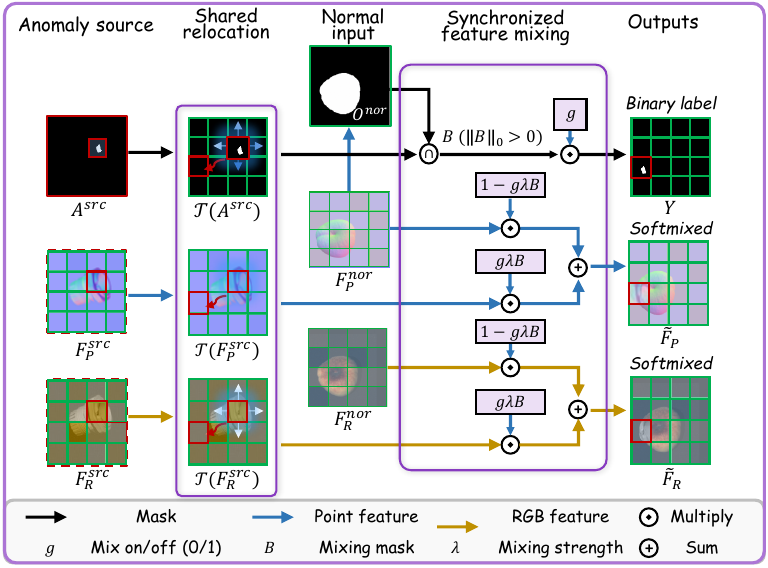}
  \caption{SyncSoftMix constructs paired RGB--Point training queries
  by softly mixing source-defect features into normal feature maps.
  A shared random spatial shift \(\mathcal T\) moves the source-defect mask
  and the paired RGB and Point source feature maps.
  Intersecting the shifted mask with the normal sample's
  Point-valid image foreground \(O^{\mathrm{nor}}\) defines
  the mixing region \(B\).
  RGB and Point share the binary gate \(g\) and mixing coefficient
  \(\lambda\), producing paired query feature maps and
  a shared binary localization target \(Y=gB\).}
  \label{fig:softmixeq8}
  \vspace{-4.0mm}
\end{figure}

Modality-specific adaptors \(\psi_{\mathrm R}\),
\(\psi_{\mathrm P}\), and \(\psi_{\mathrm T}\) map RGB features,
Point features, and text semantic reference features, respectively,
into a common matching space.
For RGB and Point, let \(G_\mu=F_\mu\) for unmixed samples and
\(G_\mu=\widetilde F_\mu\) for samples constructed by SyncSoftMix
(Sec.~\ref{sec:syncsoftmix}).
To reduce computation in adaptation and matching, RGB and Point maps are
interpolated to the smaller \(H'\times W'\) matching grid.
The adaptation equations below use the same symbols for these resized maps.
For Text, an AnomalyCLIP-style prompt learner~\cite{anomalyclip}
produces normal and abnormal prompts \(\xi^c\),
\(c\in\{\mathrm{nor},\mathrm{abn}\}\), which are encoded by the
CLIP text encoder \(E_{\mathrm T}\)~\cite{clipac}.
The adapted features are
\begin{equation}
Z_\mu=\psi_\mu(G_\mu), z^c=\psi_{\mathrm T}\!\left(E_{\mathrm T}(\xi^c)\right).
\label{eq:adapted_trimodal_features}
\end{equation}
Here, \(Z_\mu\in\mathbb R^{d_{\mathrm{feat}}\times H'\times W'}\)
is an RGB or Point feature map on the matching grid, and
\(z^c\in\mathbb R^{d_{\mathrm{feat}}}\) is a text semantic reference,
with \(d_{\mathrm{feat}}=768\).
The RGB, Point, and Text encoders remain frozen while the adaptors
and prompt learner are optimized, with gradients flowing through
the Text encoder to the learnable prompts.
Each modality's adaptor is shared across matching types and input
configurations. The learned Text references are shared across
samples and fixed at inference.

The dense RGB image grid may include locations without valid
point-cloud observations, so matching involving Point features
is restricted to valid geometric support.
Let \(\Omega=\{1,\ldots,H'W'\}\) index the matching grid and
\(V\in\{0,1\}^{H'\times W'}\) denote its Point-valid map.
Following CFM~\cite{cfm}, we mark locations with nonzero projected
Point features to form a validity mask, then interpolate this mask
to the matching grid.
Setting positive values to one and all others to
zero~\cite{dinomaly} gives \(V\).
RGB--Point and Point normal-reference matching use only locations
in \(\Omega_V=\{u\in\Omega\mid V_u=1\}\).
RGB--Text and RGB normal-reference matching use the full grid
\(\Omega\).

For RGB- and Point-only configurations, normal-reference banks
provide features for same-modality matching.
The data-availability setting \(p\) determines the permitted normal
samples: those from the target category in FS-One, all permitted
training categories in FS-Multi, and the source auxiliary category
in both ZS settings.
Let \(\mathcal J_{\mu,p}\) index these samples and
\(F^{\mathrm{nor}}_{\mu,j}\) denote the cached pre-adaptor feature
map of sample \(j\).
This feature cache is constructed offline once and remains fixed
throughout training.
The set \(\Omega_{\mu,j}^{\mathrm{nor}}\) indexes valid locations
in the adapted map: it equals \(\Omega\) for RGB and the sample's
Point-valid support for Point.
In FS-Multi, we form \(\mathcal J^{\mathrm{tr}}_{\mu,p}\)
at each training iteration by randomly sampling 10\% of the
normal images per category from \(\mathcal J_{\mu,p}\);
otherwise, \(\mathcal J^{\mathrm{tr}}_{\mu,p}=\mathcal J_{\mu,p}\).
When same-modality matching is selected, we resize the
corresponding cached feature maps to the matching grid and
apply the current modality-specific adaptor used for queries
to form the training-time bank.
\begin{equation}
\mathcal N^{\mathrm{tr}}_{\mu,p}=\Bigl\{\Bigl[\psi_\mu\!\left(\operatorname{sg}[F^{\mathrm{nor}}_{\mu,j}]\right)\Bigr]_u\Bigm|\;j\in\mathcal J^{\mathrm{tr}}_{\mu,p},\; u\in\Omega_{\mu,j}^{\mathrm{nor}}\Bigr\}.
\label{eq:normal_reference_banks}
\end{equation}
Here, \(\mathrm{tr}\) denotes training, and
\(\operatorname{sg}[\cdot]\) stops gradients at the cached features
while allowing the shared adaptor \(\psi_\mu\) to learn.
After training, the final adaptor in evaluation mode maps
cached features from an independently sampled FS-Multi subset
or all permitted references otherwise into a fixed inference bank
\(\mathcal N^\star_{\mu,p}\), computed once and reused at inference.
All adapted query and reference features are \(\ell_2\)-normalized
before matching.

\subsection{Query Construction with SyncSoftMix}
\label{sec:syncsoftmix}
\label{sec:softmix}

SyncSoftMix synthesizes localized anomalies to provide consistent
localization supervision for complete- and reduced-input training.
Paired RGB and Point observations capture the same object, whose
defects have corresponding locations but may differ in visibility
across modalities.
The different sampling of dense RGB images and sparse point clouds
motivates synthesis on the aligned feature grid, where spatial
operations can be shared.
Unlike existing methods using image-space
mixing~\cite{draem,udass} or feature
perturbations~\cite{cheatdepth,uniad,glass,dinomaly,simplenet},
SyncSoftMix synchronizes random
spatial shifts and \textit{soft} mixing of paired RGB--Point
defect features (Fig.~\ref{fig:softmixeq8}).
SyncSoftMix leaves text semantic references unchanged.

\begin{figure}[!t]
  \centering
  \includegraphics[width=\columnwidth]{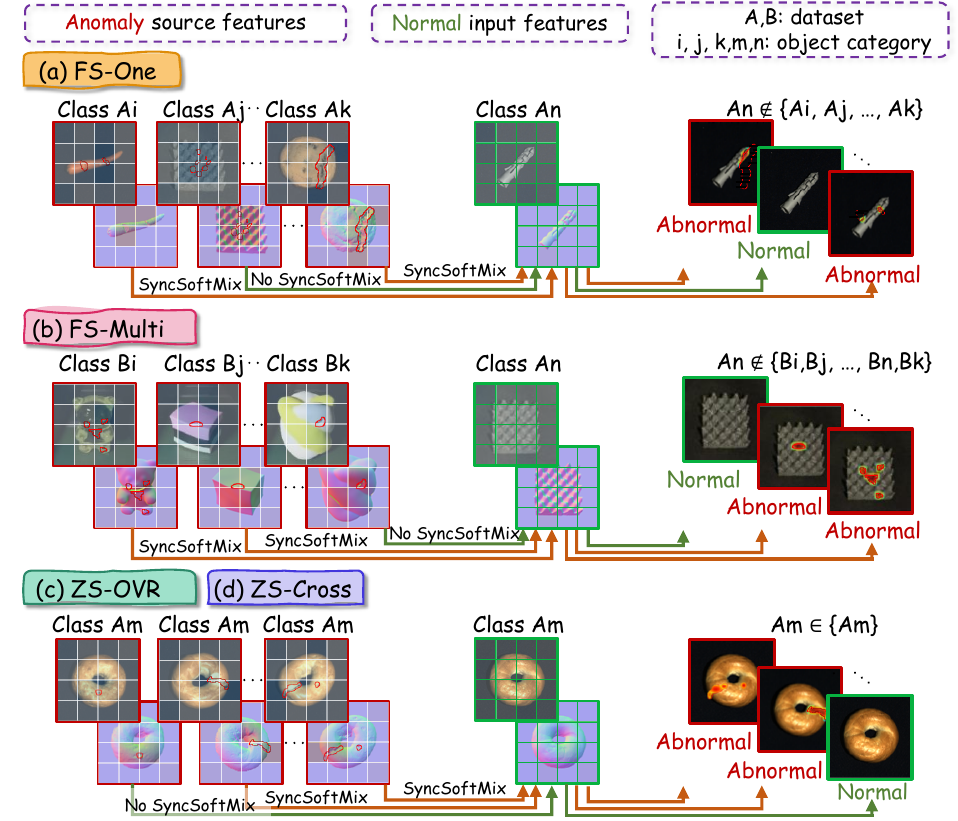}
  \caption{Normal samples and annotated anomaly sources
for paired RGB--Point query construction with SyncSoftMix under
four data-availability settings.
Capital letters denote datasets, and subscripts denote object
categories. In both ZS settings, normal samples and anomaly
sources come from the auxiliary category.
``No SyncSoftMix'' denotes direct use without mixing.}
  \label{fig:softmix}
  \vspace{-4.0mm}
\end{figure}

SyncSoftMix pairs normal samples with annotated anomaly
sources permitted by the data-availability setting \(p\)
(Fig.~\ref{fig:softmix}).
Section~\ref{sec:datasets_data_availability} specifies the permitted
source categories and datasets, along with the evaluation targets.

Specifically, synthesis operates on the aligned \(H\times W\) grid
before modality-specific adaptation.
For each normal training query, we randomly select one
permitted anomalous source sample with paired RGB--Point features
and a defect mask.
Let \(F_\mu^{\mathrm{nor}}\) and \(F_\mu^{\mathrm{src}}\) denote
the normal and source feature maps for
\(\mu\in\{\mathrm R,\mathrm P\}\).
The binary source-defect mask
\(A^{\mathrm{src}}\in\{0,1\}^{H\times W}\) includes only
valid source Point locations.
In each paired normal sample, the intersection of image foreground
and Point-valid support defines the valid synthesis region
\(O^{\mathrm{nor}}\in\{0,1\}^{H\times W}\).
We sample spatial shifts \(\mathcal T\) in search of a nonempty
mixing region \(B=\mathcal T(A^{\mathrm{src}})\odot O^{\mathrm{nor}}\),
i.e., \(\lVert B\rVert_0>0\).
If no overlap is found, the normal query remains unchanged.
We apply \(\mathcal T\) to both source feature maps and mix them
with the corresponding normal maps:
\begin{equation}
\widetilde F_\mu=(1-g\lambda B)\odot F_\mu^{\mathrm{nor}}+g\lambda B\odot\mathcal T(F_\mu^{\mathrm{src}}).
\label{eq:syncsoftmix}
\end{equation}
Here, \(\odot\) denotes elementwise multiplication, with \(B\)
broadcast across feature channels.
By default, the shared binary
gate \(g\sim\operatorname{Bernoulli}(0.75)\) leaves the query unchanged
when \(g=0\) (probability 0.25) and enables mixing when \(g=1\).
One mixing coefficient \(\lambda\sim\mathcal U(0.4,0.95)\) is sampled
per query pair to control the soft-mixing strength and is shared
by RGB and Point at all locations within \(B\).
The hard binary localization target \(Y=gB\in\{0,1\}^{H\times W}\)
is independent of \(\lambda\), so weaker mixtures retain positive
anomaly supervision, encouraging sensitivity to subtle defects.

The constructed maps \(\widetilde F_\mu\) enter the feature
adaptation procedure in Sec.~\ref{sec:features}.
Both ZS settings also use real annotated auxiliary anomalies for
supervision~\cite{adaclip,anomalyclip}, retaining their original
query features and masks without mixing.
Complete-to-reduced training then jointly supervises RPT and
sampled reduced-input predictions using the same paired query
and localization target, preserving defect locations across
configurations (Sec.~\ref{sec:training_inference}).
SyncSoftMix is disabled at inference.

\subsection{Heterogeneous Matching and Candidate Construction}
\label{sec:relation_construction}

Across input configurations, anomaly prediction can draw on
appearance--geometry compatibility, semantic similarity to normal
and abnormal text references, and deviations from normal-reference
features.
Each candidate records one query--reference comparison.
Matching values differ in meaning across types, and candidate
counts depend on the type and available references.
GemiAD represents these comparisons (Fig.~\ref{fig:overview}(b))
in a common candidate format while retaining matching type and
direction as context for shared encoding.

GemiAD uses four \textbf{matching types}: RGB--Point
(\(\mathrm{RP}\)), RGB--Text (\(\mathrm{RT}\)), and RGB and
Point normal-reference matching (\(\mathrm R\) and \(\mathrm P\)).
Configuration \(s\) selects
\(\mathcal B_{\mathrm{RPT}}=\{\mathrm{RP},\mathrm{RT}\}\) for RPT
and \(\mathcal B_s=\{s\}\) for
\(s\in\{\mathrm{RP},\mathrm{RT},\mathrm R,\mathrm P\}\).
This matching-type selection rule applies during
complete-to-reduced training and inference.
Each \textbf{matching direction} specifies which features serve as
queries and which as references.
For matching type \(b\), \(\mathcal V_b\) contains two directions
for RGB--Point and one otherwise.

At a valid query location \(u\), we construct
ordered candidates \(\mathcal C_v(u)\) for \(v\in\mathcal V_b\).
Each candidate has three scalar attributes \((d,\omega,r)\):
a matching value \(d\) (distance or semantic probability),
a matching weight \(\omega\), and a normalized rank or
semantic-state indicator \(r\).
A direction contributes no candidates at invalid query locations.
Overbars denote \(\ell_2\)-normalization.

\subsubsection{Bidirectional RGB--Point Matching with Optimal Transport}
The common grid spatially aligns RGB and Point features,
but their local spatial support can differ because they originate
from image patches and point groups, respectively.
We therefore allow matching across all valid locations within
each sample to estimate soft correspondences in the learned feature space.
Using the adapted features in Eq.~\eqref{eq:adapted_trimodal_features},
we restrict both query and reference locations to \(\Omega_V\).
With \(K_V=|\Omega_V|\), the cosine-distance matrix
\(D^{\mathrm{RP}}\in\mathbb R^{K_V\times K_V}\) is defined by
\begin{equation}
D_{u\ell}^{\mathrm{RP}}
=1-\left\langle\bar Z_{\mathrm R,u},\bar Z_{\mathrm P,\ell}\right\rangle,
\quad u,\ell\in\Omega_V.
\label{eq:rp_pairwise_cost}
\end{equation}
Larger distances indicate lower appearance--geometry compatibility.
Rows represent RGB-to-Point comparisons, while columns represent
Point-to-RGB comparisons.

We jointly estimate these cross-modal correspondences using 
entropy-regularized optimal transport (OT)~\cite{otsinkhorn}:
\begin{equation}
\Pi^*=\operatorname*{arg\,min}_{\Pi\in\Gamma_V}
\sum\nolimits_{u,\ell\in\Omega_V}
\Pi_{u\ell}\left[D_{u\ell}^{\mathrm{RP}}
+\varepsilon(\log\Pi_{u\ell}-1)\right].
\label{eq:rp_ot_matching}
\end{equation}
Here, \(\Pi^*\) is the optimal transport plan and
\(\varepsilon>0\) controls entropic regularization.
The set \(\Gamma_V\) contains nonnegative plans with uniform
row and column marginals \(1/K_V\).
These constraints globally couple correspondence assignments across the
modalities, while the entropy term encourages soft assignments
to multiple references.
Normalizing each row or column of \(\Pi^*\) over all valid references
yields query-specific OT correspondence weights for RGB or Point queries,
respectively:
\begin{equation}
\omega^{\mathrm{row}}_{u\ell}\!=\!
\Pi^*_{u\ell}\!/\!\bigl(\sum\nolimits_{k\in\Omega_V}\!\Pi^*_{uk}\bigr),
\ \omega^{\mathrm{col}}_{u\ell}\!=\!
\Pi^*_{u\ell}\!/\!\bigl(\sum\nolimits_{k\in\Omega_V}\!\Pi^*_{k\ell}\bigr).
\label{eq:rp_directional_weights}
\end{equation}

At a valid query location \(u\), we retain the closest
references by distance in each direction and attach their OT
correspondence weights.
Let \(\iota^{\mathrm{row}}_j(u)\) and
\(\iota^{\mathrm{col}}_j(u)\) index the Point and RGB references
with the \(j\)-th smallest distances in row \(u\) and column \(u\)
of \(D^{\mathrm{RP}}\), respectively.
For candidate budget \(n\), we set \(m_{\mathrm{RP}}=\min(n,K_V)\).
The two directional collections are
\begin{equation}
\begin{aligned}
\mathcal C_{\mathrm R\rightarrow\mathrm P}(u)
&=\left\{\left(
D_{u,\iota^{\mathrm{row}}_j(u)}^{\mathrm{RP}},
\omega^{\mathrm{row}}_{u,\iota^{\mathrm{row}}_j(u)},
j/m_{\mathrm{RP}}
\right)\right\}_{j=1}^{m_{\mathrm{RP}}},\\
\mathcal C_{\mathrm P\rightarrow\mathrm R}(u)
&=\left\{\left(
D_{\iota^{\mathrm{col}}_j(u),u}^{\mathrm{RP}},
\omega^{\mathrm{col}}_{\iota^{\mathrm{col}}_j(u),u},
j/m_{\mathrm{RP}}
\right)\right\}_{j=1}^{m_{\mathrm{RP}}}.
\end{aligned}
\label{eq:rp_directional_candidates}
\end{equation}
The retained OT weights are not renormalized after selection,
so each remains relative to all valid references for that query.
\(r=j/m_{\mathrm{RP}}\) records normalized rank among the
retained distances.

\subsubsection{RGB--Text Matching to Semantic References}
RGB--Text matching compares RGB queries on the full grid
\(\Omega\) with the shared normal and abnormal text semantic
references in Eq.~\eqref{eq:adapted_trimodal_features}.
For \(c\in\{\mathrm{nor},\mathrm{abn}\}\),
we convert cosine similarities into semantic probabilities using
temperature-scaled softmax:
\begin{equation}
\begin{aligned}
a_{\mathrm R}^c(u)
&=\left\langle\bar Z_{\mathrm R,u},\bar z^c\right\rangle,
\quad u\in\Omega,\\
[p_{\mathrm{nor}}(u),p_{\mathrm{abn}}(u)]
&=\operatorname{softmax}\!\left(
[a_{\mathrm R}^{\mathrm{nor}}(u),a_{\mathrm R}^{\mathrm{abn}}(u)]/\tau_{\mathrm T}
\right).
\end{aligned}
\label{eq:rt_semantic_probabilities}
\end{equation}
The temperature \(\tau_{\mathrm T}\) follows~\cite{anomalyclip}
and is shared across data-availability settings.
At each query location, the normal and abnormal probabilities
form two ordered candidates:
\begin{equation}
\mathcal C_{\mathrm R\rightarrow\mathrm T}(u)
=\left\{(p_{\mathrm{nor}}(u),1,0),
(p_{\mathrm{abn}}(u),1,1)\right\}.
\label{eq:rt_semantic_candidates}
\end{equation}
Here, \(d\) is the semantic probability, \(\omega=1\) is a fixed
weight attribute, and \(r\) identifies the normal (\(0\)) or
abnormal (\(1\)) state.

\subsubsection{Same-Modality Normal-Reference Matching}
For RGB-only and Point-only input configurations, normal-reference
matching measures deviations from normal appearance and geometry,
respectively.
Using the banks defined in Sec.~\ref{sec:features}, let
\(\mathcal N_{\mu,p}\) denote the normal-reference bank used by
the query for modality \(\mu\in\{\mathrm R,\mathrm P\}\).
For each SyncSoftMix query during training, we form this bank
from \(\mathcal N^{\mathrm{tr}}_{\mu,p}\) by excluding all features
of the normal sample used to construct the query, preventing
self-matching. This exclusion also applies when \(g=0\).
At inference, \(\mathcal N_{\mu,p}=\mathcal N^\star_{\mu,p}\),
the fixed bank formed after training.

We set \(\Omega_{\mathrm R}=\Omega\) and
\(\Omega_{\mathrm P}=\Omega_V\).
For each \(u\in\Omega_\mu\) and normal-reference feature
\(Z^{\mathrm{nor}}_{\mu,\ell}\in\mathcal N_{\mu,p}\),
the distance is
\begin{equation}
D_{u,\ell}^{\mu}
=1-\left\langle\bar Z_{\mu,u},
\bar Z_{\mu,\ell}^{\mathrm{nor}}\right\rangle.
\label{eq:same_modality_relation_cost}
\end{equation}
With the same budget \(n\), we set
\(m_\mu=\min(n,|\mathcal N_{\mu,p}|)\) and let
\(\iota^\mu_j(u)\) index the \(j\)-th nearest normal-reference
feature, yielding
\begin{equation}
\mathcal C_{\mu\rightarrow\mu_{\mathrm{nor}}}(u)
=\left\{\left(D_{u,\iota^\mu_j(u)}^\mu,1,
j/m_\mu\right)\right\}_{j=1}^{m_\mu}.
\label{eq:normal_bank_candidates}
\end{equation}
Each candidate records its distance to a normal reference,
a fixed weight \(\omega=1\), and normalized distance rank
\(r=j/m_\mu\).

\subsubsection{Candidate Embedding for Shared Encoding}
To interpret heterogeneous candidates through shared encoding,
we supplement their scalar attributes with matching context.
We apply a shared linear projection to the three scalar attributes
and add learned type, direction, and index embeddings
(Fig.~\ref{fig:overview}(c)).
For candidate \(j\) at query \(u\) in direction
\(v\in\mathcal V_b\), the token is
\begin{equation}
x_{u,j}^v=\phi\!\left([d_{u,j}^v,\omega_{u,j}^v,r_{u,j}^v]\right)+e_b^{\mathrm{type}}+e_v^{\mathrm{dir}}+e_j^{\mathrm{idx}}\in\mathbb R^{128}.
\label{eq:typed_candidate_token}
\end{equation}
The projection \(\phi:\mathbb R^3\rightarrow\mathbb R^{128}\)
is shared across matching types and directions.
The \textit{type embedding} \(e_b^{\mathrm{type}}\) identifies the comparison
type, providing learned role information~\cite{sam2}.
The \textit{direction embedding} \(e_v^{\mathrm{dir}}\) specifies which
features serve as queries and references.
The \textit{index embedding} \(e_j^{\mathrm{idx}}\) identifies the absolute
candidate index, complementing the relative rank \(r\) for
distance-based candidates when their counts differ.
The sequence
\(\mathcal X_v(u)=\{x_{u,j}^v\}_{j=1}^{m_v(u)}\), where
\(m_v(u)=|\mathcal C_v(u)|\), represents the ordered comparisons
at \(u\) in direction \(v\), with matching
attributes and context encoded in each token.

\subsection{Shared Matching Representation and Anomaly Prediction}
\label{sec:shared_prediction}

The candidate sequences \(\mathcal X_v(u)\) represent distances or
semantic probabilities in a common format with matching-type and
direction information. To learn a shared representation from these heterogeneous matching
cues across input configurations, the encoder in
Fig.~\ref{fig:overview}(c) encodes and pools variable-length candidate
sequences within directions, averages direction representations
within each type, and combines valid type representations with
learned weights at each query location.
The fixed-dimensional representation \(H_s\) supports
direct prediction in GemiAD and spatially refined prediction in
GemiAD-F.
Within its data-availability setting, each RPT-trained model reuses
its encoder and prediction modules across all five input
configurations.
Network details appear in the
supplement.

\subsubsection{Shared Encoding of Matching Candidates}
The shared encoder processes candidate sequences independently
and in parallel across query locations.
For direction \(v\) with valid candidates at \(u\), it maps
\(\mathcal X_v(u)\) to a direction representation \(E_v(u)\)
by transforming and pooling candidates \(j=1,\ldots,m_v(u)\):
\begin{equation}
\begin{aligned}
h_{u,j}^{v}
&=f_{\mathrm{enc}}(x_{u,j}^{v}),
\quad \eta_{u,j}^{v}=w_{\mathrm{enc}}^{\top}h_{u,j}^{v},\\
E_v(u)
&=\varphi_{\mathrm{enc}}\!\left(
\sum\nolimits_{j=1}^{m_v(u)}
\frac{e^{\eta_{u,j}^{v}}}
{\sum\nolimits_{k=1}^{m_v(u)}e^{\eta_{u,k}^{v}}
+\epsilon_{\mathrm{num}}}
h_{u,j}^{v}\right).
\end{aligned}
\label{eq:shared_candidate_encoding}
\end{equation}
Here, \(f_{\mathrm{enc}}\) is a lightweight transform comprising
layer normalization (\(\operatorname{LN}\)) followed by a
two-layer MLP with GELU activation, and
\(h_{u,j}^{v},E_v(u)\in\mathbb R^{128}\).
The learned scores \(\eta_{u,j}^{v}\) are computed from
\(h_{u,j}^{v}\) to weight candidates by their encoded content.
Normalizing their exponentials \(e^{\eta_{u,j}^{v}}\) over the
candidates in \(\mathcal X_v(u)\) yields pooling coefficients,
distinct from the input matching weights \(\omega\).
The constant \(\epsilon_{\mathrm{num}}>0\) stabilizes normalization.
Sharing \(f_{\mathrm{enc}}\), \(w_{\mathrm{enc}}\), and the
pooled-feature projection \(\varphi_{\mathrm{enc}}\) enables joint
learning across matching types and directions.
Learned type, direction, and index embeddings in \(x_{u,j}^{v}\)
specify comparison roles and candidate order within this shared
encoding.
Pooling within each candidate sequence preserves the spatial
grid for anomaly localization.

\subsubsection{Aggregation of Available Matching Types}
\label{sec:matching_type_aggregation}
To account for differing direction counts, we average the direction
representations within each matching type \(b\):
\(E_b(u)=|\mathcal V_b|^{-1}
\sum\nolimits_{v\in\mathcal V_b}E_v(u)\).
RGB--Point thus contributes the mean of its two direction
representations, while each other type contributes its
single-direction representation.

Input configuration \(s\) selects the matching types \(\mathcal B_s\).
Let \(\mathcal B_s(u)\subseteq\mathcal B_s\) contain those types
for which every direction has at least one valid candidate at
\(u\).
Comparisons involving Point are restricted to the Point-valid
region \(\Omega_V\), while the other types use the full matching
grid \(\Omega\) (Sec.~\ref{sec:features}).
To adapt each type's contribution to the local matching cues,
a shared scorer computes
\(\gamma_b(u)=w_{\mathrm{agg}}^{\top}\operatorname{LN}(E_b(u))\).
Where at least one type is valid, we aggregate the type
representations using these scores:
\begin{equation}
H_s(u)
=\sum\nolimits_{b\in\mathcal B_s(u)}
\frac{e^{\gamma_b(u)}}
{\sum\nolimits_{b'\in\mathcal B_s(u)}e^{\gamma_{b'}(u)}}
E_b(u).
\label{eq:availability_aware_relation_aggregation}
\end{equation}
When only one type is valid, its weight is one and \(H_s(u)\)
equals that type's representation.
For RPT, the aggregation combines RGB--Point and RGB--Text
representations on \(\Omega_V\) and retains the RGB--Text
representation elsewhere.
We set \(H_s(u)=0\) where no type is valid.
Arranging \(H_s(u)\) on the query grid gives
\(H_s\in\mathbb R^{128\times H'\times W'}\), whose fixed feature
dimension supports the same decoders across input configurations.

\subsubsection{Direct and Filtering-Enhanced Prediction}
GemiAD and GemiAD-F in Fig.~\ref{fig:overview}(c) differ in how
they use spatial context.
\textbf{GemiAD} applies a pointwise \(1\times1\) convolutional matching
head \(h_{\mathrm M}\) to \(H_s\), producing normal and abnormal logits
\(L_{\mathrm M}^{s}=h_{\mathrm M}(H_s)
\in\mathbb R^{2\times H'\times W'}\).
The anomaly map is the abnormal-channel softmax probability,
\(M_{\mathrm M}^{s}
=[\operatorname{softmax}_{\mathrm{ch}}(L_{\mathrm M}^{s})]_{\mathrm{abn}}\).

\textbf{GemiAD-F} aggregates matching cues across query locations using a
U-Net filter \(\Psi\)~\cite{unet} with residual channel and spatial
attention~\cite{costfilter}.
To retain the direct matching response during spatial refinement,
a convolutional projection \(\rho_{\mathrm M}\) maps the logits
\(L_{\mathrm M}^{s}\) to a residual feature map.
Both \(\Psi(H_s)\) and \(\rho_{\mathrm M}(L_{\mathrm M}^{s})\)
lie in \(\mathbb R^{128\times H'\times W'}\).
A convolutional output head \(h_{\mathrm F}\) maps their sum
to normal and abnormal logits:
\begin{equation}
L_{\mathrm F}^{s}
=h_{\mathrm F}\!\left(
\Psi(H_s)+\rho_{\mathrm M}(L_{\mathrm M}^{s})\right)
\in\mathbb R^{2\times H'\times W'}.
\label{eq:filtering_enhanced_prediction}
\end{equation}
The anomaly map is
\(M_{\mathrm F}^{s}
=[\operatorname{softmax}_{\mathrm{ch}}(L_{\mathrm F}^{s})]_{\mathrm{abn}}\),
where softmax is taken over the two channels.
The logit residual also propagates filtering-loss gradients to
the matching head.

Unlike CostFilter-AD, which filters unimodal RGB matching
costs~\cite{costfilter}, GemiAD-F refines shared heterogeneous
matching representations across input configurations.

\begin{table*}[!t]

\caption{FS-One results on Eyecandies and MVTec 3D-AD.
Each class-specific RPT-trained checkpoint provides GemiAD and GemiAD-F
predictions under RPT, RP, and RT inputs at \(224^{2}\) RGB resolution.
Results are averaged over all ten categories per dataset.}
\label{tab:full_one_for_one}
\vspace{-3.0mm}
\centering
{\scriptsize
\setlength{\tabcolsep}{1.6pt}
\renewcommand{\arraystretch}{0.7}
\setlength{\heavyrulewidth}{0.14em} 
\begin{tabularx}{\textwidth}{@{}>{\centering\arraybackslash}m{0.34cm}>{\raggedright\arraybackslash}p{2.55cm}|RTT|RTT@{}}
\toprule
\noalign{\vskip -0.4mm}
& Datasets $\rightarrow$
& \multicolumn{3}{c|}{Eyecandies}
& \multicolumn{3}{c}{MVTec 3D-AD} \\
\noalign{\vskip -0.4mm}
\cmidrule(lr){3-5}\cmidrule(lr){6-8}
\noalign{\vskip -0.4mm}
& Metrics $\rightarrow$
& Region-level & Pixel-level & Image-level
& Region-level & Pixel-level & Image-level \\
\noalign{\vskip -0.4mm}
\cmidrule(lr){3-5}\cmidrule(lr){6-8}
\noalign{\vskip -0.4mm}
& Method $\downarrow$
& @30\,/\,@10\,/\,@5\,/\,@1
& AUC\,/\,AP\,/\,F1
& AUC\,/\,AP\,/\,F1
& @30\,/\,@10\,/\,@5\,/\,@1
& AUC\,/\,AP\,/\,F1
& AUC\,/\,AP\,/\,F1 \\
\noalign{\vskip -0.4mm}
\midrule

& AdaCLIP$^{\dagger}$ \cite{adaclip}
& \rvals{70.8}{\second{59.6}}{\second{51.8}}{\second{24.3}}
& \tvals{88.4}{\second{22.7}}{\second{29.7}}
& \tvals{\second{78.8}}{\second{81.4}}{\second{79.3}}
& \rvals{\second{78.7}}{\second{64.9}}{\second{55.4}}{\second{24.2}}
& \tvals{\second{91.9}}{\second{19.0}}{\second{27.3}}
& \tvals{\second{72.8}}{\second{91.4}}{\second{89.1}} \\

& AnomCLIP$^{\dagger}$ \cite{anomalyclip}
& \rvals{\second{73.8}}{58.1}{47.7}{20.3}
& \tvals{\second{89.7}}{13.1}{21.8}
& \tvals{74.1}{76.0}{75.1}
& \rvals{73.2}{56.1}{45.5}{18.2}
& \tvals{90.0}{8.7}{17.3}
& \tvals{64.9}{88.6}{88.4} \\

\cmidrule(lr){3-8}
\rowoursm
\cellcolor{white} & GemiAD(CLIP)
& \rvals{88.4}{77.4}{68.0}{33.6}
& \tvals{97.6}{35.6}{40.4}
& \tvals{87.2}{89.3}{85.0}
& \rvals{97.3}{92.6}{86.3}{45.2}
& \tvals{99.3}{47.3}{52.4}
& \tvals{95.5}{98.8}{95.6} \\

\rowoursm
\cellcolor{white} & GemiAD(DINOv1)
& \rvals{90.4}{80.6}{71.2}{35.7}
& \tvals{97.8}{47.5}{49.3}
& \tvals{89.3}{90.4}{\best{86.3}}
& \rvals{97.3}{92.7}{86.5}{45.3}
& \tvals{99.3}{\best{55.9}}{\best{54.3}}
& \tvals{93.3}{98.2}{94.8} \\

\rowoursm
\cellcolor{white} & GemiAD(DINOv3)
& \rvals{86.0}{74.0}{61.2}{\best{38.0}}
& \tvals{91.1}{35.0}{43.7}
& \tvals{87.8}{87.6}{86.0}
& \rvals{\best{97.4}}{92.8}{86.7}{\best{45.9}}
& \tvals{\best{99.4}}{48.6}{53.3}
& \tvals{95.4}{98.8}{95.6} \\

\rowoursmf
\cellcolor{white} & GemiAD-F(CLIP)
& \rvals{88.4}{77.4}{67.9}{33.7}
& \tvals{97.6}{37.0}{41.0}
& \tvals{85.9}{88.1}{85.3}
& \rvals{97.3}{92.4}{86.1}{45.3}
& \tvals{99.3}{49.2}{52.9}
& \tvals{95.5}{98.8}{95.5} \\

\rowoursmf
\cellcolor{white} & GemiAD-F(DINOv1)
& \rvals{\best{92.8}}{\best{83.2}}{\best{73.9}}{37.7}
& \tvals{\best{98.4}}{\best{48.9}}{\best{51.0}}
& \tvals{\best{90.1}}{\best{91.0}}{\best{86.3}}
& \rvals{\best{97.4}}{\best{92.9}}{86.7}{\best{45.9}}
& \tvals{99.3}{55.2}{53.9}
& \tvals{94.8}{98.6}{95.4} \\

\rowoursmf
\cellcolor{white}\multirow{-8}{*}{\rot{RGB+Text}} & GemiAD-F(DINOv3)
& \rvals{91.5}{82.6}{72.3}{\best{38.0}}
& \tvals{97.9}{41.2}{45.9}
& \tvals{89.5}{90.1}{86.2}
& \rvals{\best{97.4}}{92.8}{\best{86.9}}{\best{45.9}}
& \tvals{\best{99.4}}{50.1}{53.9}
& \tvals{\best{95.7}}{\best{98.9}}{\best{95.8}} \\

\midrule

& BTF\(^{+}\) \cite{btf}
& \rvals{--}{--}{--}{--}
& \tvals{--}{--}{--}
& \tvals{--}{--}{--}
& \rvals{95.9}{--}{--}{38.3}
& \tvals{--}{--}{--}
& \tvals{86.5}{--}{--} \\

& AST \cite{ast}
& \rvals{74.4}{57.0}{44.4}{14.9}
& \tvals{92.0}{--}{--}
& \tvals{78.0}{--}{--}
& \rvals{94.4}{--}{--}{39.8}
& \tvals{--}{--}{--}
& \tvals{93.7}{--}{--} \\

& M3DM \cite{m3dm}
& \rvals{87.9}{\second{77.1}}{\second{67.8}}{34.5}
& \tvals{97.7}{--}{--}
& \tvals{86.3}{--}{--}
& \rvals{96.2}{91.3}{84.4}{43.5}
& \tvals{99.1}{--}{--}
& \tvals{94.5}{--}{--} \\

& CFM \cite{cfm}
& \rvals{88.4}{77.0}{67.1}{33.7}
& \tvals{97.0}{\second{39.6}}{\second{45.0}}
& \tvals{82.6}{\second{85.8}}{\second{80.3}}
& \rvals{97.1}{\second{92.1}}{\second{85.7}}{45.7}
& \tvals{99.3}{\best{\second{60.7}}}{\best{\second{59.5}}}
& \tvals{95.1}{\second{98.7}}{\second{95.4}} \\

& CFM$^{\dagger}$ \cite{cfm}
& \rvals{88.3}{76.8}{66.8}{33.5}
& \tvals{96.9}{\second{39.6}}{\second{45.0}}
& \tvals{81.8}{85.0}{79.0}
& \rvals{96.9}{\second{92.1}}{85.6}{45.3}
& \tvals{99.0}{60.1}{58.8}
& \tvals{95.0}{\second{98.7}}{94.9} \\

& G2SF \cite{g2sf}
& \rvals{\second{89.8}}{--}{--}{\second{35.7}}
& \tvals{\second{98.2}}{--}{--}
& \tvals{\second{90.2}}{--}{--}
& \rvals{\best{\second{97.9}}}{--}{--}{\second{46.8}}
& \tvals{\best{\second{99.7}}}{--}{--}
& \tvals{\second{97.1}}{--}{--} \\

\cmidrule(lr){3-8}
\rowoursm
\cellcolor{white} & GemiAD(CLIP)
& \rvals{91.4}{81.5}{71.5}{35.0}
& \tvals{98.1}{37.2}{41.8}
& \tvals{88.1}{89.8}{85.0}
& \rvals{97.3}{92.4}{86.1}{45.1}
& \tvals{99.3}{43.2}{47.6}
& \tvals{95.5}{98.8}{95.6} \\

\rowoursm
\cellcolor{white} & GemiAD(DINOv1)
& \rvals{92.8}{83.7}{74.3}{37.3}
& \tvals{98.4}{49.3}{50.4}
& \tvals{90.1}{91.5}{87.0}
& \rvals{97.5}{93.1}{87.2}{46.6}
& \tvals{99.4}{57.3}{54.8}
& \tvals{94.3}{98.4}{95.4} \\

\rowoursm
\cellcolor{white} & GemiAD(DINOv3)
& \rvals{92.9}{83.5}{74.2}{36.5}
& \tvals{98.5}{41.4}{45.8}
& \tvals{88.8}{91.0}{87.0}
& \rvals{97.4}{92.8}{86.6}{45.5}
& \tvals{99.4}{45.6}{47.3}
& \tvals{95.7}{98.8}{\best{95.9}} \\

\rowoursmf
\cellcolor{white} & GemiAD-F(CLIP)
& \rvals{91.4}{81.5}{71.6}{35.1}
& \tvals{98.1}{40.0}{43.5}
& \tvals{88.5}{89.9}{85.2}
& \rvals{97.3}{92.4}{86.2}{45.3}
& \tvals{99.3}{46.9}{51.0}
& \tvals{95.3}{98.7}{95.6} \\

\rowoursmf
\cellcolor{white} & GemiAD-F(DINOv1)
& \rvals{\best{93.1}}{\best{84.6}}{\best{76.0}}{\best{38.6}}
& \tvals{\best{98.7}}{\best{50.7}}{\best{51.7}}
& \tvals{\best{91.6}}{\best{91.8}}{\best{88.5}}
& \rvals{97.5}{\best{93.2}}{\best{87.4}}{46.5}
& \tvals{99.4}{57.7}{55.9}
& \tvals{95.5}{98.8}{95.8} \\

\rowoursmf
\cellcolor{white}\multirow{-12}{*}{\rot{RGB+Point}} & GemiAD-F(DINOv3)
& \rvals{92.9}{83.5}{74.0}{36.5}
& \tvals{98.5}{42.6}{46.7}
& \tvals{89.1}{91.2}{87.0}
& \rvals{97.5}{92.5}{86.8}{\best{47.1}}
& \tvals{\best{99.7}}{58.9}{55.8}
& \tvals{\best{97.3}}{\best{98.9}}{95.8} \\

\midrule

& CFM+AdaCLIP$_m$
& \rvals{87.6}{74.8}{64.3}{30.7}
& \tvals{97.0}{31.8}{37.6}
& \tvals{84.2}{86.6}{81.5}
& \rvals{96.8}{91.1}{83.5}{40.4}
& \tvals{99.2}{46.2}{48.8}
& \tvals{\second{93.3}}{\second{98.2}}{\second{94.5}} \\

& CFM+AdaCLIP$_v$
& \rvals{88.3}{76.4}{66.1}{31.7}
& \tvals{97.0}{33.8}{39.6}
& \tvals{84.1}{86.0}{81.9}
& \rvals{96.7}{90.8}{83.1}{40.2}
& \tvals{99.1}{44.7}{47.9}
& \tvals{92.9}{98.1}{94.0} \\

& CFM$^{\dagger}$+AdaCLIP$^{\dagger}$
& \rvals{\second{88.6}}{\second{77.3}}{67.5}{33.5}
& \tvals{97.0}{39.1}{\second{45.7}}
& \tvals{\second{84.4}}{86.4}{\second{82.8}}
& \rvals{\second{97.1}}{91.1}{84.6}{\second{45.6}}
& \tvals{\second{99.3}}{\second{59.4}}{\second{58.9}}
& \tvals{91.9}{97.6}{93.7} \\

& CFM+AnomCLIP$_m$
& \rvals{85.7}{70.6}{57.9}{26.3}
& \tvals{97.1}{33.8}{36.6}
& \tvals{82.5}{85.8}{80.5}
& \rvals{95.5}{87.0}{76.5}{34.1}
& \tvals{98.9}{34.2}{37.6}
& \tvals{90.6}{97.3}{93.1} \\

& CFM+AnomCLIP$_v$
& \rvals{87.9}{75.9}{65.7}{30.9}
& \tvals{\second{97.3}}{33.0}{36.6}
& \tvals{83.4}{\second{87.0}}{81.3}
& \rvals{96.3}{89.5}{80.8}{37.5}
& \tvals{99.0}{33.8}{37.8}
& \tvals{91.2}{97.6}{93.1} \\

& CFM$^{\dagger}$+AnomCLIP$^{\dagger}$
& \rvals{88.5}{\second{77.3}}{\second{67.6}}{\second{33.9}}
& \tvals{97.0}{\second{39.2}}{44.6}
& \tvals{81.8}{84.0}{80.1}
& \rvals{\second{97.1}}{\second{92.1}}{\second{85.6}}{45.4}
& \tvals{\second{99.3}}{57.1}{57.8}
& \tvals{86.7}{96.2}{92.7} \\

\cmidrule(lr){3-8}
\rowoursm
\cellcolor{white} & GemiAD(CLIP)
& \rvals{91.5}{81.3}{71.1}{34.6}
& \tvals{98.2}{36.9}{41.1}
& \tvals{87.7}{89.7}{84.9}
& \rvals{97.4}{92.6}{86.4}{45.4}
& \tvals{99.3}{44.7}{49.4}
& \tvals{95.5}{98.8}{95.5} \\

\rowoursm
\cellcolor{white} & GemiAD(DINOv1)
& \rvals{93.3}{84.5}{75.6}{\best{38.8}}
& \tvals{\best{98.7}}{\best{51.0}}{51.3}
& \tvals{\best{91.2}}{\best{92.0}}{87.9}
& \rvals{97.4}{92.8}{86.5}{45.9}
& \tvals{99.3}{55.6}{54.0}
& \tvals{95.5}{98.8}{95.8} \\

\rowoursm
\cellcolor{white} & GemiAD(DINOv3)
& \rvals{93.0}{83.9}{74.6}{37.0}
& \tvals{\best{98.7}}{42.2}{45.9}
& \tvals{89.1}{91.3}{87.9}
& \rvals{97.5}{93.0}{86.9}{46.1}
& \tvals{99.5}{47.1}{49.9}
& \tvals{95.6}{98.8}{95.8} \\

\rowoursmf
\cellcolor{white} & GemiAD-F(CLIP)
& \rvals{91.5}{81.3}{71.2}{34.8}
& \tvals{98.2}{39.8}{42.9}
& \tvals{89.1}{90.4}{85.7}
& \rvals{97.4}{92.7}{86.5}{45.5}
& \tvals{99.4}{47.5}{51.4}
& \tvals{95.6}{98.8}{95.7} \\

\rowoursmf
\cellcolor{white} & GemiAD-F(DINOv1)
& \rvals{\best{93.5}}{\best{84.8}}{\best{75.9}}{38.7}
& \tvals{\best{98.7}}{50.6}{\best{51.5}}
& \tvals{\best{91.2}}{\best{92.0}}{87.9}
& \rvals{97.5}{\best{93.2}}{\best{87.3}}{46.3}
& \tvals{99.4}{57.6}{56.6}
& \tvals{95.5}{98.8}{95.8} \\

\rowoursmf
\cellcolor{white}\multirow{-12}{*}{\rot{RGB+Point+Text}} & GemiAD-F(DINOv3)
& \rvals{93.0}{83.6}{73.8}{36.4}
& \tvals{98.5}{42.5}{46.6}
& \tvals{89.8}{91.4}{\best{88.0}}
& \rvals{\best{97.7}}{93.0}{87.0}{\textbf{47.3}}
& \tvals{\best{99.8}}{\textbf{60.1}}{\textbf{59.3}}
& \tvals{\best{97.9}}{\best{98.9}}{\best{96.3}} \\

\bottomrule
\end{tabularx}
}
\vspace{-3.0mm}
\end{table*}

\subsection{Complete-to-Reduced Training and Inference}
\label{sec:training_inference}

Complete-to-reduced training jointly optimizes GemiAD and
GemiAD-F end to end under RPT and reduced inputs.
They share modality-specific adaptors and the matching encoder,
with their respective decoders reused across configurations.
Training queries and normal-reference banks use only samples
permitted by the data-availability setting.
SyncSoftMix provides normal and synthetic-anomaly queries labeled
\(\thickmuskip=3mu Y=gB\) (Sec.~\ref{sec:syncsoftmix}).
In ZS, real auxiliary anomalies are also used without mixing,
with their ground-truth masks as \(Y\).
At each iteration, we uniformly sample a reduced configuration
\(s\in\{\mathrm{RP},\mathrm{RT},\mathrm R,\mathrm P\}\)
for modality dropout before feature adaptation.
We build the corresponding normal-reference bank only for
\(s\in\{\mathrm R,\mathrm P\}\).
We process the same query under RPT and \(s\), supervising
both outputs with the same localization mask \(Y\).

\(\operatorname{Up}\) upsamples predictions from the
\(H'\times W'\) matching grid to the \(H\times W\) label grid.
Interpolated masks are binarized by setting positive values
to one and all others to zero~\cite{dinomaly}.
For an anomaly-probability map \(\widehat Y\) and binary mask \(Y\),
we use the focal--Dice loss
\(\ell_{\mathrm{seg}}(\widehat Y,Y)=
\mathcal L_{\mathrm{focal}}(\widehat Y,Y)
+\mathcal L_{\mathrm{dice}}(\widehat Y,Y)\)
~\cite{focalloss,diceloss}.
We jointly optimize all trainable parameters over the full
label grid:
\begin{equation}
\mathcal L
=\sum_{t\in\{\mathrm{RPT},s\}}
\Bigl[
\ell_{\mathrm{seg}}(\operatorname{Up}(M_{\mathrm M}^{t}),Y)
+\ell_{\mathrm{seg}}(\operatorname{Up}(M_{\mathrm F}^{t}),Y)
\Bigr].
\label{eq:scope_shared_objective}
\end{equation}

At inference, we construct candidates for the matching types
\(\mathcal B_s\) using available observations and references
permitted by the model's data-availability setting.
We zero only the direct map at matching-grid locations with no
valid matching type, then upsample both anomaly maps
\(M_{\mathrm M}^{s}\) and \(M_{\mathrm F}^{s}\) to image resolution
using \(\operatorname{Up}\) in
Eq.~\eqref{eq:scope_shared_objective} for evaluation.

\begin{table*}[!t]
\caption{FS-Multi results on Eyecandies and MVTec 3D-AD at \(224^{2}\) RGB resolution.
Each RPT-trained multiclass model provides GemiAD and GemiAD-F predictions
across categories and RPT, RP, and RT inputs.
Results are averaged over ten categories per dataset.}
\label{tab:fs_multi_shared}
\vspace{-3.0mm}
\centering
{\scriptsize
\setlength{\tabcolsep}{1.6pt}
\renewcommand{\arraystretch}{0.7}
\setlength{\heavyrulewidth}{0.14em} 
\begin{tabularx}{\textwidth}{@{}>{\centering\arraybackslash}m{0.34cm}>{\raggedright\arraybackslash}p{2.55cm}|RTT|RTT@{}}
\toprule
\noalign{\vskip -0.4mm}
& Datasets $\rightarrow$
& \multicolumn{3}{c|}{Eyecandies}
& \multicolumn{3}{c}{MVTec 3D-AD} \\
\noalign{\vskip -0.4mm}
\cmidrule(lr){3-5}\cmidrule(lr){6-8}
\noalign{\vskip -0.4mm}
& Metrics $\rightarrow$
& Region-level & Pixel-level & Image-level
& Region-level & Pixel-level & Image-level \\
\noalign{\vskip -0.4mm}
\cmidrule(lr){3-5}\cmidrule(lr){6-8}
\noalign{\vskip -0.4mm}
& Method $\downarrow$
& @30\,/\,@10\,/\,@5\,/\,@1
& AUC\,/\,AP\,/\,F1
& AUC\,/\,AP\,/\,F1
& @30\,/\,@10\,/\,@5\,/\,@1
& AUC\,/\,AP\,/\,F1
& AUC\,/\,AP\,/\,F1 \\
\noalign{\vskip -0.4mm}
\midrule

& AdaCLIP$^{\dagger}$ \cite{adaclip}
& \rvals{60.5}{\second{48.3}}{\second{40.9}}{\second{19.5}}
& \tvals{83.5}{\second{16.5}}{\second{26.6}}
& \tvals{\second{74.8}}{\second{78.1}}{\second{74.8}}
& \rvals{\second{84.5}}{\second{71.0}}{\second{58.7}}{\second{23.7}}
& \tvals{\second{94.4}}{\second{16.4}}{\second{25.3}}
& \tvals{\second{66.4}}{\second{88.5}}{\second{89.1}} \\

& AnomCLIP$^{\dagger}$ \cite{anomalyclip}
& \rvals{\second{65.6}}{46.3}{35.9}{13.7}
& \tvals{\second{88.6}}{9.9}{19.9}
& \tvals{73.7}{75.1}{73.5}
& \rvals{70.4}{48.7}{38.1}{15.3}
& \tvals{89.9}{7.7}{16.2}
& \tvals{59.0}{85.2}{88.3} \\

\cmidrule(lr){3-8}
\rowoursm
\cellcolor{white} & GemiAD(CLIP)
& \rvals{87.6}{74.5}{63.4}{30.8}
& \tvals{96.9}{31.6}{36.9}
& \tvals{83.8}{85.7}{82.2}
& \rvals{94.8}{85.9}{77.4}{38.3}
& \tvals{98.5}{43.9}{49.1}
& \tvals{84.7}{95.4}{92.0} \\

\rowoursm
\cellcolor{white} & GemiAD(DINOv1)
& \rvals{85.7}{73.6}{65.3}{33.2}
& \tvals{96.9}{39.8}{42.9}
& \tvals{87.6}{88.8}{84.7}
& \rvals{95.0}{86.5}{78.3}{39.1}
& \tvals{98.5}{47.0}{50.6}
& \tvals{86.0}{96.0}{92.3} \\

\rowoursm
\cellcolor{white} & GemiAD(DINOv3)
& \rvals{86.2}{75.4}{60.8}{26.8}
& \tvals{90.6}{24.2}{38.6}
& \tvals{78.4}{76.9}{76.8}
& \rvals{94.9}{86.3}{77.8}{38.6}
& \tvals{98.5}{44.5}{49.9}
& \tvals{85.8}{95.8}{92.0} \\

\rowoursmf
\cellcolor{white} & GemiAD-F(CLIP)
& \rvals{\best{87.7}}{74.4}{63.3}{30.6}
& \tvals{96.9}{31.0}{36.6}
& \tvals{83.8}{85.7}{82.2}
& \rvals{95.2}{87.1}{79.0}{39.5}
& \tvals{98.6}{\best{47.9}}{51.4}
& \tvals{85.6}{95.8}{92.1} \\

\rowoursmf
\cellcolor{white} & GemiAD-F(DINOv1)
& \rvals{\best{87.7}}{\best{76.3}}{\best{68.0}}{\best{34.8}}
& \tvals{\best{97.1}}{\best{42.1}}{\best{45.0}}
& \tvals{\best{89.1}}{\best{90.1}}{\best{85.9}}
& \rvals{\best{95.5}}{\best{87.7}}{\best{79.9}}{\best{40.5}}
& \tvals{\best{98.7}}{46.0}{49.0}
& \tvals{\best{86.9}}{\best{96.3}}{\best{92.5}} \\

\rowoursmf
\cellcolor{white}\multirow{-8}{*}{\rot{RGB+Text}} & GemiAD-F(DINOv3)
& \rvals{87.3}{76.2}{61.0}{27.4}
& \tvals{91.6}{30.5}{41.0}
& \tvals{83.7}{85.8}{83.6}
& \rvals{95.3}{87.4}{79.3}{39.6}
& \tvals{\best{98.7}}{47.0}{\best{51.9}}
& \tvals{86.3}{96.1}{92.1} \\

\midrule

& CFM \cite{cfm}
& \rvals{\second{87.9}}{\second{75.2}}{\second{64.9}}{\second{31.7}}
& \tvals{96.8}{\second{38.1}}{\second{43.7}}
& \tvals{\second{80.5}}{\second{83.1}}{\second{78.3}}
& \rvals{94.5}{85.3}{76.7}{38.4}
& \tvals{98.4}{48.0}{48.9}
& \tvals{83.7}{95.1}{91.8} \\

& CFM$^{\dagger}$ \cite{cfm}
& \rvals{87.6}{74.0}{62.9}{29.9}
& \tvals{\second{96.9}}{36.2}{41.8}
& \tvals{79.3}{81.7}{78.2}
& \rvals{\second{95.1}}{\second{86.7}}{\second{78.5}}{\second{39.8}}
& \tvals{\second{98.6}}{\best{\second{50.8}}}{\second{51.3}}
& \tvals{\second{84.8}}{\second{95.6}}{\second{92.2}} \\

\cmidrule(lr){3-8}
\rowoursm
\cellcolor{white} & GemiAD(CLIP)
& \rvals{87.6}{74.6}{63.6}{30.6}
& \tvals{96.9}{30.0}{37.2}
& \tvals{83.5}{85.7}{81.5}
& \rvals{95.4}{87.4}{79.2}{39.3}
& \tvals{98.6}{41.1}{47.7}
& \tvals{85.9}{95.6}{92.4} \\

\rowoursm
\cellcolor{white} & GemiAD(DINOv1)
& \rvals{89.0}{77.8}{69.0}{34.4}
& \tvals{97.5}{40.4}{43.2}
& \tvals{88.6}{89.5}{85.0}
& \rvals{95.0}{86.6}{78.5}{39.4}
& \tvals{98.5}{47.1}{50.6}
& \tvals{86.6}{96.2}{92.3} \\

\rowoursm
\cellcolor{white} & GemiAD(DINOv3)
& \rvals{\best{90.7}}{\best{80.9}}{\best{71.2}}{\best{34.7}}
& \tvals{\best{98.1}}{39.0}{43.6}
& \tvals{86.8}{88.7}{85.2}
& \rvals{95.7}{88.3}{80.3}{40.5}
& \tvals{98.7}{43.5}{49.8}
& \tvals{\best{87.5}}{96.3}{\best{92.6}} \\

\rowoursmf
\cellcolor{white} & GemiAD-F(CLIP)
& \rvals{87.6}{74.6}{63.5}{30.5}
& \tvals{96.9}{29.7}{36.5}
& \tvals{83.5}{85.7}{81.5}
& \rvals{95.6}{88.3}{80.5}{40.6}
& \tvals{\best{98.8}}{48.2}{51.0}
& \tvals{86.2}{96.0}{92.1} \\

\rowoursmf
\cellcolor{white} & GemiAD-F(DINOv1)
& \rvals{89.4}{78.3}{69.0}{34.4}
& \tvals{97.4}{\best{41.4}}{\best{43.9}}
& \tvals{\best{88.8}}{\best{89.8}}{\best{85.4}}
& \rvals{95.7}{88.4}{80.8}{41.3}
& \tvals{\best{98.8}}{46.2}{48.5}
& \tvals{\best{87.5}}{\best{96.5}}{\best{92.6}} \\

\rowoursmf
\cellcolor{white}\multirow{-8}{*}{\rot{RGB+Point}} & GemiAD-F(DINOv3)
& \rvals{90.6}{80.6}{70.7}{34.1}
& \tvals{98.0}{35.0}{40.3}
& \tvals{86.8}{88.7}{85.2}
& \rvals{\best{95.9}}{\best{89.1}}{\best{81.5}}{\best{41.8}}
& \tvals{\best{98.8}}{49.3}{\best{52.4}}
& \tvals{87.3}{96.3}{92.4} \\

\midrule

& CFM+AdaCLIP$_m$
& \rvals{87.0}{73.0}{61.5}{27.7}
& \tvals{96.8}{25.4}{33.1}
& \tvals{\second{82.2}}{83.3}{79.4}
& \rvals{\second{94.6}}{85.2}{75.6}{34.9}
& \tvals{\second{98.5}}{35.7}{41.3}
& \tvals{81.3}{94.0}{91.3} \\

& CFM+AdaCLIP$_v$
& \rvals{\second{87.6}}{\second{74.2}}{63.0}{28.2}
& \tvals{96.7}{30.9}{37.3}
& \tvals{82.0}{83.6}{79.8}
& \rvals{94.3}{84.3}{73.7}{32.5}
& \tvals{98.3}{35.2}{40.3}
& \tvals{\second{84.8}}{95.3}{\second{91.7}} \\

& CFM$^{\dagger}$+AdaCLIP$^{\dagger}$
& \rvals{87.5}{\second{74.2}}{\second{63.5}}{29.8}
& \tvals{96.7}{36.4}{\second{43.1}}
& \tvals{81.7}{\second{84.4}}{79.6}
& \rvals{94.1}{\second{85.3}}{\second{76.7}}{\second{38.1}}
& \tvals{98.0}{47.1}{48.2}
& \tvals{83.5}{95.0}{91.4} \\

& CFM+AnomCLIP$_m$
& \rvals{84.7}{67.8}{54.3}{24.0}
& \tvals{96.5}{25.2}{29.5}
& \tvals{80.1}{82.4}{78.8}
& \rvals{92.8}{80.4}{67.4}{28.2}
& \tvals{98.2}{28.8}{33.3}
& \tvals{82.1}{94.6}{90.8} \\

& CFM+AnomCLIP$_v$
& \rvals{87.5}{74.1}{62.7}{28.2}
& \tvals{\second{97.1}}{24.4}{30.3}
& \tvals{80.9}{83.6}{79.2}
& \rvals{93.8}{82.9}{71.5}{30.5}
& \tvals{98.3}{27.3}{32.5}
& \tvals{84.4}{\second{95.4}}{91.2} \\

& CFM$^{\dagger}$+AnomCLIP$^{\dagger}$
& \rvals{87.5}{\second{74.2}}{\second{63.5}}{\second{30.1}}
& \tvals{96.7}{\second{37.4}}{42.9}
& \tvals{81.2}{82.3}{\second{79.9}}
& \rvals{94.0}{84.9}{75.8}{37.9}
& \tvals{98.0}{\second{47.5}}{\second{48.3}}
& \tvals{75.8}{92.3}{90.1} \\

\cmidrule(lr){3-8}
\rowoursm
\cellcolor{white} & GemiAD(CLIP)
& \rvals{87.9}{74.9}{63.6}{30.8}
& \tvals{97.0}{31.0}{37.2}
& \tvals{83.6}{85.6}{81.7}
& \rvals{95.3}{87.2}{78.9}{39.2}
& \tvals{98.6}{43.1}{48.9}
& \tvals{85.6}{95.6}{92.3} \\

\rowoursm
\cellcolor{white} & GemiAD(DINOv1)
& \rvals{88.8}{77.6}{68.7}{34.3}
& \tvals{97.5}{\best{41.5}}{\best{44.0}}
& \tvals{88.6}{89.5}{85.0}
& \rvals{95.1}{86.7}{78.5}{39.4}
& \tvals{98.5}{47.4}{50.9}
& \tvals{86.3}{96.1}{92.3} \\

\rowoursm
\cellcolor{white} & GemiAD(DINOv3)
& \rvals{\best{90.7}}{\best{80.9}}{\best{71.2}}{\best{34.7}}
& \tvals{\best{98.1}}{38.3}{43.6}
& \tvals{86.7}{88.2}{85.2}
& \rvals{95.6}{88.0}{80.0}{40.3}
& \tvals{98.7}{45.1}{51.0}
& \tvals{86.7}{96.1}{92.4} \\

\rowoursmf
\cellcolor{white} & GemiAD-F(CLIP)
& \rvals{87.9}{74.8}{63.6}{30.6}
& \tvals{96.9}{30.6}{36.8}
& \tvals{83.8}{85.7}{81.7}
& \rvals{95.6}{88.1}{80.1}{40.3}
& \tvals{98.7}{48.6}{51.6}
& \tvals{86.0}{96.0}{92.1} \\

\rowoursmf
\cellcolor{white} & GemiAD-F(DINOv1)
& \rvals{89.5}{78.5}{69.3}{34.4}
& \tvals{97.6}{40.5}{43.5}
& \tvals{\best{88.8}}{\best{89.8}}{85.4}
& \rvals{95.7}{88.4}{80.8}{41.3}
& \tvals{98.7}{46.7}{49.2}
& \tvals{\best{87.3}}{\best{96.5}}{\best{92.5}} \\

\rowoursmf
\cellcolor{white}\multirow{-12}{*}{\rot{RGB+Point+Text}} & GemiAD-F(DINOv3)
& \rvals{90.6}{80.7}{71.0}{\best{34.7}}
& \tvals{98.0}{36.7}{40.8}
& \tvals{86.9}{88.3}{\best{85.5}}
& \rvals{\best{95.9}}{\best{88.8}}{\best{81.2}}{\best{41.7}}
& \tvals{\best{98.8}}{\best{49.3}}{\best{53.0}}
& \tvals{86.8}{96.2}{92.3} \\

\bottomrule
\end{tabularx}
}
\vspace{-3.0mm}
\end{table*}

\section{Experiments}

\subsection{Experimental Setup}
\label{sec:experimental_setup}

\subsubsection{Evaluation Overview}

We evaluate GemiAD for generalized MIAD across five test-input configurations and
four data-availability settings against the constructed RPT pipelines
and corresponding two- and single-modality baselines  
(Tables~\ref{tab:full_one_for_one}--\ref{tab:t3t1_with_reported_baselines}),
with higher-resolution zero-shot comparisons
(Table~\ref{tab:highres_336_comparison_vertical}).
With test inputs fixed, we compare complete-to-reduced training
with training on test-available modalities alone
(Tables~\ref{tab:train3_test2_ablation_summary}
and~\ref{tab:train3_test1_ablation_summary}).
We also provide comprehensive component ablations, qualitative comparisons,
and computational cost analysis.

\subsubsection{Datasets and Data-Availability Settings}
\label{sec:datasets_data_availability}

We evaluate GemiAD on MVTec 3D-AD~\cite{mvtec3d} and
Eyecandies~\cite{eyecan}, two ten-category datasets used in
MIAD~\cite{pami2,muscv2,gsclip,pc2d3,m3dm,cfm,g2sf},
with standard preprocessing.
MVTec 3D-AD provides 2,656/294/1,197 training/validation/test
samples, and Eyecandies provides 1,000 normal training samples
and 50 annotated public test samples per category.
We instantiate the four data-availability settings in
Fig.~\ref{fig:generalized_miad}\subref{fig:fig1_teaser_shot}
as follows.
FS-One trains one model per target category using its normal
training samples and annotated anomaly sources from non-target
categories of the same dataset for SyncSoftMix.
FS-Multi trains one model using normal training samples from all
permitted categories in a dataset and annotated anomaly sources
from the other dataset for SyncSoftMix.
ZS-OVR trains one model per selected auxiliary category using
normal and pixel-labeled anomalous samples from its official
test split~\cite{pointad} and evaluates it on the remaining
categories of the same dataset.
The annotated anomalies also serve as SyncSoftMix sources.
ZS-Cross reuses the ZS-OVR models to evaluate all categories
in the other dataset, without target-side adaptation.

\subsubsection{Test-Input Configurations}

The test-input configurations are RPT (RGB+Point+Text)
for Test-3, RP (RGB+Point) and RT (RGB+Text) for Test-2,
and R (RGB-only) and P (Point-only) for Test-1.
Each RPT-trained model supports all five within
its data-availability setting without retraining.
\(\mathrm{Ta/Tb}\) denotes training with \(a\) modalities
and testing with \(b\) modalities.

\subsubsection{Metrics and Reporting}

We assess \textit{region-level} localization using the area under
the per-region overlap (PRO) curve~\cite{easynet,anomalyclip,g2sf,pointad,zuma,cfm,gsclip,pc2d3},
reported as AUPRO@\(\{30,10,5,1\}\).
The suffix specifies the false-positive rate (FPR) integration
limit in percent, with lower limits imposing stricter
false-positive constraints.
Published PRO/AUPRO results at a 30\% FPR cap in
Tables~\ref{tab:t3t1_with_reported_baselines} and
\ref{tab:highres_336_comparison_vertical} are reported as AUPRO@30.
The \textit{pixel-level} and \textit{image-level} metrics are
P-AUROC/P-AP/P-\(\mathrm{F1}_{\max}\) and
I-AUROC/I-AP/I-\(\mathrm{F1}_{\max}\), respectively,
where \(\mathrm{F1}_{\max}\) is the maximum F1 over decision thresholds.
In tables, AUC and F1 abbreviate AUROC and
\(\mathrm{F1}_{\max}\), respectively.
``--'' indicates unreported or inapplicable results.
For GemiAD variants and \(^{\dagger}\) baselines, we compute
image-level scores by averaging the top 1\% of anomaly-map
values, following~\cite{dinomaly}.
For FS-One and FS-Multi, metrics are macro-averaged over ten categories.
For ZS, metrics are macro-averaged over nine (ZS-OVR) or ten
(ZS-Cross) target categories per model, then averaged equally
across the three auxiliary-category models~\cite{pointad,zuma}.
All values are percentages.
In tables grouped by test-input configuration, the best results
within each block are bold and the strongest non-GemiAD results
are underlined.

\subsubsection{Baselines and Comparison Protocols}
\label{sec:baselines_comparison}

To the best of our knowledge, training and inference with \textbf{three
modalities} (RPT) have not been systematically studied under
our generalized MIAD formulation.
We thus construct RPT pipelines from representative
RP~\cite{cfm} and RT~\cite{adaclip,anomalyclip} detectors.
For each jointly trained pipeline, we minimize the sum of the
original losses of the RP and RT branches.
The \(\dagger\) denotes a pipeline component or standalone
baseline that we retrain for 25 epochs under the corresponding
data-availability setting.
Each retrained detector retains its original backbone, architecture,
and loss function.
Retrained AdaCLIP and AnomalyCLIP (abbr. AnomCLIP) use
SyncSoftMix-based anomaly synthesis from the same permitted
source categories as GemiAD, whereas CFM retains its normal
training paradigm.
We also evaluate pipelines whose RT components use checkpoints
released by the AdaCLIP/AnomalyCLIP authors.
Subscripts \(m\) and \(v\) indicate pretraining on
MVTec AD~\cite{mvtec} and VisA~\cite{visa}, respectively.
At inference, each RPT pipeline averages the anomaly maps
from its two branches with equal weights.
With RPT inputs, GemiAD and GemiAD-F use only RGB--Point and RGB--Text
matching, covering the same modality pairs as the pipelines.

We also compare GemiAD and GemiAD-F with baselines trained and evaluated using
\textbf{two modalities}: RP~\cite{btf,ast,m3dm,cfm,g2sf} or
RT~\cite{adaclip,anomalyclip}.
\textbf{Single-modality} comparisons include
RGB-only~\cite{patchcore,m3dm,lsfa,ast,easynet,adnas,g2sf,pc2d3,mambaad}
and Point-only~\cite{3dst,ast,fpfh,adnas,m3dm,g2sf,lsfa,pc2d3,btf,shapeguided}
versions.
Table~\ref{tab:highres_336_comparison_vertical} additionally
includes zero-shot methods~\cite{pointclipv2,pointad,coop,zuma,gsclip}
and their reported variants.
Unmarked results come from official checkpoint evaluations or
original papers, and \(^{+}\) denotes results from prior
comparative papers.

For comparisons with same-input baselines,
GemiAD\(^{*}\) denotes variants trained only with the one or two
modalities available at inference, enabling assessment of the
framework's effectiveness without additional training modalities.
The \textbf{GemiAD\(^{*}\)}--\textbf{GemiAD} comparison assesses
complete-to-reduced training with test inputs fixed.
The \textbf{GemiAD}--\textbf{GemiAD-F} comparison in
Tables~\ref{tab:full_one_for_one}--\ref{tab:train3_test1_ablation_summary}
evaluates filtering-enhanced prediction using both outputs
of the same trained model.

\subsubsection{Zero-Shot Auxiliary Categories}
\label{sec:zs_auxiliary_categories}
Following~\cite{pointad,pointadplus,zuma}, the auxiliary categories
for ZS-OVR training are
\{cookie, carrot, dowel\} for MVTec 3D-AD and
\{PeppermintCandy, LicoriceSandwich, Confetto\} for Eyecandies.

\begin{table*}[!t]

\caption{ZS-OVR results on Eyecandies and MVTec 3D-AD at \(224^{2}\) RGB resolution.
Each RPT-trained model provides GemiAD and GemiAD-F predictions
under RPT, RP, and RT inputs on the nine categories excluded
from its training.
Following~\cite{pointad,zuma}, metrics are averaged over these
categories for each model, then equally across the three
auxiliary-category models
(Sec.~\ref{sec:zs_auxiliary_categories}).}
\label{tab:zs_ovr_shared}
\vspace{-3.0mm}
\centering
{\scriptsize
\setlength{\tabcolsep}{1.6pt}
\renewcommand{\arraystretch}{0.7}
\setlength{\heavyrulewidth}{0.14em} 
\begin{tabularx}{\textwidth}{@{}>{\centering\arraybackslash}m{0.34cm}>{\raggedright\arraybackslash}p{2.55cm}|RTT|RTT@{}}
\toprule
\noalign{\vskip -0.4mm}
& Datasets $\rightarrow$
& \multicolumn{3}{c|}{Eyecandies}
& \multicolumn{3}{c}{MVTec 3D-AD} \\
\noalign{\vskip -0.4mm}
\cmidrule(lr){3-5}\cmidrule(lr){6-8}
\noalign{\vskip -0.4mm}
& Metrics $\rightarrow$
& Region-level & Pixel-level & Image-level
& Region-level & Pixel-level & Image-level \\
\noalign{\vskip -0.4mm}
\cmidrule(lr){3-5}\cmidrule(lr){6-8}
\noalign{\vskip -0.4mm}
& Method $\downarrow$
& @30\,/\,@10\,/\,@5\,/\,@1
& AUC\,/\,AP\,/\,F1
& AUC\,/\,AP\,/\,F1
& @30\,/\,@10\,/\,@5\,/\,@1
& AUC\,/\,AP\,/\,F1
& AUC\,/\,AP\,/\,F1 \\
\noalign{\vskip -0.4mm}
\midrule

& AdaCLIP$^{\dagger}$ \cite{adaclip}
& \rvals{\second{81.0}}{\second{63.5}}{\second{51.1}}{\second{21.9}}
& \tvals{\second{94.4}}{\second{22.3}}{\second{27.8}}
& \tvals{\best{\second{79.8}}}{\best{\second{81.5}}}{\best{\second{78.9}}}
& \rvals{\second{86.8}}{\second{69.8}}{\second{56.0}}{21.8}
& \tvals{\second{96.1}}{\second{17.8}}{\second{24.3}}
& \tvals{65.5}{87.1}{\second{89.0}} \\

& AnomCLIP$^{\dagger}$ \cite{anomalyclip}
& \rvals{73.6}{52.9}{41.0}{16.7}
& \tvals{92.3}{12.2}{19.6}
& \tvals{72.6}{73.8}{73.1}
& \rvals{86.0}{69.0}{55.9}{\second{23.0}}
& \tvals{95.7}{16.8}{24.1}
& \tvals{\second{68.7}}{\second{89.6}}{88.9} \\

\cmidrule(lr){3-8}
\rowoursm
\cellcolor{white} & GemiAD(CLIP)
& \rvals{\best{86.5}}{\best{72.0}}{\best{59.4}}{25.6}
& \tvals{\best{96.3}}{24.5}{29.7}
& \tvals{75.5}{75.8}{77.3}
& \rvals{89.6}{75.0}{62.1}{25.6}
& \tvals{96.7}{19.2}{25.5}
& \tvals{68.2}{87.9}{90.0} \\

\rowoursm
\cellcolor{white} & GemiAD(DINOv1)
& \rvals{85.8}{70.4}{58.4}{26.4}
& \tvals{96.0}{28.7}{32.2}
& \tvals{77.1}{76.8}{76.2}
& \rvals{90.6}{75.9}{63.8}{27.7}
& \tvals{97.0}{23.8}{29.3}
& \tvals{69.5}{88.1}{89.6} \\

\rowoursm
\cellcolor{white} & GemiAD(DINOv3)
& \rvals{81.8}{62.1}{56.3}{23.0}
& \tvals{88.2}{26.9}{33.4}
& \tvals{77.6}{78.1}{77.6}
& \rvals{83.1}{73.2}{62.8}{27.5}
& \tvals{93.2}{23.3}{30.7}
& \tvals{73.5}{90.4}{90.1} \\

\rowoursmf
\cellcolor{white} & GemiAD-F(CLIP)
& \rvals{86.1}{71.6}{59.2}{25.9}
& \tvals{\best{96.3}}{26.9}{31.5}
& \tvals{77.4}{78.1}{77.7}
& \rvals{90.0}{75.9}{63.5}{26.9}
& \tvals{96.8}{22.2}{28.2}
& \tvals{72.7}{90.4}{90.1} \\

\rowoursmf
\cellcolor{white} & GemiAD-F(DINOv1)
& \rvals{84.7}{70.3}{58.4}{\best{26.5}}
& \tvals{95.5}{\best{29.7}}{33.1}
& \tvals{77.5}{77.5}{76.3}
& \rvals{\best{91.3}}{\best{77.6}}{\best{65.1}}{\best{28.7}}
& \tvals{\best{97.3}}{\best{27.0}}{\best{31.8}}
& \tvals{73.3}{90.0}{90.1} \\

\rowoursmf
\cellcolor{white}\multirow{-8}{*}{\rot{RGB+Text}} & GemiAD-F(DINOv3)
& \rvals{82.8}{63.3}{57.3}{25.0}
& \tvals{93.6}{29.0}{\best{33.9}}
& \tvals{77.5}{79.3}{77.9}
& \rvals{90.2}{76.1}{63.7}{27.8}
& \tvals{97.1}{24.0}{\best{31.8}}
& \tvals{\best{74.1}}{\best{91.0}}{\best{90.4}} \\

\midrule

& CFM \cite{cfm}
& \rvals{64.2}{34.5}{20.8}{5.3}
& \tvals{90.3}{2.7}{5.6}
& \tvals{49.7}{50.3}{\second{68.0}}
& \rvals{\second{74.3}}{43.3}{27.4}{7.9}
& \tvals{\second{91.9}}{4.1}{7.7}
& \tvals{50.0}{80.0}{88.2} \\

& CFM$^{\dagger}$ \cite{cfm}
& \rvals{\second{68.3}}{\second{40.4}}{\second{28.1}}{\second{10.0}}
& \tvals{\second{91.8}}{\second{8.6}}{\second{12.2}}
& \tvals{\second{53.4}}{\second{55.5}}{66.9}
& \rvals{73.7}{\second{44.4}}{\second{30.6}}{\second{10.4}}
& \tvals{91.6}{\second{7.5}}{\second{10.4}}
& \tvals{\second{53.5}}{\second{81.5}}{\second{89.1}} \\

\cmidrule(lr){3-8}
\rowoursm
\cellcolor{white} & GemiAD(CLIP)
& \rvals{87.2}{72.4}{59.4}{25.9}
& \tvals{\best{96.6}}{26.5}{30.9}
& \tvals{76.5}{77.1}{77.8}
& \rvals{89.1}{74.2}{61.2}{25.3}
& \tvals{96.4}{17.8}{24.7}
& \tvals{69.3}{89.0}{90.1} \\

\rowoursm
\cellcolor{white} & GemiAD(DINOv1)
& \rvals{86.1}{71.0}{58.9}{26.6}
& \tvals{96.2}{30.6}{33.6}
& \tvals{78.2}{78.0}{77.6}
& \rvals{91.2}{77.3}{64.9}{28.6}
& \tvals{97.2}{26.0}{31.1}
& \tvals{70.3}{89.0}{89.9} \\

\rowoursm
\cellcolor{white} & GemiAD(DINOv3)
& \rvals{87.3}{\best{73.4}}{\best{61.9}}{\best{28.3}}
& \tvals{96.5}{31.0}{34.8}
& \tvals{80.1}{81.7}{79.2}
& \rvals{\best{92.1}}{\best{79.8}}{68.3}{30.5}
& \tvals{\best{97.6}}{27.4}{33.5}
& \tvals{78.8}{92.8}{91.3} \\

\rowoursmf
\cellcolor{white} & GemiAD-F(CLIP)
& \rvals{87.3}{72.4}{59.3}{26.0}
& \tvals{\best{96.6}}{28.3}{32.1}
& \tvals{78.6}{79.7}{78.6}
& \rvals{89.3}{75.0}{62.7}{27.1}
& \tvals{96.5}{20.4}{27.3}
& \tvals{73.7}{90.9}{90.3} \\

\rowoursmf
\cellcolor{white} & GemiAD-F(DINOv1)
& \rvals{\best{88.0}}{73.1}{59.9}{26.1}
& \tvals{\best{96.6}}{29.3}{33.1}
& \tvals{77.6}{76.5}{76.2}
& \rvals{91.5}{78.2}{66.0}{29.5}
& \tvals{97.3}{27.9}{32.5}
& \tvals{73.3}{90.2}{89.9} \\

\rowoursmf
\cellcolor{white}\multirow{-8}{*}{\rot{RGB+Point}} & GemiAD-F(DINOv3)
& \rvals{87.3}{\best{73.4}}{\best{61.9}}{\best{28.3}}
& \tvals{96.5}{\best{32.2}}{\best{35.6}}
& \tvals{\best{80.7}}{\best{82.3}}{\best{79.4}}
& \rvals{91.5}{79.7}{\best{68.8}}{\best{31.1}}
& \tvals{97.5}{\best{29.0}}{\best{35.4}}
& \tvals{\best{79.4}}{\best{93.1}}{\best{91.5}} \\

\midrule

& CFM+AdaCLIP$_m$
& \rvals{74.7}{53.2}{41.0}{16.8}
& \tvals{93.7}{14.8}{23.8}
& \tvals{69.2}{70.2}{70.7}
& \rvals{83.2}{60.4}{47.0}{19.1}
& \tvals{95.2}{20.6}{\second{29.5}}
& \tvals{69.5}{89.6}{89.3} \\

& CFM+AdaCLIP$_v$
& \rvals{71.7}{45.9}{32.1}{11.2}
& \tvals{92.4}{8.2}{13.2}
& \tvals{71.0}{72.0}{70.6}
& \rvals{81.5}{57.0}{41.0}{13.5}
& \tvals{94.0}{10.1}{15.6}
& \tvals{70.1}{89.5}{88.9} \\

& CFM$^{\dagger}$+AdaCLIP$^{\dagger}$
& \rvals{76.1}{55.5}{43.3}{17.9}
& \tvals{93.9}{\second{17.5}}{\second{24.2}}
& \tvals{\second{78.3}}{\second{78.9}}{\second{78.1}}
& \rvals{84.6}{64.5}{50.5}{20.1}
& \tvals{94.9}{16.5}{22.8}
& \tvals{66.9}{87.1}{\second{89.5}} \\

& CFM+AnomCLIP$_m$
& \rvals{\second{79.2}}{59.0}{45.3}{18.2}
& \tvals{\second{95.6}}{\second{17.5}}{23.6}
& \tvals{68.9}{70.0}{71.0}
& \rvals{\second{87.7}}{70.9}{57.4}{22.9}
& \tvals{\second{96.6}}{\second{21.4}}{27.9}
& \tvals{70.3}{90.0}{88.7} \\

& CFM+AnomCLIP$_v$
& \rvals{78.8}{\second{59.5}}{\second{47.7}}{\second{20.5}}
& \tvals{95.1}{15.6}{23.3}
& \tvals{71.0}{71.4}{72.5}
& \rvals{87.0}{68.9}{55.2}{22.4}
& \tvals{96.0}{17.7}{24.7}
& \tvals{\second{71.2}}{\second{90.2}}{88.9} \\

& CFM$^{\dagger}$+AnomCLIP$^{\dagger}$
& \rvals{72.9}{50.4}{38.3}{15.4}
& \tvals{92.8}{12.6}{18.6}
& \tvals{69.9}{70.4}{72.6}
& \rvals{\second{87.7}}{\second{71.1}}{\second{58.5}}{\second{25.0}}
& \tvals{96.0}{19.7}{26.6}
& \tvals{70.0}{89.8}{89.3} \\

\cmidrule(lr){3-8}
\rowoursm
\cellcolor{white} & GemiAD(CLIP)
& \rvals{\best{87.3}}{72.5}{59.7}{25.9}
& \tvals{\best{96.6}}{26.1}{30.7}
& \tvals{76.0}{76.8}{77.7}
& \rvals{89.9}{75.7}{63.0}{26.4}
& \tvals{96.7}{19.7}{26.3}
& \tvals{69.4}{88.8}{90.3} \\

\rowoursm
\cellcolor{white} & GemiAD(DINOv1)
& \rvals{86.0}{70.9}{58.7}{26.5}
& \tvals{96.2}{30.3}{33.1}
& \tvals{77.9}{77.7}{77.1}
& \rvals{91.2}{77.2}{64.8}{28.4}
& \tvals{97.2}{26.2}{31.2}
& \tvals{72.3}{89.8}{89.9} \\

\rowoursm
\cellcolor{white} & GemiAD(DINOv3)
& \rvals{\best{87.3}}{\best{73.4}}{61.8}{28.2}
& \tvals{96.5}{30.8}{34.7}
& \tvals{80.1}{81.7}{79.3}
& \rvals{93.0}{81.7}{70.1}{31.1}
& \tvals{\best{98.0}}{27.2}{33.1}
& \tvals{77.0}{92.1}{91.1} \\

\rowoursmf
\cellcolor{white} & GemiAD-F(CLIP)
& \rvals{87.1}{72.5}{59.6}{26.1}
& \tvals{\best{96.6}}{28.2}{32.1}
& \tvals{79.2}{80.1}{79.2}
& \rvals{90.2}{76.5}{64.5}{28.2}
& \tvals{96.8}{22.4}{29.0}
& \tvals{75.3}{91.6}{90.4} \\

\rowoursmf
\cellcolor{white} & GemiAD-F(DINOv1)
& \rvals{86.4}{71.8}{59.8}{26.8}
& \tvals{96.2}{31.7}{34.3}
& \tvals{78.8}{79.1}{77.8}
& \rvals{91.5}{78.0}{65.8}{29.2}
& \tvals{97.3}{27.5}{32.2}
& \tvals{73.5}{90.3}{90.2} \\

\rowoursmf
\cellcolor{white}\multirow{-12}{*}{\rot{RGB+Point+Text}} & GemiAD-F(DINOv3)
& \rvals{\best{87.3}}{\best{73.4}}{\best{61.9}}{\best{28.5}}
& \tvals{96.5}{\best{32.5}}{\best{36.0}}
& \tvals{\best{81.5}}{\best{83.4}}{\best{80.8}}
& \rvals{\best{93.1}}{\best{82.2}}{\best{71.1}}{\best{32.1}}
& \tvals{\best{98.0}}{\best{29.4}}{\best{35.5}}
& \tvals{\best{78.7}}{\best{93.0}}{\best{91.2}} \\

\bottomrule
\end{tabularx}
}
\vspace{-3.0mm}
\end{table*}

\subsubsection{Implementation Details}
\label{sec:implementation_details}

Unless otherwise stated, we use \(224\times224\) RGB images
following~\cite{m3dm,cfm,g2sf}, with frozen RGB, Point,
and Text encoders.
For the higher-resolution comparison in
Table~\ref{tab:highres_336_comparison_vertical}, we retrain
and evaluate GemiAD at \(336\times336\).
Following~\cite{cfm,m3dm}, Point features are interpolated
to the input points and projected onto the image plane at each
image resolution.
GemiAD and \(^{\dagger}\) baselines are trained for 25 epochs
with AdamW, a batch size of 8, a learning rate of
\(5\times10^{-5}\), and weight decay of \(10^{-4}\).
RGB--Point and same-modality normal-reference matching share
the candidate budget \(n=48\) (Sec.~\ref{sec:relation_construction}).
We use the same OT configuration and other hyperparameters
across datasets, data-availability settings, and test-input
configurations.
More details appear in the supplement.

\subsection{Complete and Reduced Multimodal Testing}
\label{sec:main_results}

Tables~\ref{tab:full_one_for_one}--\ref{tab:zero_cross} report
GemiAD and GemiAD-F results under \textit{complete RPT and
reduced RP/RT inputs} across the \textit{four data-availability settings}.
Within its data-availability setting, each RPT-trained model
provides both predictions across these inputs without retraining.
For complete inputs, we compare GemiAD with constructed RPT
pipelines (Sec.~\ref{sec:baselines_comparison}).
GemiAD predicts from shared matching representations, whereas
the pipelines average RP/RT anomaly maps.
For RP/RT inputs, we compare with baselines trained and tested
with the corresponding two modalities.
Since RGB serves as a bridge between RP and RT matching,
we comprehensively evaluate CLIP~\cite{clipac}, DINOv1~\cite{dino},
and DINOv3~\cite{dinov3} RGB backbones.

The results highlight \textbf{three main findings}:
(1) GemiAD demonstrates overall superiority over the corresponding
baselines in anomaly detection and localization with complete
and reduced inputs.
(2) The gains with all three RGB backbones support a common framework
and training strategy across visual encoders and data-availability
settings.
(3) GemiAD-F further improves prediction through spatial filtering,
with both predictions from one jointly trained model.
In Sec.~\ref{sec:controlled_modality}, we further compare
GemiAD\(^{*}\), trained only on test-available modalities, 
with corresponding baselines to validate the framework,
and with GemiAD to quantify the additional gains from jointly
exploiting richer training information.

\begin{figure*}[!t]
  \centering
  \includegraphics[width=\textwidth]{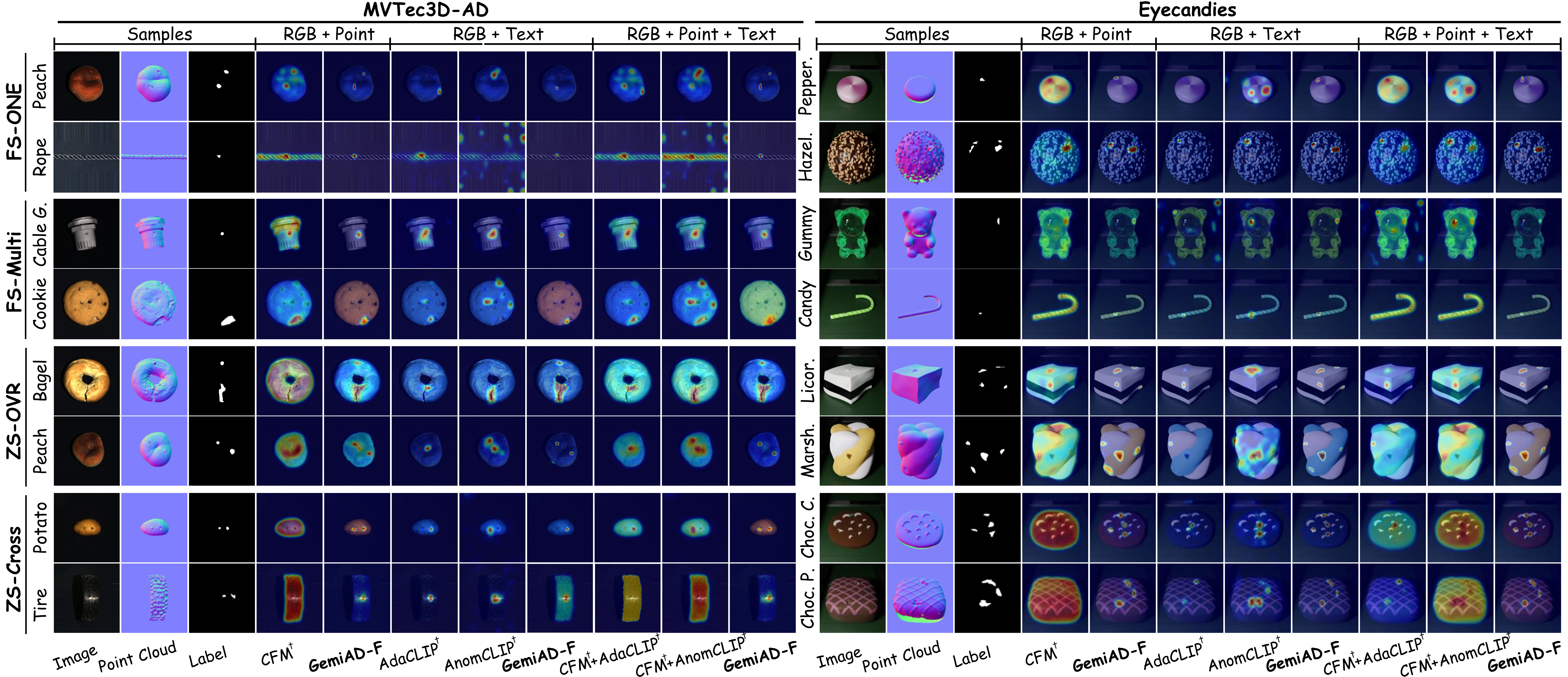}
  \vspace{-8.0mm}
\caption{Qualitative anomaly localization across four data-availability settings.
Left: MVTec 3D-AD~\cite{mvtec3d}. Right: Eyecandies~\cite{eyecan}.
Row groups correspond to FS-One, FS-Multi, ZS-OVR, and ZS-Cross.
Columns show RGB and Point inputs, ground-truth masks, and anomaly maps
from RP/RT baselines, constructed RPT pipelines, and GemiAD-F
under the corresponding inputs. 
GemiAD-F provides clearer and more accurate anomaly localization. 
Please zoom in for details.}
  \label{fig:FIG_heatmap1}
  \vspace{-2mm}
\end{figure*}

\subsubsection{Class-Specific Full-Shot Setting}

Under FS-One, GemiAD and GemiAD-F improve detection and localization
with both complete and reduced inputs
(Table~\ref{tab:full_one_for_one}).
On Eyecandies~\cite{eyecan}, GemiAD(DINOv1) raises
AUPRO@30/@5 under RPT inference from 88.6/67.5 for
CFM\(^{\dagger}\)+AdaCLIP\(^{\dagger}\) to 93.3/75.6.
GemiAD-F(DINOv1) further improves these scores to 93.5/75.9.
With RT and RP inputs, the same model achieves AUPRO@30 of
92.8 and 93.1, respectively, close to its RPT score of 93.5
and above 70.8 for AdaCLIP\(^{\dagger}\) and 88.4 for CFM.
On MVTec 3D-AD~\cite{mvtec3d}, GemiAD-F(DINOv3) raises
RPT I-AUROC from 91.9 for
CFM\(^{\dagger}\)+AdaCLIP\(^{\dagger}\) to 97.9.

\subsubsection{Multiclass Full-Shot Setting}

The gains persist when a single model per dataset serves all
target categories under RPT, RP, and RT inputs
(Table~\ref{tab:fs_multi_shared}).
On MVTec 3D-AD~\cite{mvtec3d}, GemiAD-F(DINOv3) improves
RPT AUPRO@30/@5 from 94.1/76.7 for
CFM\(^{\dagger}\)+AdaCLIP\(^{\dagger}\) to 95.9/81.2.
The advantage extends to RT inference, where GemiAD-F(DINOv1)
achieves AUPRO@30 of 87.7 on Eyecandies~\cite{eyecan} and
95.5 on MVTec 3D-AD, compared with 60.5 and 84.5 for
AdaCLIP\(^{\dagger}\), respectively.

\subsubsection{Unseen-Category Zero-Shot Setting}

GemiAD transfers to unseen categories without target-category
training or adaptation (Table~\ref{tab:zs_ovr_shared}).
On MVTec 3D-AD~\cite{mvtec3d}, GemiAD-F(DINOv3) achieves
RPT AUPRO@30/@5 of 93.1/71.1, compared with 87.7/58.5 for
CFM\(^{\dagger}\)+AnomCLIP\(^{\dagger}\).
With RP inputs, the same model maintains 91.5/68.8,
well above 73.7/30.6 for CFM\(^{\dagger}\).
On Eyecandies~\cite{eyecan}, GemiAD-F(DINOv1) improves
RP AUPRO@30 from 68.3 for CFM\(^{\dagger}\) to 88.0.

\subsubsection{Cross-Dataset Zero-Shot Setting}

ZS-Cross tests more challenging transfer under simultaneous
category and dataset shifts (Table~\ref{tab:zero_cross}).
For MVTec 3D-AD~\cite{mvtec3d}\(\rightarrow\)Eyecandies~\cite{eyecan},
GemiAD(DINOv3) improves RPT AUPRO@30/@5 from 72.1/33.4
for CFM+AnomCLIP$_m$ to 87.0/59.9.
In the reverse direction, GemiAD-F(DINOv3) raises these scores
from 88.2/57.0 to 89.8/67.9 over the same pipeline.
The transfer advantage extends to reduced inputs in both directions.
For MVTec 3D-AD\(\rightarrow\)Eyecandies, GemiAD(DINOv3)
achieves RP AUPRO@30/@5 of 86.9/60.5, compared with 52.8/12.4
for CFM\(^{\dagger}\).
In the reverse direction, GemiAD-F(CLIP)
achieves the highest reported RT AUPRO@10/@5 of 75.0/63.1.

\subsubsection{Qualitative Results}

Fig.~\ref{fig:FIG_heatmap1} compares anomaly maps across the four
settings.
On the \textit{Rope} category of MVTec 3D-AD~\cite{mvtec3d},
CFM produces dispersed responses along the thin structure.
RGB--Text baselines also activate non-defective object regions
in the \textit{GummyBear (Gummy.)} and
\textit{LicoriceSandwich (Licor.)} categories of
Eyecandies~\cite{eyecan}.
On \textit{Tire} under ZS-Cross, the RPT pipelines retain
spurious responses from the component detectors.
Consistent with the quantitative gains, GemiAD-F produces more
concentrated defect responses with fewer unrelated activations.
More results appear in the supplement.

\subsection{Reduced Single-Modality Testing}
\label{sec:single_modality}

We further evaluate GemiAD and GemiAD-F with RGB-only and
Point-only inputs, reusing each RPT-trained model optimized
with Eq.~\eqref{eq:scope_shared_objective} within its
data-availability setting \textit{without retraining}.
Point-only inference maps Point features onto the image-plane
grid using known point-to-pixel correspondences for dense
prediction~\cite{cfm}, without using RGB pixels or features.

In Table~\ref{tab:t3t1_with_reported_baselines}, we
comprehensively evaluate region-, pixel-, and image-level
performance, while reported baseline results cover only subsets
of these metrics.
GemiAD and GemiAD-F achieve clear gains over baselines trained
and tested with the corresponding single modality.
Under FS-One on MVTec 3D-AD~\cite{mvtec3d}, GemiAD-F(DINOv3)
achieves 96.0/99.5/93.4 AUPRO@30/P-AUROC/I-AUROC with
RGB-only inputs and 95.8/98.5/95.2 with Point-only inputs.
These exceed or match the best reported baseline scores of
95.1/98.8/92.3 and 93.4/97.5/95.2, respectively.
Under FS-One on Eyecandies~\cite{eyecan}, its Point-only
AUPRO@30/I-AUROC scores reach 92.2/89.3, compared with 65.7/75.8
for 3D-ADNAS.
Together with the multimodal results, these findings demonstrate
the reuse of RPT-trained models across all five test-input
configurations.
The supplementary material reports additional RGB-only and
Point-only results for ZS-OVR and ZS-Cross.

\subsection{Further Zero-Shot Comparison at Higher Resolution}
\label{sec:specialist_zs}

As some existing zero-shot methods use higher RGB resolution,
we retrain and evaluate GemiAD at \(336^{2}\) for a fair comparison
(Table~\ref{tab:highres_336_comparison_vertical}), retaining
the other experimental settings used at \(224^{2}\)
(Tables~\ref{tab:zs_ovr_shared} and~\ref{tab:zero_cross}).
In Table~\ref{tab:highres_336_comparison_vertical}, baseline
results follow the same zero-shot evaluation protocol~\cite{pointad,zuma}.
Under ZS-OVR on MVTec 3D-AD~\cite{mvtec3d}, GemiAD(DINOv3)
achieves 94.0/98.2 AUPRO@30/P-AUROC, compared with 93.1/97.8
for ZUMA-FT~\cite{zuma}.
Under ZS-Cross, GemiAD-F(DINOv3) achieves AUPRO@30/I-AUROC
of 89.7/81.2 for
MVTec 3D-AD\(\rightarrow\)Eyecandies~\cite{eyecan} and
89.8/77.4 in the reverse direction, exceeding 80.7/78.6 and
84.2/70.6 for PointAD~\cite{pointad}, respectively.
Under ZS-OVR on MVTec 3D-AD, increasing RGB resolution from
\(224^{2}\) to \(336^{2}\) raises AUPRO@5/@1 for GemiAD(DINOv3)
from 70.1/31.1 to 75.1/35.8, improving localization under
stricter FPR constraints.

\begin{table*}[!t]

\caption{ZS-Cross results in both directions between MVTec 3D-AD and Eyecandies at \(224^{2}\) RGB resolution.
Each RPT-trained ZS-OVR model is reused without retraining
to produce GemiAD and GemiAD-F predictions under RPT, RP,
and RT inputs on all ten categories of the other dataset~\cite{pointad}.
Metrics are averaged over categories for each model,
then equally across the three models.}
\label{tab:zero_cross}
\vspace{-3.0mm}
\centering
{\scriptsize
\setlength{\tabcolsep}{1.6pt}
\renewcommand{\arraystretch}{0.7}
\setlength{\heavyrulewidth}{0.14em} 
\begin{tabularx}{\textwidth}{@{}>{\centering\arraybackslash}m{0.34cm}>{\raggedright\arraybackslash}p{2.55cm}|RTT|RTT@{}}
\toprule
\noalign{\vskip -0.4mm}
& Transfer $\rightarrow$
& \multicolumn{3}{c|}{MVTec 3D-AD $\rightarrow$ Eyecandies}
& \multicolumn{3}{c}{Eyecandies $\rightarrow$ MVTec 3D-AD} \\
\noalign{\vskip -0.4mm}
\cmidrule(lr){3-5}\cmidrule(lr){6-8}
\noalign{\vskip -0.4mm}
& Metrics $\rightarrow$
& Region-level & Pixel-level & Image-level
& Region-level & Pixel-level & Image-level \\
\noalign{\vskip -0.4mm}
\cmidrule(lr){3-5}\cmidrule(lr){6-8}
\noalign{\vskip -0.4mm}
& Method $\downarrow$
& @30\,/\,@10\,/\,@5\,/\,@1
& AUC\,/\,AP\,/\,F1
& AUC\,/\,AP\,/\,F1
& @30\,/\,@10\,/\,@5\,/\,@1
& AUC\,/\,AP\,/\,F1
& AUC\,/\,AP\,/\,F1 \\
\noalign{\vskip -0.4mm}
\midrule

& AdaCLIP$^{\dagger}$ \cite{adaclip}
& \rvals{64.7}{45.4}{34.3}{12.7}
& \tvals{88.5}{9.8}{16.2}
& \tvals{69.9}{70.1}{71.4}
& \rvals{\best{\second{88.7}}}{\second{74.5}}{\second{61.4}}{\second{24.6}}
& \tvals{\best{\second{96.1}}}{\second{17.9}}{\second{25.4}}
& \tvals{\second{70.2}}{\second{89.4}}{\second{89.1}} \\

& AnomCLIP$^{\dagger}$ \cite{anomalyclip}
& \rvals{\second{68.2}}{\second{54.0}}{\second{45.1}}{\second{19.7}}
& \tvals{\second{89.0}}{\second{16.3}}{\second{23.8}}
& \tvals{\second{71.3}}{\second{72.1}}{\second{72.3}}
& \rvals{70.0}{48.8}{37.9}{15.4}
& \tvals{88.2}{7.9}{15.4}
& \tvals{63.5}{86.8}{88.5} \\

\cmidrule(lr){3-8}
\rowoursm
\cellcolor{white} & GemiAD(CLIP)
& \rvals{\best{80.9}}{59.6}{44.0}{14.9}
& \tvals{94.3}{8.5}{14.6}
& \tvals{64.2}{65.3}{68.6}
& \rvals{87.3}{74.9}{62.9}{26.2}
& \tvals{94.8}{18.3}{26.1}
& \tvals{70.1}{89.3}{89.4} \\

\rowoursm
\cellcolor{white} & GemiAD(DINOv1)
& \rvals{78.2}{56.8}{43.1}{16.3}
& \tvals{94.2}{12.2}{18.2}
& \tvals{68.1}{68.9}{70.8}
& \rvals{86.1}{72.6}{61.2}{\best{27.1}}
& \tvals{94.3}{\best{22.0}}{28.2}
& \tvals{73.7}{91.2}{\best{89.7}} \\

\rowoursm
\cellcolor{white} & GemiAD(DINOv3)
& \rvals{75.7}{61.0}{47.9}{21.7}
& \tvals{90.4}{\best{18.4}}{\best{26.5}}
& \tvals{\best{72.2}}{\best{73.0}}{72.5}
& \rvals{79.0}{71.5}{60.4}{20.8}
& \tvals{87.2}{8.7}{18.3}
& \tvals{64.4}{85.7}{88.3} \\

\rowoursmf
\cellcolor{white} & GemiAD-F(CLIP)
& \rvals{80.4}{62.9}{48.7}{19.6}
& \tvals{94.1}{14.0}{20.1}
& \tvals{68.2}{69.1}{71.3}
& \rvals{87.3}{\best{75.0}}{\best{63.1}}{26.7}
& \tvals{94.8}{18.9}{26.6}
& \tvals{71.0}{90.0}{89.6} \\

\rowoursmf
\cellcolor{white} & GemiAD-F(DINOv1)
& \rvals{77.8}{56.8}{42.9}{16.1}
& \tvals{93.9}{11.8}{17.4}
& \tvals{69.5}{70.7}{71.3}
& \rvals{85.6}{72.1}{60.6}{\best{27.1}}
& \tvals{94.0}{\best{22.0}}{\best{28.3}}
& \tvals{\best{74.7}}{\best{91.8}}{\best{89.7}} \\

\rowoursmf
\cellcolor{white}\multirow{-8}{*}{\rot{RGB+Text}} & GemiAD-F(DINOv3)
& \rvals{79.1}{\best{63.1}}{\best{48.9}}{\best{22.0}}
& \tvals{\best{95.0}}{17.4}{25.3}
& \tvals{70.3}{72.2}{\best{72.6}}
& \rvals{79.9}{72.0}{60.9}{21.7}
& \tvals{90.8}{11.6}{19.8}
& \tvals{66.2}{88.2}{88.8} \\

\midrule

& CFM \cite{cfm}
& \rvals{\second{52.9}}{22.4}{11.6}{2.0}
& \tvals{\second{87.0}}{\second{1.1}}{\second{2.7}}
& \tvals{\second{49.6}}{\second{51.3}}{\second{68.0}}
& \rvals{79.2}{51.2}{33.5}{10.0}
& \tvals{93.5}{7.1}{10.2}
& \tvals{56.5}{83.2}{88.5} \\

& CFM$^{\dagger}$ \cite{cfm}
& \rvals{52.8}{\second{23.3}}{\second{12.4}}{\second{2.1}}
& \tvals{86.9}{1.0}{2.5}
& \tvals{49.1}{50.3}{67.0}
& \rvals{\second{80.2}}{\second{53.3}}{\second{36.1}}{\second{11.9}}
& \tvals{\second{93.8}}{\second{8.7}}{\second{11.8}}
& \tvals{\second{59.6}}{\second{84.8}}{\second{88.7}} \\

\cmidrule(lr){3-8}
\rowoursm
\cellcolor{white} & GemiAD(CLIP)
& \rvals{81.0}{59.1}{42.4}{13.7}
& \tvals{94.8}{8.7}{14.1}
& \tvals{62.9}{64.0}{67.7}
& \rvals{87.6}{75.6}{63.6}{26.6}
& \tvals{94.8}{19.6}{26.9}
& \tvals{71.2}{89.8}{89.7} \\

\rowoursm
\cellcolor{white} & GemiAD(DINOv1)
& \rvals{81.1}{61.5}{47.7}{19.0}
& \tvals{95.1}{15.7}{22.0}
& \tvals{70.7}{72.3}{72.0}
& \rvals{86.3}{72.9}{61.3}{27.0}
& \tvals{94.3}{23.5}{28.7}
& \tvals{73.5}{91.0}{89.7} \\

\rowoursm
\cellcolor{white} & GemiAD(DINOv3)
& \rvals{\best{86.9}}{\best{72.4}}{\best{60.5}}{\best{27.3}}
& \tvals{\best{97.2}}{\best{24.2}}{\best{31.7}}
& \tvals{79.7}{80.6}{77.6}
& \rvals{89.2}{78.4}{67.0}{29.2}
& \tvals{95.4}{22.9}{30.3}
& \tvals{76.0}{91.9}{90.1} \\

\rowoursmf
\cellcolor{white} & GemiAD-F(CLIP)
& \rvals{81.4}{59.3}{43.1}{15.1}
& \tvals{94.9}{9.2}{14.5}
& \tvals{66.1}{65.4}{69.7}
& \rvals{88.1}{76.4}{64.7}{27.4}
& \tvals{95.0}{20.3}{27.8}
& \tvals{73.1}{90.9}{89.8} \\

\rowoursmf
\cellcolor{white} & GemiAD-F(DINOv1)
& \rvals{80.6}{61.0}{47.2}{18.5}
& \tvals{94.9}{15.1}{20.9}
& \tvals{71.7}{73.7}{73.7}
& \rvals{86.8}{73.7}{62.2}{27.8}
& \tvals{94.5}{23.9}{29.1}
& \tvals{75.0}{91.7}{90.0} \\

\rowoursmf
\cellcolor{white}\multirow{-8}{*}{\rot{RGB+Point}} & GemiAD-F(DINOv3)
& \rvals{86.8}{72.0}{60.0}{27.0}
& \tvals{97.1}{24.0}{31.6}
& \tvals{\best{80.0}}{\best{81.5}}{\best{78.0}}
& \rvals{\best{89.7}}{\best{79.0}}{\best{67.7}}{\best{29.8}}
& \tvals{\best{95.7}}{\best{24.1}}{\best{31.1}}
& \tvals{\best{76.5}}{\best{92.0}}{\best{90.2}} \\

\midrule

& CFM+AdaCLIP$_m$
& \rvals{62.8}{36.7}{25.1}{9.0}
& \tvals{92.3}{13.8}{23.6}
& \tvals{53.6}{53.9}{67.7}
& \rvals{86.2}{66.0}{51.0}{19.9}
& \tvals{95.9}{20.1}{\second{28.0}}
& \tvals{71.2}{90.3}{\second{89.7}} \\

& CFM+AdaCLIP$_v$
& \rvals{55.4}{25.3}{14.1}{3.1}
& \tvals{89.9}{6.5}{11.4}
& \tvals{53.8}{54.5}{67.4}
& \rvals{85.3}{64.4}{47.7}{16.3}
& \tvals{95.1}{12.3}{18.3}
& \tvals{72.7}{90.8}{89.2} \\

& CFM$^{\dagger}$+AdaCLIP$^{\dagger}$
& \rvals{56.4}{26.5}{14.9}{3.4}
& \tvals{90.3}{7.3}{13.6}
& \tvals{54.2}{54.4}{67.9}
& \rvals{87.5}{70.3}{55.9}{22.2}
& \tvals{95.8}{16.7}{25.4}
& \tvals{70.2}{89.5}{89.1} \\

& CFM+AnomCLIP$_m$
& \rvals{\second{72.1}}{\second{47.2}}{\second{33.4}}{\second{11.8}}
& \tvals{\second{95.6}}{16.5}{23.2}
& \tvals{54.7}{55.2}{67.8}
& \rvals{\second{88.2}}{\second{71.2}}{\second{57.0}}{22.4}
& \tvals{\best{\second{96.8}}}{\second{20.9}}{27.4}
& \tvals{71.1}{90.5}{88.9} \\

& CFM+AnomCLIP$_v$
& \rvals{66.2}{39.5}{26.4}{8.5}
& \tvals{94.5}{14.5}{22.5}
& \tvals{\second{56.2}}{\second{56.0}}{\second{68.3}}
& \rvals{\second{88.2}}{70.5}{56.1}{\second{22.5}}
& \tvals{96.3}{18.0}{24.7}
& \tvals{\second{73.0}}{\second{91.0}}{89.1} \\

& CFM$^{\dagger}$+AnomCLIP$^{\dagger}$
& \rvals{70.9}{45.2}{31.3}{10.9}
& \tvals{95.5}{\second{17.2}}{\second{24.1}}
& \tvals{52.8}{53.2}{67.2}
& \rvals{84.2}{62.1}{46.1}{16.8}
& \tvals{94.8}{10.2}{16.8}
& \tvals{64.1}{86.6}{88.5} \\

\cmidrule(lr){3-8}
\rowoursm
\cellcolor{white} & GemiAD(CLIP)
& \rvals{82.2}{60.8}{44.3}{14.6}
& \tvals{95.0}{8.9}{14.3}
& \tvals{63.0}{64.1}{67.9}
& \rvals{88.0}{76.2}{64.1}{26.7}
& \tvals{95.0}{19.4}{26.7}
& \tvals{70.6}{89.6}{89.7} \\

\rowoursm
\cellcolor{white} & GemiAD(DINOv1)
& \rvals{80.0}{59.3}{45.3}{17.6}
& \tvals{94.8}{14.1}{19.9}
& \tvals{70.4}{71.1}{71.9}
& \rvals{86.7}{73.3}{61.8}{27.4}
& \tvals{94.5}{23.6}{28.8}
& \tvals{74.0}{91.2}{89.7} \\

\rowoursm
\cellcolor{white} & GemiAD(DINOv3)
& \rvals{\best{87.0}}{\best{72.1}}{\best{59.9}}{\best{26.4}}
& \tvals{\best{97.0}}{23.1}{29.9}
& \tvals{77.2}{78.3}{75.8}
& \rvals{89.4}{78.5}{67.1}{29.3}
& \tvals{95.5}{22.9}{30.4}
& \tvals{75.9}{91.9}{90.2} \\

\rowoursmf
\cellcolor{white} & GemiAD-F(CLIP)
& \rvals{82.4}{61.5}{45.6}{16.3}
& \tvals{95.1}{9.9}{15.8}
& \tvals{68.2}{68.0}{71.6}
& \rvals{88.3}{76.9}{65.2}{27.7}
& \tvals{95.1}{20.4}{27.8}
& \tvals{73.0}{90.8}{89.8} \\

\rowoursmf
\cellcolor{white} & GemiAD-F(DINOv1)
& \rvals{80.0}{59.4}{45.4}{17.6}
& \tvals{94.8}{13.7}{19.3}
& \tvals{73.8}{75.2}{74.4}
& \rvals{87.3}{73.9}{62.6}{28.0}
& \tvals{95.5}{24.0}{29.3}
& \tvals{75.8}{\best{92.1}}{90.0} \\

\rowoursmf
\cellcolor{white}\multirow{-12}{*}{\rot{RGB+Point+Text}} & GemiAD-F(DINOv3)
& \rvals{86.9}{71.8}{59.7}{26.2}
& \tvals{\best{97.0}}{\best{23.6}}{\best{30.5}}
& \tvals{\best{79.9}}{\best{80.7}}{\best{77.6}}
& \rvals{\best{89.8}}{\best{79.1}}{\best{67.9}}{\best{29.9}}
& \tvals{95.7}{\best{24.4}}{\best{31.5}}
& \tvals{\best{76.9}}{\best{92.1}}{\best{90.5}} \\

\bottomrule
\end{tabularx}
}
\vspace{-2.0mm}
\end{table*}

\providecommand{\smmetricboxc}[1]{}
\renewcommand{\smmetricboxc}[1]{\makebox[1.90em][c]{#1}}

\providecommand{\smslash}{}
\renewcommand{\smslash}{\makebox[0.45em][c]{/}}

\providecommand{\rvalss}[4]{}
\renewcommand{\rvalss}[4]{%
\smmetricboxc{#1}\smslash%
\smmetricboxc{#2}\smslash%
\smmetricboxc{#3}\smslash%
\smmetricboxc{#4}%
}

\providecommand{\tvalss}[3]{}
\renewcommand{\tvalss}[3]{%
\smmetricboxc{#1}\smslash%
\smmetricboxc{#2}\smslash%
\smmetricboxc{#3}%
}

\begin{table}[!t]

\caption{Single-modality comparison with existing baselines.}
\label{tab:t3t1_with_reported_baselines}
\vspace{-2.0mm}
\centering
{\scriptsize
\setlength{\tabcolsep}{0pt}
\renewcommand{\arraystretch}{0.9}
\setlength{\heavyrulewidth}{0.2em}
\begin{tabularx}{\columnwidth}{@{}
>{\centering\arraybackslash}m{0.45cm}
@{\hspace{0.6pt}}
>{\raggedright\arraybackslash}p{2.45cm}
@{\hspace{1.0pt}\vrule width 0.35pt\hspace{1.0pt}}
>{\centering\arraybackslash\hsize=1.22\hsize}X
>{\centering\arraybackslash\hsize=0.89\hsize}X
>{\centering\arraybackslash\hsize=0.89\hsize}X
@{}}
\toprule
\noalign{\vskip -0.4mm}
\multicolumn{2}{c@{\hspace{1.0pt}\vrule width 0.35pt\hspace{1.0pt}}}{\multirow{2}{*}{\makecell[c]{Metrics $\rightarrow$\\Method $\downarrow$}}}& Region-level
& Pixel-level
& Image-level \\
\noalign{\vskip -0.4mm}
\cmidrule(lr){3-5}
\noalign{\vskip -0.4mm}
\multicolumn{2}{c@{\hspace{1.0pt}\vrule width 0.35pt\hspace{1.0pt}}}{}
& @30\,/\,@10\,/\,@5\,/\,@1
& AUC\,/\,AP\,/\,F1
& AUC\,/\,AP\,/\,F1 \\
\noalign{\vskip -0.4mm}
\midrule
\noalign{\vskip -0.4mm}
\multicolumn{5}{@{}c@{}}{\textbf{MVTec 3D-AD / FS-One}} \\
\noalign{\vskip -0.4mm}
\midrule

& PatchCore \cite{patchcore} & \rvalss{87.6}{--}{--}{--} & \tvalss{--}{--}{--} & \tvalss{77.0}{--}{--} \\
& M3DM \cite{m3dm}  & \rvalss{94.2}{--}{--}{--} & \tvalss{98.7}{--}{--} & \tvalss{85.0}{--}{--} \\
& LSFA \cite{lsfa}  & \rvalss{94.5}{--}{--}{--} & \tvalss{--}{--}{--} & \tvalss{86.1}{--}{--} \\
& AST \cite{ast} & \rvalss{--}{--}{--}{--} & \tvalss{--}{--}{--} & \tvalss{88.0}{--}{--} \\
& EasyNet \cite{easynet}  & \rvalss{--}{--}{--}{--} & \tvalss{--}{--}{--} & \tvalss{90.4}{--}{--} \\
& 3D-ADNAS \cite{adnas} & \rvalss{--}{--}{--}{--} & \tvalss{--}{--}{--} & \tvalss{92.0}{--}{--} \\
& G2SF \cite{g2sf} & \rvalss{94.7}{--}{--}{\second{36.3}} & \tvalss{\second{98.8}}{--}{--} & \tvalss{84.9}{--}{--} \\
& GPAD \cite{pc2d3}
& \rvalss{\second{95.1}}{--}{--}{--}
& \tvalss{--}{--}{--}
& \tvalss{\second{92.3}}{--}{--} \\
\rowoursm
\cellcolor{white} & GemiAD(DINOv3) & \rvalss{95.5}{87.8}{78.5}{37.1} & \tvalss{99.2}{40.2}{46.2} & \tvalss{92.3}{97.6}{94.9} \\
\rowoursmf
\cellcolor{white}\multirow{-10}{*}{\rot{RGB}} & GemiAD-F(DINOv3) & \rvalss{\best{96.0}}{\best{88.1}}{\best{78.9}}{\best{37.6}} & \tvalss{\best{99.5}}{\best{41.4}}{\best{47.8}} & \tvalss{\best{93.4}}{\best{98.3}}{\best{95.6}} \\

\cmidrule(lr){2-5}
\cmidrule(lr){2-5}
& 3D-ST \cite{3dst} & \rvalss{83.3}{--}{--}{--} & \tvalss{--}{--}{--} & \tvalss{74.8}{--}{--} \\
& AST \cite{ast} & \rvalss{--}{--}{--}{--} & \tvalss{--}{--}{--} & \tvalss{83.3}{--}{--} \\
& FPFH \cite{fpfh} & \rvalss{92.4}{--}{--}{--} & \tvalss{--}{--}{--} & \tvalss{78.2}{--}{--} \\
& 3D-ADNAS \cite{adnas} & \rvalss{--}{--}{--}{--} & \tvalss{--}{--}{--} & \tvalss{78.8}{--}{--} \\
& M3DM \cite{m3dm}  & \rvalss{90.6}{--}{--}{--} & \tvalss{97.0}{--}{--} & \tvalss{87.4}{--}{--} \\
& G2SF \cite{g2sf} & \rvalss{91.5}{--}{--}{\second{31.9}} & \tvalss{\second{97.5}}{--}{--} & \tvalss{85.4}{--}{--} \\
& LSFA \cite{lsfa}  & \rvalss{\second{93.4}}{--}{--}{--} & \tvalss{--}{--}{--} & \tvalss{92.1}{--}{--} \\
& GPAD \cite{pc2d3}
& \rvalss{92.0}{--}{--}{--}
& \tvalss{--}{--}{--}
& \tvalss{\best{\second{95.2}}}{--}{--} \\
\rowoursm
\cellcolor{white} & GemiAD(DINOv3) & \rvalss{94.7}{86.9}{78.4}{36.0} & \tvalss{98.3}{53.2}{55.1} & \tvalss{94.5}{97.4}{94.2} \\
\rowoursmf
\cellcolor{white}\multirow{-10}{*}{\rot{Point}} & GemiAD-F(DINOv3) & \rvalss{\best{95.8}}{\best{87.2}}{\best{78.8}}{\best{36.4}} & \tvalss{\best{98.5}}{\best{55.3}}{\best{55.4}} & \tvalss{\best{95.2}}{\best{98.1}}{\best{94.7}} \\

\midrule
\noalign{\vskip -0.4mm}
\multicolumn{5}{@{}c@{}}{\textbf{Eyecandies / FS-One}} \\
\noalign{\vskip -0.4mm}
\midrule
& EasyNet \cite{easynet} & \rvalss{--}{--}{--}{--} & \tvalss{--}{--}{--} & \tvalss{85.8}{--}{--} \\
& LSFA \cite{lsfa} & \rvalss{--}{--}{--}{--} & \tvalss{--}{--}{--} & \tvalss{89.0}{--}{--} \\
& 3D-ADNAS \cite{adnas} & \rvalss{\second{88.2}}{--}{--}{--} & \tvalss{--}{--}{--} & \tvalss{\best{\second{92.7}}}{--}{--} \\
\rowoursm
\cellcolor{white} & GemiAD(DINOv3) & \rvalss{91.5}{81.7}{70.4}{33.6} & \tvalss{97.7}{29.0}{40.1} & \tvalss{89.2}{90.3}{85.4} \\
\rowoursmf
\cellcolor{white}\multirow{-5}{*}{\rot{RGB}} & GemiAD-F(DINOv3) & \rvalss{\best{92.3}}{\best{82.9}}{\best{71.9}}{\best{34.8}} & \tvalss{\best{98.0}}{\best{30.4}}{\best{40.8}} & \tvalss{89.4}{\best{91.0}}{\best{86.1}} \\

\cmidrule(lr){2-5}
\cmidrule(lr){2-5}
& EasyNet \cite{easynet} & \rvalss{--}{--}{--}{--} & \tvalss{--}{--}{--} & \tvalss{70.6}{--}{--} \\
& LSFA \cite{lsfa} & \rvalss{--}{--}{--}{--} & \tvalss{--}{--}{--} & \tvalss{74.4}{--}{--} \\
& 3D-ADNAS \cite{adnas} & \rvalss{\second{65.7}}{--}{--}{--} & \tvalss{--}{--}{--} & \tvalss{\second{75.8}}{--}{--} \\
\rowoursm
\cellcolor{white} & GemiAD(DINOv3) & \rvalss{91.4}{80.3}{69.9}{33.7} & \tvalss{97.1}{29.6}{39.9} & \tvalss{87.8}{89.6}{85.8} \\
\rowoursmf
\cellcolor{white}\multirow{-5}{*}{\rot{Point}} & GemiAD-F(DINOv3) & \rvalss{\best{92.2}}{\best{82.4}}{\best{72.0}}{\best{35.1}} & \tvalss{\best{97.8}}{\best{31.2}}{\best{41.7}} & \tvalss{\best{89.3}}{\best{91.2}}{\best{86.7}} \\

\midrule
\noalign{\vskip -0.4mm}
\multicolumn{5}{@{}c@{}}{\textbf{MVTec 3D-AD / FS-Multi}} \\
\noalign{\vskip -0.4mm}
\midrule
& MambaAD\(^{+}\) \cite{mambaad} & \rvalss{\second{93.6}}{--}{--}{--} & \tvalss{--}{--}{--} & \tvalss{\second{86.0}}{--}{--} \\
\rowoursm
\cellcolor{white} & GemiAD(DINOv3) & \rvalss{94.1}{85.8}{77.4}{37.5} & \tvalss{97.9}{40.7}{46.4} & \tvalss{85.4}{94.3}{91.6} \\
\rowoursmf
\cellcolor{white}\multirow{-3}{*}{\rot{RGB}} & GemiAD-F(DINOv3) & \rvalss{\best{94.9}}{\best{87.9}}{\best{78.9}}{\best{39.2}} & \tvalss{\best{98.3}}{\best{41.1}}{\best{47.6}} & \tvalss{\best{86.1}}{\best{95.9}}{\best{92.3}} \\

\cmidrule(lr){2-5}
\cmidrule(lr){2-5}
& BTF\(^{+}\) \cite{btf} & \rvalss{90.4}{--}{--}{--} & \tvalss{96.8}{--}{--} & \tvalss{68.2}{--}{--} \\
& Shape-Guided\(^{+}\) \cite{shapeguided} & \rvalss{\second{92.5}}{--}{--}{--} & \tvalss{\best{\second{97.5}}}{--}{--} & \tvalss{\second{89.8}}{--}{--} \\
\rowoursm
\cellcolor{white} & GemiAD(DINOv3) & \rvalss{93.5}{85.3}{76.7}{36.3} & \tvalss{96.4}{41.9}{47.9} & \tvalss{89.2}{95.1}{91.8} \\
\rowoursmf
\cellcolor{white}\multirow{-4}{*}{\rot{Point}} & GemiAD-F(DINOv3) & \rvalss{\best{94.8}}{\best{85.7}}{\best{77.1}}{\best{38.5}} & \tvalss{96.8}{\best{43.4}}{\best{48.3}} & \tvalss{\best{90.1}}{\best{95.5}}{\best{92.1}} \\
\bottomrule
\end{tabularx}
}
\par\smallskip
\begin{minipage}{\linewidth}
\scriptsize
GemiAD and GemiAD-F share RPT-trained checkpoints within each
setting for RGB-only or Point-only testing.
Baselines train and test on the corresponding single modality.
\end{minipage}
\vspace{-4.0mm}
\end{table}

\begin{figure}[!t]
  \centering
  \includegraphics[width=0.49\textwidth]{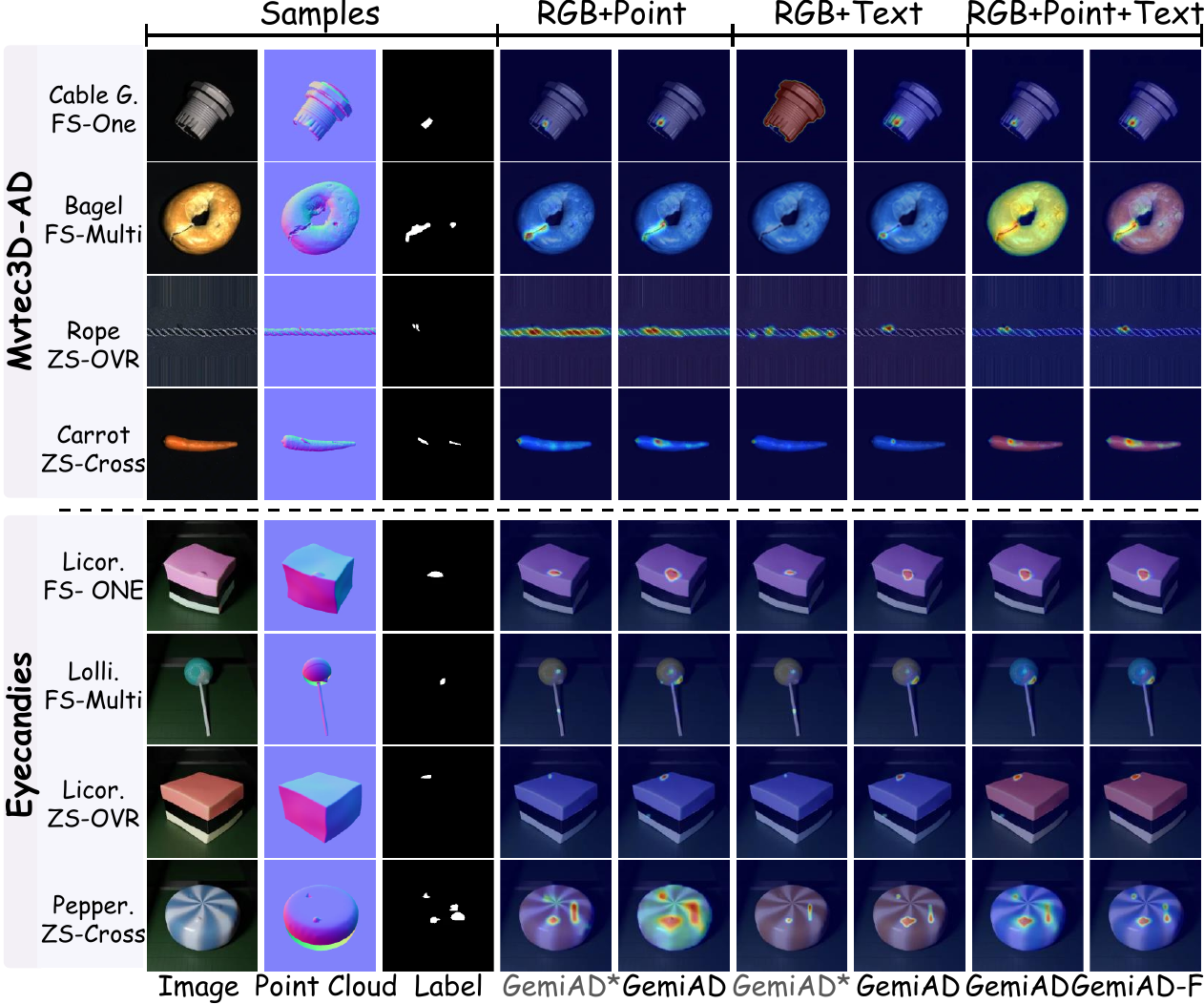}
  \vspace{-5.0mm}

\caption{Qualitative comparison of complete-to-reduced training and filtering. 
RP/RT columns: GemiAD\(^{*}\) trained on test-available modalities vs.
RPT-trained GemiAD evaluated on the same inputs. 
RPT: GemiAD vs. GemiAD-F.
}
\label{fig:FIG_MAIN_T2T2T3T2}
\vspace{-5.0mm}
\end{figure}

\subsection{Complete-to-Reduced Training Analysis}
\label{sec:controlled_modality}

Tables~\ref{tab:train3_test2_ablation_summary}
and~\ref{tab:train3_test1_ablation_summary} assess
complete-to-reduced training and spatial filtering.
\textit{GemiAD\(^{*}\)} is trained only on test-available modalities.
\textit{GemiAD} is jointly trained under RPT and sampled
reduced configurations (Eq.~\eqref{eq:scope_shared_objective}).
\textit{GemiAD-F} provides the filtering-enhanced output
of the same model.
Comparisons among GemiAD\(^{*}\), GemiAD, and GemiAD-F
hold the test inputs, data-availability setting,
and RGB backbone fixed.

\subsubsection{Two-Modality Testing}

GemiAD\(^{*}\) improves localization over the corresponding
two-modality baselines
(Table~\ref{tab:train3_test2_ablation_summary}).
For example, on Eyecandies~\cite{eyecan}, its AUPRO@30 reaches
90.2 under FS-One RT and 85.5 under ZS-OVR RP, compared with
70.8 for AdaCLIP\(^{\dagger}\) and 68.3 for CFM\(^{\dagger}\),
respectively.
Complete-to-reduced training further improves prediction
with the same RP or RT inputs.
Under ZS-OVR RT, GemiAD raises I-AUROC over GemiAD\(^{*}\)
by 4.4 and 7.2 percentage points on Eyecandies and
MVTec 3D-AD~\cite{mvtec3d}, respectively.
With RP inputs on Eyecandies under ZS-OVR, the corresponding
gains are 0.6/1.5/4.1 percentage points in
AUPRO@30/P-AUROC/I-AUROC.
Jointly exploiting \textit{richer training information} thus improves
reduced-input prediction even on unseen categories.
Under ZS-OVR on MVTec 3D-AD, GemiAD-F further raises I-AUROC over GemiAD
by 3.8 and 3.0 percentage points with RT and RP inputs,
respectively.
Fig.~\ref{fig:FIG_MAIN_T2T2T3T2} illustrates the benefits of
richer training information and spatial filtering.

\subsubsection{Single-Modality Testing}

Table~\ref{tab:train3_test1_ablation_summary} extends this
analysis to RGB-only and Point-only inference under FS-One
and FS-Multi.
Under FS-One on Eyecandies~\cite{eyecan}, Point-only
GemiAD\(^{*}\) achieves 89.8/88.5 AUPRO@30/I-AUROC,
compared with 65.7/75.8 for 3D-ADNAS.
Complete-to-reduced training also improves single-modality
detection and localization.
Under FS-One on MVTec 3D-AD~\cite{mvtec3d}, GemiAD raises
RGB-only AUPRO@30/I-AUROC from 94.9/90.1 to 95.5/92.3
and Point-only scores from 93.3/91.1 to 94.7/94.5
relative to GemiAD\(^{*}\).
GemiAD-F further improves prediction under both configurations.
Under FS-Multi on Eyecandies, GemiAD also improves all three
metrics over GemiAD\(^{*}\) with both RGB-only
and Point-only inputs.
Our method improves anomaly detection with \textbf{fewer} deployment inputs
using \textbf{richer} training information.

\definecolor{oursstargray}{RGB}{250,250,250}
\providecommand{\rowoursstar}{}
\renewcommand{\rowoursstar}{\rowcolor{oursstargray}}

\providecolor{oursmcolblue}{RGB}{245,250,255}

\newcommand{\dvals}[3]{%
\makebox[2.2em][r]{#1}\,/\,%
\makebox[2.2em][r]{#2}\,/\,%
\makebox[2.2em][r]{#3}%
}

\providecommand{\dmetricbox}[1]{}
\renewcommand{\dmetricbox}[1]{%
\ifstrequal{#1}{--}
{\makebox[2.2em][c]{--}}
{\makebox[2.2em][r]{#1}}%
}

\providecommand{\dvals}[3]{}
\renewcommand{\dvals}[3]{%
\dmetricbox{#1}\,/\,%
\dmetricbox{#2}\,/\,%
\dmetricbox{#3}%
}

\begin{table}[!t]

\caption{Zero-shot comparison at a higher RGB resolution of \(336^{2}\).}
\label{tab:highres_336_comparison_vertical}
\vspace{-2.0mm}
\centering
{\scriptsize
\setlength{\tabcolsep}{0pt}
\renewcommand{\arraystretch}{0.9}
\setlength{\heavyrulewidth}{0.14em}
\begin{tabularx}{\columnwidth}{@{}
>{\raggedright\arraybackslash}p{2.45cm}
@{\hspace{1.0pt}\vrule width 0.35pt\hspace{1.0pt}}
>{\centering\arraybackslash\hsize=1.22\hsize}X
@{\hspace{0.6pt}}
>{\centering\arraybackslash\hsize=0.89\hsize}X
@{\hspace{0.6pt}}
>{\centering\arraybackslash\hsize=0.89\hsize}X
@{}}
\toprule
\noalign{\vskip -0.4mm}
\multirow{2}{*}{\makecell[l]{Metrics $\rightarrow$\\Method $\downarrow$}}
& Region-level
& Pixel-level
& Image-level \\
\noalign{\vskip -0.4mm}
\cmidrule(lr){2-4}
\noalign{\vskip -0.4mm}
& @30\,/\,@10\,/\,@5\,/\,@1
& AUC\,/\,AP\,/\,F1
& AUC\,/\,AP\,/\,F1 \\
\noalign{\vskip -0.4mm}
\midrule
\noalign{\vskip -0.4mm}
\multicolumn{4}{@{}c@{}}{\textbf{MVTec 3D-AD / ZS-OVR}} \\
\noalign{\vskip -0.4mm}
\midrule

PointCLIPV2a \cite{pointclipv2}
& \rvals{51.6}{--}{--}{--}
& \tvals{79.5}{--}{--}
& \tvals{49.4}{79.8}{--} \\

PointAD\cite{pointad}-C.\cite{coop}
& \rvals{88.8}{--}{--}{--}
& \tvals{96.5}{--}{--}
& \tvals{83.4}{94.9}{--} \\

PointAD \cite{pointad}
& \rvals{90.2}{--}{--}{--}
& \tvals{97.2}{--}{--}
& \tvals{86.9}{96.1}{--} \\

ZUMA \cite{zuma}
& \rvals{92.5}{--}{--}{--}
& \tvals{97.6}{--}{--}
& \tvals{84.0}{--}{--} \\

ZUMA-FT \cite{zuma}
& \rvals{\second{93.1}}{--}{--}{--}
& \tvals{\second{97.8}}{--}{--}
& \tvals{\second{88.2}}{--}{--} \\

GS-CLIP \cite{gsclip}
& \rvals{91.3}{--}{--}{--}
& \tvals{97.6}{--}{--}
& \tvals{\second{88.2}}{\second{97.5}}{--} \\

\midrule
\rowoursm
GemiAD(CLIP)
& \rvals{91.8}{79.7}{69.1}{32.1}
& \tvals{97.4}{31.9}{36.9}
& \tvals{82.6}{94.6}{90.8} \\

\rowoursm
GemiAD(DINOv3)
& \rvals{\best{94.0}}{84.7}{75.1}{35.8}
& \tvals{\best{98.2}}{40.0}{42.8}
& \tvals{86.7}{95.1}{91.7} \\

\rowoursmf
GemiAD-F(CLIP)
& \rvals{92.0}{80.2}{69.8}{32.7}
& \tvals{97.4}{33.4}{38.2}
& \tvals{84.6}{96.3}{91.2} \\

\rowoursmf
GemiAD-F(DINOv3)
& \rvals{93.9}{\best{84.8}}{\best{75.3}}{\best{36.3}}
& \tvals{98.1}{\best{42.3}}{\best{45.1}}
& \tvals{\best{88.4}}{\best{97.9}}{\best{91.8}} \\

\midrule
\noalign{\vskip -0.4mm}
\multicolumn{4}{@{}c@{}}{\textbf{Eyecandies / ZS-OVR}} \\
\noalign{\vskip -0.4mm}
\midrule

PointCLIPV2a \cite{pointclipv2}
& \rvals{--}{--}{--}{--}
& \tvals{46.2}{--}{--}
& \tvals{48.5}{50.5}{--} \\

PointAD\cite{pointad}-C.\cite{coop}
& \rvals{83.6}{--}{--}{--}
& \tvals{94.9}{--}{--}
& \tvals{73.7}{76.0}{--} \\

PointAD \cite{pointad}
& \rvals{84.3}{--}{--}{--}
& \tvals{95.3}{--}{--}
& \tvals{77.7}{80.4}{--} \\

ZUMA \cite{zuma}
& \rvals{88.9}{--}{--}{--}
& \tvals{97.3}{--}{--}
& \tvals{74.9}{--}{--} \\

ZUMA-FT \cite{zuma}
& \rvals{\second{89.4}}{--}{--}{--}
& \tvals{\best{\second{97.5}}}{--}{--}
& \tvals{78.2}{--}{--} \\

GS-CLIP \cite{gsclip}
& \rvals{86.4}{--}{--}{--}
& \tvals{95.8}{--}{--}
& \tvals{\second{79.3}}{\second{82.2}}{--} \\

\midrule
\rowoursm
GemiAD(CLIP)
& \rvals{89.7}{76.4}{64.1}{29.1}
& \tvals{\best{97.5}}{32.4}{35.1}
& \tvals{76.7}{80.6}{79.4} \\

\rowoursm
GemiAD(DINOv3)
& \rvals{89.5}{\best{77.4}}{\best{66.7}}{31.4}
& \tvals{97.4}{37.3}{39.6}
& \tvals{78.5}{81.4}{79.0} \\

\rowoursmf
GemiAD-F(CLIP)
& \rvals{\best{89.9}}{76.6}{64.5}{29.7}
& \tvals{97.2}{33.4}{36.3}
& \tvals{78.8}{82.2}{79.8} \\

\rowoursmf
GemiAD-F(DINOv3)
& \rvals{89.6}{\best{77.4}}{\best{66.7}}{\best{31.7}}
& \tvals{97.4}{\best{38.2}}{\best{40.6}}
& \tvals{\best{80.1}}{\best{83.6}}{\best{80.0}} \\

\midrule
\noalign{\vskip -0.4mm}
\multicolumn{4}{@{}c@{}}{\textbf{MVTec 3D-AD $\rightarrow$ Eyecandies / ZS-Cross}} \\
\noalign{\vskip -0.4mm}
\midrule
PointCLIPV2a \cite{pointclipv2}
& \rvals{--}{--}{--}{--}
& \tvals{46.3}{--}{--}
& \tvals{48.5}{50.9}{--} \\

PointAD\cite{pointad}-C.\cite{coop}
& \rvals{80.3}{--}{--}{--}
& \tvals{\second{94.4}}{--}{--}
& \tvals{76.3}{78.9}{--} \\

PointAD \cite{pointad}
& \rvals{\second{80.7}}{--}{--}{--}
& \tvals{94.0}{--}{--}
& \tvals{\second{78.6}}{\second{80.8}}{--} \\

\midrule
\rowoursm
GemiAD(CLIP)
& \rvals{84.6}{64.8}{49.7}{19.2}
& \tvals{95.6}{15.6}{20.9}
& \tvals{70.8}{70.9}{72.8} \\

\rowoursm
GemiAD(DINOv3)
& \rvals{89.6}{77.3}{66.7}{\best{31.6}}
& \tvals{\best{97.8}}{36.6}{40.4}
& \tvals{79.5}{81.1}{77.9} \\

\rowoursmf
GemiAD-F(CLIP)
& \rvals{84.7}{65.4}{50.9}{20.0}
& \tvals{95.6}{16.8}{21.5}
& \tvals{74.3}{74.6}{74.9} \\

\rowoursmf
GemiAD-F(DINOv3)
& \rvals{\best{89.7}}{\best{77.5}}{\best{66.8}}{31.5}
& \tvals{\best{97.8}}{\best{36.9}}{\best{40.7}}
& \tvals{\best{81.2}}{\best{82.6}}{\best{79.9}} \\

\midrule
\noalign{\vskip -0.4mm}
\multicolumn{4}{@{}c@{}}{\textbf{Eyecandies $\rightarrow$ MVTec 3D-AD / ZS-Cross}} \\
\noalign{\vskip -0.4mm}
\midrule

PointAD \cite{pointad}
& \rvals{\second{84.2}}{--}{--}{--}
& \tvals{\second{92.5}}{--}{--}
& \tvals{\second{70.6}}{\second{90.1}}{--} \\

\rowoursm
GemiAD(CLIP)
& \rvals{88.4}{78.2}{68.0}{31.3}
& \tvals{94.9}{27.1}{34.7}
& \tvals{71.1}{89.9}{89.3} \\

\rowoursm
GemiAD(DINOv3)
& \rvals{89.5}{80.9}{71.6}{33.8}
& \tvals{95.3}{34.6}{39.4}
& \tvals{76.4}{92.5}{90.8} \\

\rowoursmf
GemiAD-F(CLIP)
& \rvals{88.7}{79.1}{69.2}{32.1}
& \tvals{95.0}{28.4}{35.5}
& \tvals{72.9}{90.6}{89.5} \\

\rowoursmf
GemiAD-F(DINOv3)
& \rvals{\best{89.8}}{\best{81.4}}{\best{72.3}}{\best{34.6}}
& \tvals{\best{95.4}}{\best{35.6}}{\best{40.0}}
& \tvals{\best{77.4}}{\best{92.7}}{\best{91.1}} \\

\bottomrule
\end{tabularx}
}
\par\smallskip
\begin{minipage}{\linewidth}
\scriptsize
GemiAD and GemiAD-F share models retrained at \(336^{2}\)
and evaluated with RPT inputs.
PointAD-C. denotes PointADCoOp.
\end{minipage}
\vspace{-3.0mm}
\end{table}

\begin{table}[!t]
\caption{Complete-to-reduced training with fixed RP/RT test inputs.}
\label{tab:train3_test2_ablation_summary}
\vspace{-3.0mm}
\centering
{\scriptsize
\setlength{\tabcolsep}{0pt}
\renewcommand{\arraystretch}{0.82}
\setlength{\heavyrulewidth}{0.14em}

\begin{tabular}{@{}
>{\raggedright\arraybackslash}p{2.0cm}
@{\hspace{0.4pt}}
>{\centering\arraybackslash}p{0.8cm}
@{\hspace{0.6pt}\vrule width 0.35pt\hspace{0.9pt}}
>{\centering\arraybackslash}p{2.85cm}
@{\hspace{0.7pt}}
>{\centering\arraybackslash}p{2.85cm}
@{}}
\toprule
\noalign{\vskip -0.4mm}
\makecell[l]{Method $\downarrow$} &
\multirow{2}{*}{T / T}
& RGB+Text
& RGB+Point \\
\noalign{\vskip -0.4mm}
\cmidrule(lr){3-4}
\noalign{\vskip -0.4mm}
\makecell[l]{Metrics $\rightarrow$}
&
& \makecell[c]{AUPRO@30/P-AUC/I-AUC}
& \makecell[c]{AUPRO@30/P-AUC/I-AUC} \\
\noalign{\vskip -0.4mm}
\midrule
\noalign{\vskip -0.4mm}
\multicolumn{4}{@{}c@{}}{\textbf{Eyecandies / FS-One}} \\
\noalign{\vskip -0.4mm}
\midrule
AdaCLIP$^{\dagger}$~\cite{adaclip}
& T2\,/\,T2
& \dvals{70.8}{88.4}{78.8}
& \dvals{--}{--}{--} \\

CFM$^{\dagger}$~\cite{cfm}
& T2\,/\,T2
& \dvals{--}{--}{--}
& \dvals{88.3}{96.9}{81.8} \\

\rowoursstar
GemiAD$^{*}$
& T2\,/\,T2
& \dvals{90.2}{97.5}{88.5}
& \dvals{92.6}{97.6}{90.6} \\

\rowoursm
GemiAD
& T3\,/\,T2
& \dvals{90.4}{97.8}{89.3}
& \dvals{92.8}{98.4}{90.1} \\

\rowoursmf
GemiAD-F
& T3\,/\,T2
& \dvals{\best{92.8}}{\best{98.4}}{\best{90.1}}
& \dvals{\best{93.1}}{\best{98.7}}{\best{91.6}} \\

\midrule
\noalign{\vskip -0.4mm}
\multicolumn{4}{@{}c@{}}{\textbf{MVTec 3D-AD / FS-One}} \\
\noalign{\vskip -0.4mm}
\midrule
AdaCLIP$^{\dagger}$~\cite{adaclip}
& T2\,/\,T2
& \dvals{78.7}{91.9}{72.8}
& \dvals{--}{--}{--} \\

CFM$^{\dagger}$~\cite{cfm}
& T2\,/\,T2
& \dvals{--}{--}{--}
& \dvals{96.9}{99.0}{95.0} \\

\rowoursstar
GemiAD$^{*}$
& T2\,/\,T2
& \dvals{97.1}{99.2}{92.3}
& \dvals{97.4}{99.3}{93.3} \\

\rowoursm
GemiAD
& T3\,/\,T2
& \dvals{97.3}{\best{99.3}}{93.3}
& \dvals{\best{97.5}}{\best{99.4}}{94.3} \\

\rowoursmf
GemiAD-F
& T3\,/\,T2
& \dvals{\best{97.4}}{\best{99.3}}{\best{94.8}}
& \dvals{\best{97.5}}{\best{99.4}}{\best{95.5}} \\

\midrule
\noalign{\vskip -0.4mm}
\multicolumn{4}{@{}c@{}}{\textbf{Eyecandies / ZS-OVR}} \\
\noalign{\vskip -0.4mm}
\midrule
AdaCLIP$^{\dagger}$~\cite{adaclip}
& T2\,/\,T2
& \dvals{81.0}{94.4}{\best{79.8}}
& \dvals{--}{--}{--} \\

CFM$^{\dagger}$~\cite{cfm}
& T2\,/\,T2
& \dvals{--}{--}{--}
& \dvals{68.3}{91.8}{53.4} \\

\rowoursstar
GemiAD$^{*}$
& T2\,/\,T2
& \dvals{85.7}{95.3}{72.7}
& \dvals{85.5}{94.7}{74.1} \\

\rowoursm
GemiAD
& T3\,/\,T2
& \dvals{\best{85.8}}{\best{96.0}}{77.1}
& \dvals{86.1}{96.2}{\best{78.2}} \\

\rowoursmf
GemiAD-F
& T3\,/\,T2
& \dvals{84.7}{95.5}{77.5}
& \dvals{\best{88.0}}{\best{96.6}}{77.6} \\

\midrule
\noalign{\vskip -0.4mm}
\multicolumn{4}{@{}c@{}}{\textbf{MVTec 3D-AD / ZS-OVR}} \\
\noalign{\vskip -0.4mm}
\midrule
AdaCLIP$^{\dagger}$~\cite{adaclip}
& T2\,/\,T2
& \dvals{86.8}{96.1}{65.5}
& \dvals{--}{--}{--} \\

CFM$^{\dagger}$~\cite{cfm}
& T2\,/\,T2
& \dvals{--}{--}{--}
& \dvals{73.7}{91.6}{53.5} \\

\rowoursstar
GemiAD$^{*}$
& T2\,/\,T2
& \dvals{90.3}{96.8}{62.3}
& \dvals{90.5}{96.3}{68.3} \\

\rowoursm
GemiAD
& T3\,/\,T2
& \dvals{90.6}{97.0}{69.5}
& \dvals{91.2}{97.2}{70.3} \\

\rowoursmf
GemiAD-F
& T3\,/\,T2
& \dvals{\best{91.3}}{\best{97.3}}{\best{73.3}}
& \dvals{\best{91.5}}{\best{97.3}}{\best{73.3}} \\

\bottomrule
\end{tabular}
}

\par\smallskip
\begin{minipage}{\linewidth}
\scriptsize
GemiAD variants use the DINOv1 RGB backbone.
All methods follow the same data-availability setting
within each comparison.
GemiAD\(^{*}\) uses T2/T2.
GemiAD and GemiAD-F share a T3/T2 model.
FS-Multi and ZS-Cross results appear in the supplement.
\end{minipage}

\vspace{-3.0mm}
\end{table}

\providecommand{\rowoursm}{\rowcolor{oursmcolblue}}

\providecommand{\metrichead}{@30/@5/P-AUC/I-AUC}

\renewcommand{\rvals}[4]{%
\makebox[2.05em][r]{#1}\hspace{0.18em}/\hspace{0.18em}%
\makebox[2.05em][r]{#2}\hspace{0.18em}/\hspace{0.18em}%
\makebox[2.05em][r]{#3}\hspace{0.18em}/\hspace{0.18em}%
\makebox[2.05em][r]{#4}%
}

\begin{table}[!t]

\caption{Complete-to-reduced training with fixed R/P test inputs.}
\label{tab:train3_test1_ablation_summary}
\vspace{-3.0mm}
\centering
{\scriptsize
\setlength{\tabcolsep}{0pt}
\renewcommand{\arraystretch}{0.82}
\setlength{\heavyrulewidth}{0.14em}

\begin{tabular}{@{}
>{\raggedright\arraybackslash}p{2.0cm}
@{\hspace{0.4pt}}
>{\centering\arraybackslash}p{0.8cm}
@{\hspace{0.6pt}\vrule width 0.35pt\hspace{0.9pt}}
>{\centering\arraybackslash}p{2.85cm}
@{\hspace{0.7pt}}
>{\centering\arraybackslash}p{2.85cm}
@{}}
\toprule
\noalign{\vskip -0.4mm}
\makecell[l]{Method $\downarrow$} &
\multirow{2}{*}{T / T}
& RGB-only
& Point-only \\
\noalign{\vskip -0.4mm}
\cmidrule(lr){3-4}
\noalign{\vskip -0.4mm}
\makecell[l]{Metrics $\rightarrow$}
&
& \makecell[c]{AUPRO@30/P-AUC/I-AUC}
& \makecell[c]{AUPRO@30/P-AUC/I-AUC} \\
\noalign{\vskip -0.4mm}
\midrule
\noalign{\vskip -0.4mm}
\multicolumn{4}{@{}c@{}}{\textbf{MVTec 3D-AD / FS-One}} \\
\noalign{\vskip -0.4mm}
\midrule
G2SF~\cite{g2sf}
& T1\,/\,T1
& \dvals{94.7}{98.8}{84.9}
& \dvals{91.5}{97.5}{85.4} \\

\rowoursstar
GemiAD$^{*}$
& T1\,/\,T1
& \dvals{94.9}{99.0}{90.1}
& \dvals{93.3}{97.6}{91.1} \\

\rowoursm
GemiAD
& T3\,/\,T1
& \dvals{95.5}{99.2}{92.3}
& \dvals{94.7}{98.3}{94.5} \\

\rowoursmf
GemiAD-F
& T3\,/\,T1
& \dvals{\best{96.0}}{\best{99.5}}{\best{93.4}}
& \dvals{\best{95.8}}{\best{98.5}}{\best{95.2}} \\

\midrule
\noalign{\vskip -0.4mm}
\multicolumn{4}{@{}c@{}}{\textbf{Eyecandies / FS-One}} \\
\noalign{\vskip -0.4mm}
\midrule
3D-ADNAS~\cite{adnas}
& T1\,/\,T1
& \dvals{88.2}{--}{\best{92.7}}
& \dvals{65.7}{--}{75.8} \\

\rowoursstar
GemiAD$^{*}$
& T1\,/\,T1
& \dvals{91.3}{97.4}{88.9}
& \dvals{89.8}{95.6}{88.5} \\

\rowoursm
GemiAD
& T3\,/\,T1
& \dvals{91.5}{97.7}{89.2}
& \dvals{91.4}{97.1}{87.8} \\

\rowoursmf
GemiAD-F
& T3\,/\,T1
& \dvals{\best{92.3}}{\best{98.0}}{89.4}
& \dvals{\best{92.2}}{\best{97.8}}{\best{89.3}} \\

\midrule
\noalign{\vskip -0.4mm}
\multicolumn{4}{@{}c@{}}{\textbf{MVTec 3D-AD / FS-Multi}} \\
\noalign{\vskip -0.4mm}
\midrule
MambaAD\(^{+}\)~\cite{mambaad}
& T1\,/\,T1
& \dvals{93.6}{--}{86.0}
& \dvals{--}{--}{--} \\

BTF\(^{+}\)~\cite{btf}
& T1\,/\,T1
& \dvals{--}{--}{--}
& \dvals{90.4}{96.8}{68.2} \\

\rowoursstar
GemiAD$^{*}$
& T1\,/\,T1
& \dvals{93.9}{97.4}{85.0}
& \dvals{94.1}{\best{97.7}}{88.9} \\

\rowoursm
GemiAD
& T3\,/\,T1
& \dvals{94.1}{97.9}{85.4}
& \dvals{93.5}{96.4}{89.2} \\

\rowoursmf
GemiAD-F
& T3\,/\,T1
& \dvals{\best{94.9}}{\best{98.3}}{\best{86.1}}
& \dvals{\best{94.8}}{96.8}{\best{90.1}} \\

\midrule
\noalign{\vskip -0.4mm}
\multicolumn{4}{@{}c@{}}{
\textbf{Eyecandies / FS-Multi}} \\
\midrule
GemiAD$^{*}$ & T1/T1
& \dvals{89.3}{96.8}{84.6}
& \dvals{89.0}{94.7}{82.8} \\
GemiAD & T3/T1
& \dvals{89.6}{97.2}{85.2}
& \dvals{89.1}{95.3}{83.3} \\
GemiAD-F & T3/T1
& \dvals{\best{90.0}}{\best{97.6}}{\best{85.9}}
& \dvals{\best{89.5}}{\best{95.8}}{\best{83.9}} \\

\bottomrule
\end{tabular}
}

\par\smallskip
\begin{minipage}{\linewidth}
\scriptsize
GemiAD\(^{*}\) and GemiAD share the DINOv3 RGB backbone and data-availability setting.
GemiAD\(^{*}\) trains and tests with the same RGB-only (R) or Point-only (P) inputs (T1/T1).
GemiAD and GemiAD-F share RPT-trained checkpoints evaluated with R or P inputs (T3/T1). 
ZS-OVR and ZS-Cross results are in the supplementary material.
\end{minipage}

\vspace{-5.0mm}
\end{table}

\subsection{Component Analysis and Ablations}
\label{sec:component_analysis}

\subsubsection{Supervision across Input Configurations}

Beyond varying training modalities
(Sec.~\ref{sec:controlled_modality}),
we fix complete RPT training data and vary only the supervised
input configurations
(Table~\ref{tab:scope_shared_training_ablation}).
The \textit{RPT-only} variant supervises both GemiAD and GemiAD-F
using only the complete-input loss in Eq.~\eqref{eq:scope_shared_objective},
with matching types restricted to RGB--Point and RGB--Text.
Supervising RP and RT alongside RPT improves two-modality inference,
while supervising R and P alongside RPT improves single-modality inference.
With modality dropout, the full model jointly supervises both outputs
under RPT and one sampled reduced configuration per iteration,
covering all five input configurations during training.
It yields the best results under complete and reduced inputs
in both settings.
Compared with RPT-only supervision, GemiAD-F raises mean
AUPRO@5 over the five test-input configurations from 63.5
to 68.7 on Eyecandies FS-Multi and from 56.2 to 60.0 under
Eyecandies\(\rightarrow\)MVTec 3D-AD ZS-Cross.

\subsubsection{Matching-Type Selection and Aggregation}

Using RPT inputs and a fixed GemiAD-F(DINOv1) checkpoint per setting,
we examine matching-type selection and aggregation.
Table~\ref{tab:relation_set_inference_ablation} compares
\textit{RP only} and \textit{RT only} matching,
\textit{post-hoc map averaging} with equal weights, and
\textit{joint aggregation} of matching representations before
prediction (Sec.~\ref{sec:matching_type_aggregation}).
Joint aggregation improves AUPRO@30/@5 over
either matching type alone and post-hoc map averaging in
both settings.
Under Eyecandies\(\rightarrow\)MVTec 3D-AD ZS-Cross, joint aggregation
also improves P-AUROC/I-AUROC over map averaging.

\subsubsection{Shared Matching Representation and Prediction}

We separately retrain GemiAD-F(DINOv1) variants to ablate
shared matching representation and prediction
(Sec.~\ref{sec:shared_prediction}).
Table~\ref{tab:shared_relation_interface_ablation} reports
results averaged over all five test-input configurations.
Complementing the RPT pipeline comparisons
(Tables~\ref{tab:full_one_for_one}--\ref{tab:zero_cross}),
\textit{Masked fusion} replaces matching representations with
learned feature fusion using availability masks, retaining
the decoder architecture and training protocol.
The full model performs best on all four metrics in both
settings, improving AUPRO@30/@5 over \textit{Masked fusion}
by 3.1/4.5 percentage points on Eyecandies FS-Multi and
3.6/4.9 points under
Eyecandies\(\rightarrow\)MVTec 3D-AD ZS-Cross.
Relative to the full model, the \textit{Untyped tokens} variant removes
type and direction embeddings but retains candidate-index
embeddings, reducing AUPRO@5 by 3.5 and 3.3 points
in the two settings, respectively.
Replacing shared prediction with configuration-specific
prediction modules (\textit{Separate heads}) reduces it
by 1.8 and 1.6 points.
Learned type aggregation
(Eq.~\eqref{eq:availability_aware_relation_aggregation})
also outperforms \textit{Mean type pooling},
which uniformly weights valid types.

\subsubsection{Filtering and Residual Guidance}

We examine spatial filtering and matching residual guidance
under RPT inference in Table~\ref{tab:mf_residual_filtering_ablation}.
The \textit{Spatial decoder only} variant removes the residual
term \(\rho_{\mathrm M}(L_{\mathrm M}^{s})\) from
Eq.~\eqref{eq:filtering_enhanced_prediction} and is retrained
under the same training protocol with the matching head still supervised.
\textit{Matching only} (GemiAD) and
\textit{Residual-guided filtering} (GemiAD-F) use the same
jointly trained model.
\textit{Map averaging} combines their anomaly maps with
equal weights.
Compared with the spatial-decoder-only variant, GemiAD-F raises
AUPRO@5 from 76.1 to 80.8 on MVTec 3D-AD FS-Multi and from
59.4 to 62.6 under
Eyecandies\(\rightarrow\)MVTec 3D-AD ZS-Cross.
GemiAD-F performs best on all four metrics in both settings,
supporting residual guidance for spatial refinement.

\subsubsection{OT-Guided RGB--Point Candidate Weighting}

We ablate OT candidate weights in Table~\ref{tab:eyecan_ot_ablation}.
The retrained \textit{w/o OT} variant sets all RGB--Point
OT weights to \(1\), while retaining distance attributes
and selecting candidates with the smallest matching distances.
Under RPT inference on Eyecandies, using OT weights
(\textit{w/ OT}) increases FS-One AUPRO@30/@5 from
92.5/73.6 to 93.5/75.9 and ZS-OVR AUPRO@5/I-AUROC
from 57.0/76.8 to 59.8/78.8.
These gains support encoding soft correspondences alongside
matching distances.

\providecommand{\vsep}{\hspace{1.4pt}\vrule width 0.35pt\hspace{1.4pt}}

\providecommand{\metrichead}{}
\renewcommand{\metrichead}{@30/@5/P-AUC/I-AUC}

\providecommand{\cmark}{\ding{51}}

\begin{table*}[!t]

\caption{Ablation of supervision across input configurations in GemiAD-F(DINOv1) with complete RPT training data.}

\label{tab:scope_shared_training_ablation}
\vspace{-1.5mm}
\centering
{\scriptsize
\setlength{\tabcolsep}{0pt}
\renewcommand{\arraystretch}{0.82}
\setlength{\heavyrulewidth}{0.18em}

\providecommand{\scopebox}{}
\renewcommand{\scopebox}[1]{\makebox[1.78em][r]{#1}}
\renewcommand{\rvals}[4]{%
\scopebox{#1}\,/\,%
\scopebox{#2}\,/\,%
\scopebox{#3}\,/\,%
\scopebox{#4}%
}

\begin{tabularx}{\textwidth}{@{}
>{\centering\arraybackslash}p{0.48cm}
>{\centering\arraybackslash}p{0.48cm}
>{\centering\arraybackslash}p{0.48cm}
>{\centering\arraybackslash}p{0.48cm}
>{\centering\arraybackslash}p{0.48cm}
@{\hspace{1.0pt}\vrule width 0.35pt\hspace{1.8pt}}
>{\centering\arraybackslash\hsize=1.0\hsize}X
@{\hspace{1.8pt}}
>{\centering\arraybackslash\hsize=1.0\hsize}X
@{\hspace{1.8pt}}
>{\centering\arraybackslash\hsize=1.0\hsize}X
@{\hspace{1.8pt}}
>{\centering\arraybackslash\hsize=1.0\hsize}X
@{\hspace{1.8pt}}
>{\centering\arraybackslash\hsize=1.0\hsize}X
@{\hspace{1.8pt}}
>{\centering\arraybackslash\hsize=1.0\hsize}X
@{}}
\toprule
\noalign{\vskip -0.4mm}
\multicolumn{5}{c@{\hspace{1.0pt}\vrule width 0.35pt\hspace{1.8pt}}}{Supervised inputs}
& \multicolumn{6}{c}{Test inputs} \\
\noalign{\vskip -0.4mm}
\cmidrule(lr){1-5}\cmidrule(lr){6-11}
\noalign{\vskip -0.4mm}
RPT & RP & RT & R & P
& RPT & RP & RT & R & P & Avg. \\
\midrule
\noalign{\vskip -0.4mm}
\multicolumn{11}{@{}c@{}}{\textbf{Eyecandies / FS-Multi} (AUPRO@30\,/\,@5\,/\,P-AUC\,/\,I-AUC)} \\
\noalign{\vskip -0.4mm}
\midrule

\cmark &  &  &  &
& \rvals{89.2}{68.7}{97.4}{88.4}
& \rvals{88.0}{66.4}{96.6}{86.8}
& \rvals{85.6}{63.0}{95.5}{86.0}
& \rvals{84.9}{60.5}{94.8}{82.7}
& \rvals{83.4}{58.8}{92.6}{80.0}
& \rvals{86.2}{63.5}{95.4}{84.8} \\

\cmark & \cmark & \cmark &  &
& \rvals{89.4}{69.1}{97.5}{88.6}
& \rvals{89.1}{68.5}{97.2}{88.3}
& \rvals{87.4}{67.5}{96.9}{88.8}
& \rvals{85.9}{63.2}{95.4}{83.8}
& \rvals{84.8}{61.5}{93.4}{81.5}
& \rvals{87.3}{66.0}{96.1}{86.2} \\

\cmark &  &  & \cmark & \cmark
& \rvals{89.3}{68.9}{97.5}{88.5}
& \rvals{88.0}{66.8}{96.7}{87.0}
& \rvals{85.8}{63.5}{95.7}{86.4}
& \rvals{88.9}{68.3}{96.8}{86.6}
& \rvals{88.4}{67.6}{95.0}{84.2}
& \rvals{88.1}{67.0}{96.3}{86.5} \\

\rowoursmf
\cmark & \cmark & \cmark & \cmark & \cmark
& \rvals{\textbf{89.5}}{\textbf{69.3}}{\textbf{97.6}}{\textbf{88.8}}
& \rvals{\textbf{89.4}}{\textbf{69.0}}{\textbf{97.4}}{\textbf{88.8}}
& \rvals{\textbf{87.7}}{\textbf{68.0}}{\textbf{97.1}}{\textbf{89.1}}
& \rvals{\textbf{89.2}}{\textbf{68.8}}{\textbf{97.0}}{\textbf{87.0}}
& \rvals{\textbf{88.8}}{\textbf{68.2}}{\textbf{95.3}}{\textbf{84.5}}
& \rvals{\textbf{88.9}}{\textbf{68.7}}{\textbf{96.9}}{\textbf{87.6}} \\

\midrule
\noalign{\vskip -0.4mm}
\multicolumn{11}{@{}c@{}}{\textbf{Eyecandies \(\rightarrow\) MVTec 3D-AD / ZS-Cross} (AUPRO@30\,/\,@5\,/\,P-AUC\,/\,I-AUC)} \\
\noalign{\vskip -0.4mm}
\midrule

\cmark &  &  &  &
& \rvals{86.8}{61.8}{95.1}{75.2}
& \rvals{84.9}{59.4}{93.8}{72.9}
& \rvals{82.0}{55.5}{91.6}{71.0}
& \rvals{80.8}{54.6}{91.5}{68.5}
& \rvals{79.6}{49.8}{90.0}{67.8}
& \rvals{82.8}{56.2}{92.4}{71.1} \\

\cmark & \cmark & \cmark &  &
& \rvals{87.1}{62.3}{95.3}{75.5}
& \rvals{86.3}{61.7}{94.3}{74.7}
& \rvals{85.1}{60.1}{93.8}{74.2}
& \rvals{82.5}{56.8}{92.4}{70.5}
& \rvals{81.0}{51.5}{90.9}{69.2}
& \rvals{84.4}{58.5}{93.3}{72.8} \\

\cmark &  &  & \cmark & \cmark
& \rvals{86.9}{62.0}{95.2}{75.4}
& \rvals{85.2}{59.8}{94.0}{73.2}
& \rvals{82.6}{56.0}{91.8}{71.5}
& \rvals{85.2}{59.4}{93.6}{73.2}
& \rvals{83.7}{54.4}{92.6}{71.9}
& \rvals{84.7}{58.3}{93.4}{73.0} \\

\rowoursmf
\cmark & \cmark & \cmark & \cmark & \cmark
& \rvals{\textbf{87.3}}{\textbf{62.6}}{\textbf{95.5}}{\textbf{75.8}}
& \rvals{\textbf{86.8}}{\textbf{62.2}}{\textbf{94.5}}{\textbf{75.0}}
& \rvals{\textbf{85.6}}{\textbf{60.6}}{\textbf{94.0}}{\textbf{74.7}}
& \rvals{\textbf{85.6}}{\textbf{59.8}}{\textbf{93.8}}{\textbf{73.6}}
& \rvals{\textbf{84.1}}{\textbf{54.8}}{\textbf{92.9}}{\textbf{72.3}}
& \rvals{\textbf{85.9}}{\textbf{60.0}}{\textbf{94.1}}{\textbf{74.3}} \\

\bottomrule
\end{tabularx}
}

\par\smallskip
\begin{minipage}{\linewidth}
\scriptsize
Each row represents a separately trained model supervised only under the checked configurations. All five configurations are evaluated. Avg. denotes their mean.
\end{minipage}

\vspace{-4.0mm}
\end{table*}

\begin{table}[!t]

\caption{Ablation of matching-type selection and aggregation.}
\label{tab:relation_set_inference_ablation}
\vspace{-1.5mm}
\centering

{\scriptsize
\renewcommand{\arraystretch}{1.0}
\setlength{\tabcolsep}{0pt}
\setlength{\heavyrulewidth}{0.14em}
\providecommand{\relbox}{}
\renewcommand{\relbox}[1]{\makebox[1.78em][r]{#1}}
\renewcommand{\rvals}[4]{%
\relbox{#1}\,/\,%
\relbox{#2}\,/\,%
\relbox{#3}\,/\,%
\relbox{#4}%
}

\begin{tabularx}{\columnwidth}{@{}
>{\raggedright\arraybackslash}p{2.45cm}
@{\hspace{1.0pt}\vsep\hspace{1.2pt}}
>{\centering\arraybackslash}X
@{\hspace{1.2pt}\vsep\hspace{1.2pt}}
>{\centering\arraybackslash}X
@{}}

\toprule
\noalign{\vskip -0.4mm}

\makecell[c]{Matching choice \(\downarrow\)}
&
\makecell[c]{Eyecandies / FS-Multi}
&
\makecell[c]{Eyecandies\(\rightarrow\)MVTec 3D-AD}
\\

\noalign{\vskip -0.4mm}
\cmidrule{1-1}
\cmidrule{2-2}
\cmidrule{3-3}
\noalign{\vskip -0.4mm}

\makecell[c]{Metrics \(\rightarrow\)}
&
\metrichead
&
\metrichead
\\

\noalign{\vskip -0.4mm}
\midrule

\(\mathrm{RP}\) only
&
\rvals{89.4}{69.0}{97.4}{88.8}
&
\rvals{86.8}{62.2}{94.5}{75.0}
\\

\(\mathrm{RT}\) only
&
\rvals{87.7}{68.0}{97.1}{\textbf{89.1}}
&
\rvals{85.6}{60.6}{94.0}{74.7}
\\

Post-hoc map avg.
&
\rvals{88.4}{67.9}{97.4}{88.5}
&
\rvals{86.0}{61.5}{94.2}{75.1}
\\

\rowoursmf
Joint aggregation
&
\rvals{\textbf{89.5}}{\textbf{69.3}}{\textbf{97.6}}{88.8}
&
\rvals{\textbf{87.3}}{\textbf{62.6}}{\textbf{95.5}}{\textbf{75.8}}
\\

\bottomrule
\end{tabularx}
}
\par\smallskip
\begin{minipage}{\linewidth}
\scriptsize
All variants use the same GemiAD-F(DINOv1) checkpoint per setting.
Post-hoc averaging equally weights the RP-only and RT-only
anomaly maps. Joint aggregation combines type-specific
matching representations before prediction.
\end{minipage}
\vspace{-3mm}
\end{table}

\begin{table}[!t]

\caption{Ablation of shared matching representation and prediction.}
\label{tab:shared_relation_interface_ablation}
\vspace{-1.5mm}
\centering

{\scriptsize
\renewcommand{\arraystretch}{0.92}
\setlength{\tabcolsep}{0pt}
\setlength{\heavyrulewidth}{0.14em}

\providecommand{\relbox}{}
\renewcommand{\relbox}[1]{\makebox[1.78em][r]{#1}}
\renewcommand{\rvals}[4]{%
\relbox{#1}\,/\,%
\relbox{#2}\,/\,%
\relbox{#3}\,/\,%
\relbox{#4}%
}

\begin{tabularx}{\columnwidth}{@{}
>{\raggedright\arraybackslash}p{2.18cm}
@{\hspace{1.0pt}\vsep\hspace{1.2pt}}
>{\centering\arraybackslash}X
@{\hspace{1.2pt}\vsep\hspace{1.2pt}}
>{\centering\arraybackslash}X
@{}}

\toprule
\noalign{\vskip -0.4mm}

\makecell[c]{Interface design \(\downarrow\)}
&
\makecell[c]{Eyecandies / FS-Multi}
&
\makecell[c]{Eyecandies\(\rightarrow\)MVTec 3D-AD}
\\

\noalign{\vskip -0.4mm}
\cmidrule{1-1}
\cmidrule{2-2}
\cmidrule{3-3}
\noalign{\vskip -0.4mm}

\makecell[c]{Metrics \(\rightarrow\)}
&
\metrichead
&
\metrichead
\\

\noalign{\vskip -0.4mm}
\midrule

Masked fusion
&
\rvals{85.8}{64.2}{94.2}{83.6}
&
\rvals{82.3}{55.1}{91.4}{70.0}
\\
Separate heads
&
\rvals{88.1}{66.9}{96.1}{86.4}
&
\rvals{84.8}{58.4}{93.1}{72.9}
\\

Untyped tokens
&
\rvals{87.0}{65.2}{95.2}{85.3}
&
\rvals{83.5}{56.7}{91.8}{71.0}
\\

Mean type pooling
&
\rvals{88.6}{68.2}{96.7}{87.2}
&
\rvals{85.5}{59.4}{93.8}{73.8}
\\

\rowoursmf
GemiAD-F (full)
&
\rvals{\textbf{88.9}}{\textbf{68.7}}{\textbf{96.9}}{\textbf{87.6}}
&
\rvals{\textbf{85.9}}{\textbf{60.0}}{\textbf{94.1}}{\textbf{74.3}}
\\

\bottomrule
\end{tabularx}
}
\par\smallskip
\begin{minipage}{\linewidth}
\scriptsize
All GemiAD-F(DINOv1) variants are separately retrained.
Masked fusion fuses available modality features.
Separate heads are configuration-specific.
Untyped tokens omit type and direction embeddings.
Mean type pooling preserves candidate embeddings but weights valid types uniformly.
Results are averaged over RPT/RP/RT/R/P inference.
\end{minipage}
\vspace{-1.5mm}
\end{table}

\begin{table}[!t]

\caption{Ablation of filtering and residual guidance.}
\label{tab:mf_residual_filtering_ablation}
\vspace{-1.5mm}
\centering

{\scriptsize
\renewcommand{\arraystretch}{0.92}
\setlength{\tabcolsep}{0pt}
\setlength{\heavyrulewidth}{0.14em}

\providecommand{\filtbox}{}
\renewcommand{\filtbox}[1]{\makebox[1.78em][r]{#1}}
\renewcommand{\rvals}[4]{%
\filtbox{#1}\,/\,%
\filtbox{#2}\,/\,%
\filtbox{#3}\,/\,%
\filtbox{#4}%
}

\begin{tabularx}{\columnwidth}{@{}
>{\raggedright\arraybackslash}p{2.42cm}
@{\hspace{1.0pt}\vsep\hspace{1.2pt}}
>{\centering\arraybackslash}X
@{\hspace{1.2pt}\vsep\hspace{1.2pt}}
>{\centering\arraybackslash}X
@{}}

\toprule
\noalign{\vskip -0.4mm}

\makecell[c]{Prediction design \(\downarrow\)}
&
\makecell[c]{MVTec 3D-AD / FS-Multi}
&
\makecell[c]{Eyecandies\(\rightarrow\)MVTec 3D-AD}
\\

\noalign{\vskip -0.4mm}
\cmidrule{1-1}
\cmidrule{2-2}
\cmidrule{3-3}
\noalign{\vskip -0.4mm}

\makecell[c]{Metrics \(\rightarrow\)}
&
\metrichead
&
\metrichead
\\

\noalign{\vskip -0.4mm}
\midrule

\rowoursm
Matching only
&
\rvals{95.1}{78.5}{98.5}{86.3}
&
\rvals{86.7}{61.8}{94.5}{74.0}
\\

Spatial decoder only
&
\rvals{93.9}{76.1}{97.8}{84.9}
&
\rvals{85.2}{59.4}{93.2}{72.5}
\\

Map averaging
&
\rvals{95.2}{79.4}{98.5}{86.5}
&
\rvals{87.0}{62.1}{94.8}{74.7}
\\

\rowoursmf
Residual-guided filtering
&
\rvals{\textbf{95.7}}{\textbf{80.8}}{\textbf{98.7}}{\textbf{87.3}}
&
\rvals{\textbf{87.3}}{\textbf{62.6}}{\textbf{95.5}}{\textbf{75.8}}
\\

\bottomrule
\end{tabularx}
}
\par\smallskip
\begin{minipage}{\linewidth}
\scriptsize
All use a DINOv1 RGB backbone with RPT inputs. Spatial-decoder-only is retrained without the matching-logit residual.
Matching-only (GemiAD), residual-guided filtering (GemiAD-F), and their equal-weight map ensemble share one checkpoint per setting.
\end{minipage}
\vspace{-3mm}
\end{table}

\providecommand{\vsep}{\hspace{1.4pt}\vrule width 0.35pt\hspace{1.4pt}}

\providecommand{\rvals}[4]{}
\renewcommand{\rvals}[4]{%
\makebox[2.05em][r]{#1}\hspace{0.18em}/\hspace{0.18em}%
\makebox[2.05em][r]{#2}\hspace{0.18em}/\hspace{0.18em}%
\makebox[2.05em][r]{#3}\hspace{0.18em}/\hspace{0.18em}%
\makebox[2.05em][r]{#4}%
}

\providecommand{\metrichead}{}
\renewcommand{\metrichead}{@30/@5/P-AUC/I-AUC}

\begin{table}[!t]

\caption{Ablation of OT-derived RGB–Point candidate weights.}
\label{tab:eyecan_ot_ablation}
\vspace{-1.5mm}
\centering
{\scriptsize
\setlength{\tabcolsep}{0pt}
\renewcommand{\arraystretch}{0.9}
\setlength{\heavyrulewidth}{0.14em}

\begin{tabularx}{\columnwidth}{@{}
>{\centering\arraybackslash}p{1.35cm}
@{\vsep}
Y
@{\vsep}
Y
@{}}
\toprule
\noalign{\vskip -0.4mm}
\makecell[c]{Design $\downarrow$} &
\multicolumn{1}{c@{\vsep}}{Eyecandies / FS-One} &
\multicolumn{1}{c@{}}{Eyecandies / ZS-OVR} \\
\noalign{\vskip -0.4mm}
\cmidrule{1-1}\cmidrule{2-2}\cmidrule{3-3}
\noalign{\vskip -0.4mm}
\makecell[c]{Metrics $\rightarrow$}
& \makecell[c]{\metrichead}
& \makecell[c]{\metrichead} \\
\noalign{\vskip -0.4mm}
\midrule

w/o OT
& \rvals{92.5}{73.6}{98.4}{90.9}
& \rvals{85.9}{57.0}{\textbf{96.2}}{76.8} \\

\rowoursmfabl
w/ OT
& \rvals{\textbf{93.5}}{\textbf{75.9}}{\textbf{98.7}}{\textbf{91.2}}
& \rvals{\textbf{86.4}}{\textbf{59.8}}{\textbf{96.2}}{\textbf{78.8}} \\

\bottomrule
\end{tabularx}
}
\par\smallskip
\begin{minipage}{\linewidth}
\scriptsize
GemiAD-F(DINOv1) uses RPT inputs on Eyecandies. 
The retrained ``w/o OT'' variant fixes each candidate's OT weight
field to \(1\) and retains nearest-distance
selection.
\end{minipage}
\vspace{-5mm}
\end{table}

\begin{figure}[!t]
  \centering
  \includegraphics[width=\columnwidth]{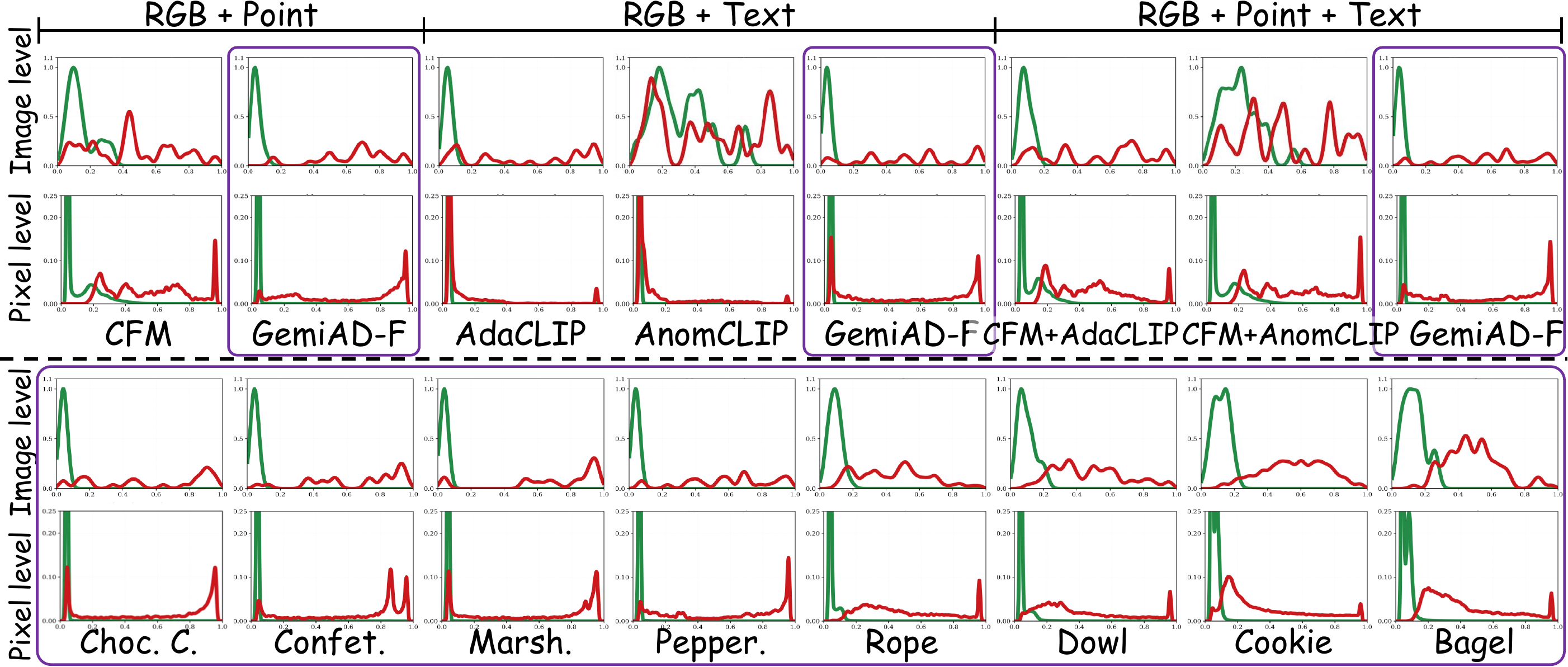}
  \vspace{-4.0mm}
\caption{Image- and pixel-level anomaly-score distributions under FS-One, estimated by KDE. Above the dashed line: method comparisons on \textit{LicoriceSandwich}.
Below: GemiAD-F with RPT inputs across categories from both datasets. Purple boxes identify GemiAD-F. Green and red curves denote normal and anomalous distributions, respectively.}
  \label{fig:kde_score}
  \vspace{-2.0mm}
\end{figure}

\begin{figure}[!t]
  \centering
  \includegraphics[width=\columnwidth]{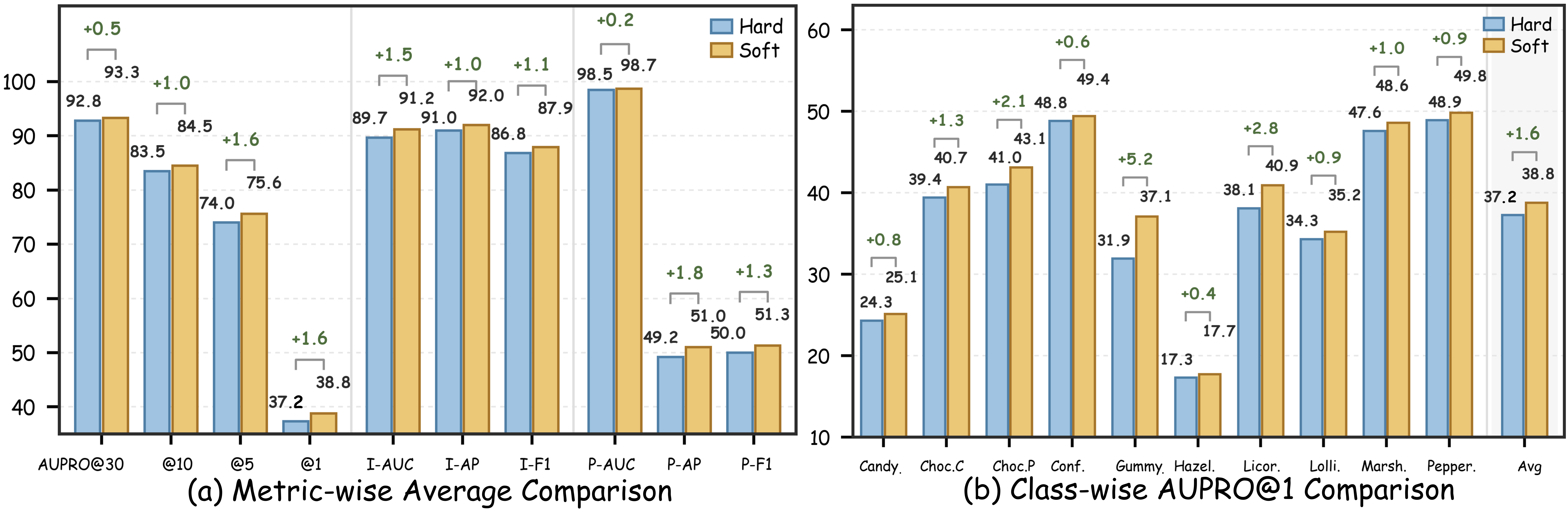}
  \par\vspace{-1mm}
    \caption{HardMix versus SoftMix within SyncSoftMix for GemiAD(DINOv1) on Eyecandies~\cite{eyecan} under FS-One with RPT inputs. (a) Category-averaged metrics. (b) Category-wise AUPRO@1 and its mean (Avg.). The variants differ only in the mixing coefficient \(\lambda\), shared by RGB and Point:
    \(\lambda=1\) for HardMix and
    \(\lambda\sim\mathcal U(0.4,0.95)\) for SoftMix.}
    \label{fig:soft_or_hard}
  \vspace{-2mm}
\end{figure}

\begin{figure}[!t]
  \centering
  \includegraphics[width=\columnwidth]{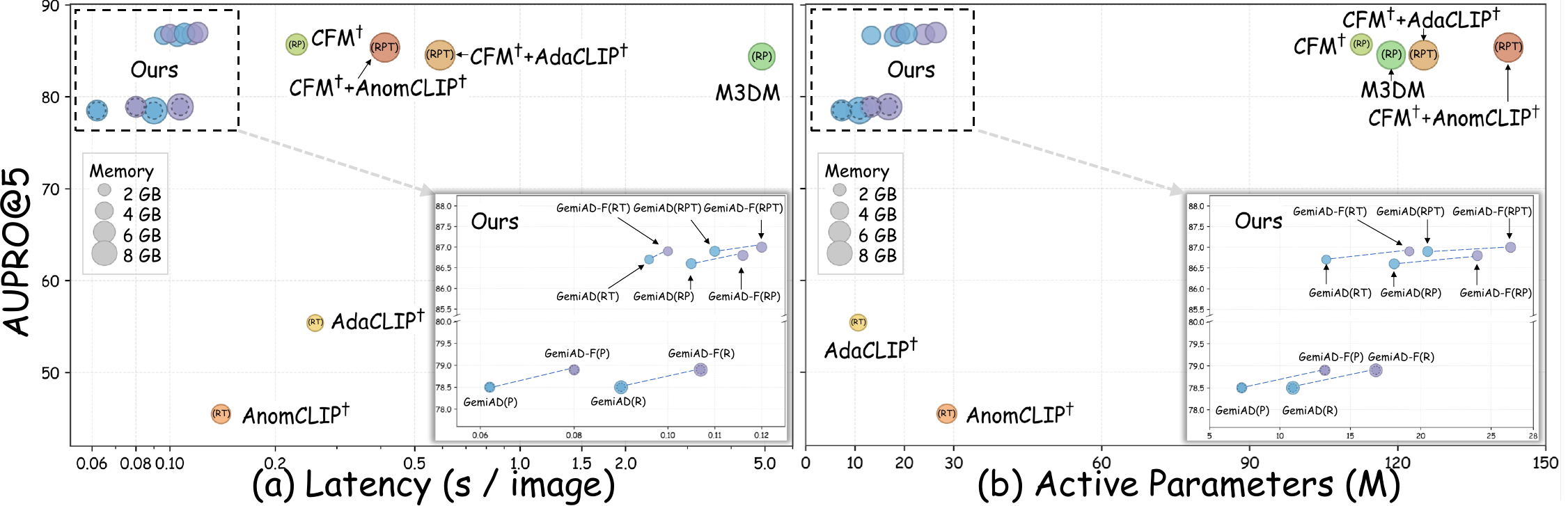}
  \vspace{-4.0mm}
\caption{Detection performance and inference cost on MVTec 3D-AD under FS-One.
AUPRO@5 is plotted versus (a) inference latency and (b) active parameters
(excluding frozen foundation encoders).
Bubble area denotes peak GPU memory, and dashed inner circles
denote reference-bank memory for R/P. Insets magnify the GemiAD region.
Please zoom in for details.}
\label{fig:efficiency_v3}
  \vspace{-4.0mm}
\end{figure}

\subsection{Further Analysis and Computational Cost}
\label{sec:further_analysis}

\subsubsection{Anomaly Score Distributions}

We examine normal--anomalous score separation under FS-One
(Fig.~\ref{fig:kde_score}).
Above the dashed line, we compare methods on
\textit{LicoriceSandwich} under RP, RT, and RPT inputs.
GemiAD-F (purple boxes) shows clearer normal--anomalous separation,
particularly at the pixel level, where several baselines exhibit
overlapping distributions or high-score tails for normal pixels.
Below the dashed line, GemiAD-F with RPT inputs shows similar
separation across representative categories from both datasets.

\subsubsection{Soft Feature Synthesis}
\label{sec:softmix_ablation}

We compare soft mixing with hard replacement within
SyncSoftMix for GemiAD(DINOv1) on Eyecandies FS-One
under RPT inference (Fig.~\ref{fig:soft_or_hard}).
SoftMix and HardMix differ only in how the mixing
coefficient shared by RGB and Point is set.
Soft mixing improves all reported category-averaged metrics,
raising AUPRO@5 from 74.0 to 75.6 and I-AUROC from 89.7 to 91.2.
AUPRO@1 improves across all ten categories
(from 31.9 to 37.1 on \textit{GummyBear}).

\subsubsection{Computational Cost}

Fig.~\ref{fig:efficiency_v3} compares performance and inference cost
across all five test-input configurations
on MVTec 3D-AD FS-One (NVIDIA A100, batch size 1).
Active parameters are those used under each configuration,
excluding frozen foundation encoders.
Latency covers the full inference pipeline, including encoders
and prediction modules.
Peak GPU memory covers the same pipeline, including reference banks for R/P inference.
Under RPT, GemiAD-F(DINOv3) achieves 87.0 AUPRO@5
with 26.39M active parameters, 3.86\,GB peak GPU memory,
and 0.12\,s/image latency.
Our method offers a favorable balance of detection performance
and computational efficiency compared with the corresponding baselines.

\section{Conclusion}

We formulate the more challenging task of \textit{generalized MIAD},
jointly considering data availability, training modalities,
and deployment inputs.
\textit{GemiAD} unifies heterogeneous matching cues through
shared encoding and learned aggregation to jointly exploit
available training information.
With spatially aligned anomaly supervision from SyncSoftMix,
complete-to-reduced training jointly supervises complete and
reduced input configurations through modality dropout.
Each RPT-trained model supports all five deployment input configurations
within its data-availability setting without retraining.
Extensive experiments on MVTec 3D-AD and Eyecandies across four
data-availability settings demonstrate the superiority of GemiAD
in anomaly detection and localization.
Variants trained only on test-available modalities outperform
corresponding baselines, while complete-to-reduced training
further improves reduced-input prediction.
\textit{Future work} will explore evolving normal references,
time-varying sensor availability, and depth and infrared
imagery to broaden the scope of generalized MIAD.

\bibliographystyle{IEEEtran}
\bibliography{egbib}

@article{survey3,
  title={{3D} Vision-Based Anomaly Detection in Manufacturing: A Survey},
  author={Du, Juan and Tao, Chengyu and Cao, Xuanming and Tsung, Fugee},
  journal={Front. Eng. Manag.},
  volume={12},
  number={2},
  pages={343--360},
  year={2025},
}

@inproceedings{raid,
    title     = {{RAID}: Retrieval-Augmented Anomaly Detection},
    author    = {Cai, Mingxiu and Zhang, Zhe and Wu, Gaochang and Chai, Tianyou and Zhu, Xiatian},
    booktitle={Proc. IEEE/CVF Conf. Comput. Vis. Pattern Recognit.},
    year      = {2026},
    pages     = {21367-21378}
}

@InProceedings{unet,
  author    = {Olaf Ronneberger and Philipp Fischer and Thomas Brox},
  title     = {{U-Net}: Convolutional Networks for Biomedical Image Segmentation},
  booktitle={Proc. Int. Conf. Med. Image Comput. Comput. Assist. Interv.},
  series = {Lect. Notes Comput. Sci.},
  volume    = {9351},
  pages     = {234--241},
  year      = {2015},
  publisher = {Springer},
}

@article{pc2d1,
  title={Multimodal Industrial Anomaly Detection via Attention-Enhanced Memory-Guided Network},
  author={Liu, Shuaibo and Luan, Xiaoli and Li, Yueyang},
  journal={IEEE Trans. Multimedia},
  year={2026},
  volume={28},
  pages={1133--1147},
}

@article{pc2d2,
  title={Multimodal Industrial Anomaly Detection via Uni-Modal and Cross-Modal Fusion},
  author={Cheng, Hao and Luo, Jiaxiang and Zhang, Xianyong},
  journal={IEEE Trans. Ind. Informat.},
  year={2025},
  volume={21},
  number={6},
  pages={5000-5010},
   
}

@article{pc2d3,
  title={Multimodal Industrial Anomaly Detection via Geometric Prior},
  author={Li, Min and He, Jinghui and Li, Gang and Li, Jiachen and Wan, Jin and Han, Delong},
  journal={IEEE Trans. Circuits Syst. Video Technol.},
  year={2026},
  volume={36},
  number={3},
  pages={2854-2866},
   
}

@article{pc2d4,
  title={{2M3DF}: Advancing {3D} industrial defect detection with multi perspective multimodal fusion network},
  author={Asad, Mujtaba and Azeem, Waqar and Jiang, He and Mustafa, Hafiz Tayyab and Yang, Jie and Liu, Wei},
   journal={IEEE Trans. Circuits Syst. Video Technol.},
  volume={35},
  number={7},
  pages={6803--6815},
  year={2025}
}

@article{dinov3,
  title={{DINOv3}},
  author={Sim{\'e}oni, Oriane and others},
  journal={arXiv preprint arXiv:2508.10104},
  year={2025}
}

@article{otsinkhorn,
  title={{Sinkhorn} distances: Lightspeed computation of optimal transport},
  author={Cuturi, Marco},
  journal={Proc. Adv. Neural Inf. Process. Syst.},
  volume={26},
  year={2013}
}

@inproceedings{btp2026,
  title={Back to Point: Exploring Point-Language Models for Zero-Shot {3D} Anomaly Detection},
  author={Li, Kaiqiang and Li, Gang and Zhou, Mingle and Li, Min and Han, Delong and Wan, Jin},
  booktitle={Proc. IEEE/CVF Conf. Comput. Vis. Pattern Recognit.},
  pages={14167--14177},
  year={2026}
}

@inproceedings{depth2d6,
  title={{BridgeNet}: A Unified Multimodal Framework for Bridging {2D} and {3D} Industrial Anomaly Detection},
  author={Xiang, An and Huang, Zixuan and Gao, Xitong and Ye, Kejiang and Xu, Cheng-zhong},
  booktitle={Proc. ACM Int. Conf. Multimed.},
  pages={1579--1587},
  year={2025}
}

@inproceedings{mvtec,
  title={{MVTec AD}--A comprehensive real-world dataset for unsupervised anomaly detection},
  author={Bergmann, Paul and Fauser, Michael and Sattlegger, David and Steger, Carsten},
  booktitle={Proc. IEEE Conf. Comput. Vis. Pattern Recognit.},
  pages={9592--9600},
  year={2019}
}

@inproceedings{visa,
  title={Spot-the-difference self-supervised pre-training for anomaly detection and segmentation},
  author={Zou, Yang and Jeong, Jongheon and Pemula, Latha and Zhang, Dongqing and Dabeer, Onkar},
  booktitle={Proc. Eur. Conf. Comput. Vis.},
  pages={392--408},
  year={2022},
  
}

@article{udass,
  author={Zhang, Zhe and Wu, Gaochang and Zhang, Jing and Zhu, Xiatian and Tao, Dacheng and Chai, Tianyou},
  journal={IEEE Trans. Pattern Anal. Mach. Intell.}, 
  title={Unified Domain Adaptive Semantic Segmentation}, 
  year={2025},
  volume={47},
  number={8},
  pages={6731-6748},
}

@inproceedings{glass,
  title={A unified anomaly synthesis strategy with gradient ascent for industrial anomaly detection and localization},
  author={Chen, Qiyu and Luo, Huiyuan and Lv, Chengkan and Zhang, Zhengtao},
  booktitle={Proc. Eur. Conf. Comput. Vis.},
  pages={37--54},
  year={2025},
  
}

@article{pointadplus,
  title={{PointAD+}: Learning Hierarchical Representations for Zero-shot {3D} Anomaly Detection},
  author={Zhou, Qihang and He, Shibo and Yan, Jiangtao and Meng, Wenchao and Chen, Jiming},
  journal={arXiv preprint arXiv:2509.03277},
  year={2025}
}

@ARTICLE{zuma,
  author={Ma, Yunfeng and others},
  journal={IEEE Trans. Pattern Anal. Mach. Intell.}, 
  title={{ZUMA}: Training-Free Zero-Shot Unified Multimodal Anomaly Detection}, 
  year={2026},
  volume={48},
  number={6},
  pages={6601--6614}}

@inproceedings{dinomaly,
  title={Dinomaly: The less is more philosophy in multi-class unsupervised anomaly detection},
  author={Guo, Jia and Lu, Shuai and Zhang, Weihang and Chen, Fang and Li, Huiqi and Liao, Hongen},
  booktitle={Proc. IEEE/CVF Conf. Comput. Vis. Pattern Recognit.},
  pages={20405--20415},
  year={2025}
}

@article{uniad,
  title={A unified model for multi-class anomaly detection},
  author={You, Zhiyuan and others},
  journal={Proc. Adv. Neural Inf. Process. Syst.},
  volume={35},
  pages={4571--4584},
  year={2022}
}

@inproceedings{diceloss,
  title={{V-Net}: Fully convolutional neural networks for volumetric medical image segmentation},
  author={Milletari, Fausto and Navab, Nassir and Ahmadi, Seyed-Ahmad},
  booktitle={Proc. Int. Conf. 3D Vis.},
  pages={565--571},
  year={2016}
}

@inproceedings{patchcore,
  title={Towards total recall in industrial anomaly detection},
  author={Roth, Karsten and Pemula, Latha and Zepeda, Joaquin and Sch{\"o}lkopf, Bernhard and Brox, Thomas and Gehler, Peter},
  booktitle={Proc. IEEE Conf. Comput. Vis. Pattern Recognit.},
  pages={14318--14328},
  year={2022}
}

@article{mambaad,
  title={{MambaAD}: Exploring state space models for multi-class unsupervised anomaly detection},
  author={He, Haoyang and others},
  journal={Adv. Neural Inf. Process. Syst.},
  volume={37},
  pages={71162--71187},
  year={2024}
}

@inproceedings{draem,
title={{DRAEM} -- A discriminatively trained reconstruction embedding for surface anomaly detection},
  author={Zavrtanik, Vitjan and Kristan, Matej and Sko{\v{c}}aj, Danijel},
  booktitle={Proc. IEEE/CVF Int. Conf. Comput. Vis.},
  pages={8330--8339},
  year={2021}
}

@inproceedings{padim,
  title={{PaDiM}: a patch distribution modeling framework for anomaly detection and localization},
  author={Defard, Thomas and Setkov, Aleksandr and Loesch, Angelique and Audigier, Romaric},
  booktitle={Proc. Int. Conf. Pattern Recognit. Workshops},
  pages={475--489},
  year={2021},
  
}

@inproceedings{dino,
  title={Emerging properties in self-supervised vision transformers},
  author={Caron, Mathilde and others},
  booktitle={Proc. IEEE/CVF Int. Conf. Comput. Vis.},
  pages={9650--9660},
  year={2021}
}

@article{stereo2,
  title={Cost Volume Aggregation in Stereo Matching Revisited: A Disparity Classification Perspective},
  author={Wang, Yun and Wang, Longguang and Li, Kunhong and Zhang, Yongjian and Wu, Dapeng Oliver and Guo, Yulan},
  journal={IEEE Trans. Image Process.},
  year={2024},
  pages={6425-6438},
   
}

@article{survey1,
  title={A survey on visual anomaly detection: Challenge, approach, and prospect},
  author={Cao, Yunkang and others},
  journal={arXiv preprint arXiv:2401.16402},
  year={2024}
}

@inproceedings{focalloss,
  title={Focal loss for dense object detection},
  author={Lin, Tsung-Yi and Goyal, Priya and Girshick, Ross and He, Kaiming and Doll{\'a}r, Piotr},
  booktitle={Proc. IEEE Int. Conf. Comput. Vis.},
  pages={2980--2988},
  year={2017}
}

@inproceedings{sam2,
  title={{SAM 2}: Segment Anything in Images and Videos},
  author={Ravi, Nikhila and others},
  booktitle={Proc. Int. Conf. Learn. Represent.},
  year={2025}
}

@inproceedings{simplenet,
  title={{SimpleNet}: A simple network for image anomaly detection and localization},
  author={Liu, Zhikang and Zhou, Yiming and Xu, Yuansheng and Wang, Zilei},
  booktitle={Proc. IEEE Conf. Comput. Vis. Pattern Recognit.},
  pages={20402--20411},
  year={2023}
}

@inproceedings{m3dm,
  title={Multimodal Industrial Anomaly Detection via Hybrid Fusion},
  author={Wang, Yue and Peng, Jinlong and Zhang, Jiangning and Yi, Ran and Wang, Yabiao and Wang, Chengjie},
  booktitle={Proc. IEEE Conf. Comput. Vis. Pattern Recognit.},
  pages={8032--8041},
  year={2023}
}

@inproceedings{cfm,
  title={Multimodal industrial anomaly detection by crossmodal feature mapping},
  author={Costanzino, Alex and Ramirez, Pierluigi Zama and Lisanti, Giuseppe and Di Stefano, Luigi},
  booktitle={Proc. IEEE Conf. Comput. Vis. Pattern Recognit.},
  pages={17234--17243},
  year={2024}
}

@inproceedings{clipac,
  title={Learning transferable visual models from natural language supervision},
  author={Radford, Alec and others},
  booktitle={Proc. Int. Conf. Mach. Learn.},
  pages={8748--8763},
  year={2021},
}

@article{coop,
  title={Learning to prompt for vision-language models},
  author={Zhou, Kaiyang and Yang, Jingkang and Loy, Chen Change and Liu, Ziwei},
  journal={Int. J. Comput. Vis.},
  volume={130},
  number={9},
  pages={2337--2348},
  year={2022},
   
}

@inproceedings{winclip,
  title={{WinCLIP}: Zero-/few-shot anomaly classification and segmentation},
  author={Jeong, Jongheon and Zou, Yang and Kim, Taewan and Zhang, Dongqing and Ravichandran, Avinash and Dabeer, Onkar},
  booktitle={Proc. IEEE Conf. Comput. Vis. Pattern Recognit.},
  pages={19606--19616},
  year={2023}
}

@article{aprilgan,
  title={{APRIL-GAN}: A Zero-/Few-Shot Anomaly Classification and Segmentation Method for {CVPR} 2023 {VAND} Workshop Challenge Tracks 1\&2: 1st Place on Zero-shot {AD} and 4th Place on Few-shot {AD}},
  author={Chen, Xuhai and Han, Yue and Zhang, Jiangning},
  year={2023},
  journal={arXiv preprint arXiv:2305.17382},
}

@inproceedings{anomalyclip,
  title={{AnomalyCLIP}: Object-agnostic Prompt Learning for Zero-shot Anomaly Detection},
  author={Zhou, Qihang and Pang, Guansong and Tian, Yu and He, Shibo and Chen, Jiming},
  booktitle={Proc. Int. Conf. Learn. Represent.},
  pages={1--10},
  year={2024}
}

@inproceedings{adaclip,
title={{AdaCLIP}: Adapting {CLIP} with Hybrid Learnable Prompts for Zero-Shot Anomaly Detection},
author={Cao, Yunkang and Zhang, Jiangning and Frittoli, Luca and Cheng, Yuqi and Shen, Weiming and Boracchi, Giacomo},
booktitle={Proc. Eur. Conf. Comput. Vis.},
pages={55--72},
year={2024}
}

@ARTICLE{geoni,
  author={Wu, Gaochang and Zhou, Yuemei and Fang, Lu and Liu, Yebin and Chai, Tianyou},
  journal={IEEE Trans. Pattern Anal. Mach. Intell.}, 
  title={{Geo-NI}: Geometry-Aware Neural Interpolation for Light Field Rendering}, 
  year={2025},
  volume={47},
  number={12},
  pages={11091-11106}}

@ARTICLE{pami1,
  author={Zhang, Hui and Wang, Zheng and Zeng, Dan and Wu, Zuxuan and Jiang, Yu-Gang},
  journal={IEEE Trans. Pattern Anal. Mach. Intell.}, 
  title={{DiffusionAD}: Norm-Guided One-Step Denoising Diffusion for Anomaly Detection}, 
  year={2025},
  volume={47},
  number={8},
  pages={7140-7152},
}

@ARTICLE{pami2,
  author={Wang, Chengjie and others},
  journal={IEEE Trans. Pattern Anal. Mach. Intell.}, 
  title={{M3DM-NR}: {RGB-3D} Noisy-Resistant Industrial Anomaly Detection via Multimodal Denoising}, 
  year={2025},
  volume={47},
  number={11},
  pages={9981--9993},
}

@inproceedings{ast,
  title={Asymmetric student-teacher networks for industrial anomaly detection},
  author={Rudolph, Marco and Wehrbein, Tom and Rosenhahn, Bodo and Wandt, Bastian},
  booktitle={Proc. IEEE/CVF Winter Conf. Appl. Comput. Vis.},
  pages={2592--2602},
  year={2023}
}

@inproceedings{btf,
title={Back to the feature: classical {3D} features are (almost) all you need for {3D} anomaly detection},
author={Horwitz, Eliahu and Hoshen, Yedid},
booktitle={Proc. IEEE/CVF Conf. Comput. Vis. Pattern Recognit. Workshops},
pages={2968--2977},
year={2023}
}

@article{survey0,
  title={A survey on {RGB}, {3D}, and multimodal approaches for unsupervised industrial image anomaly detection},
  author={Lin, Yuxuan and others},
  journal={Inf. Fusion},
  volume = {121},
  pages = {103139},
  year = {2025},
  publisher={Elsevier}
}

@inproceedings{mvtec3d,
title={The {MVTec 3D-AD} Dataset for Unsupervised {3D} Anomaly Detection and Localization},
author={Bergmann, Paul and Jin, Xin and Sattlegger, David and Steger, Carsten},
booktitle={Proc. Int. Joint Conf. Comput. Vis. Imaging Comput. Graph. Theory Appl.},
volume={5: VISAPP},
pages={202--213},
year={2022},
}

@inproceedings{eyecan,
  title={The {Eyecandies} dataset for unsupervised multimodal anomaly detection and localization},
  author={Bonfiglioli, Luca and Toschi, Marco and Silvestri, Davide and Fioraio, Nicola and De Gregorio, Daniele},
  booktitle={Proc. Asian Conf. Comput. Vis.},
  pages={3586--3602},
  year={2022}
}

@InProceedings{costfilter,
  title = 	 {{CostFilter-AD}: Enhancing Anomaly Detection through Matching Cost Filtering},
  author =       {Zhang, Zhe and Cai, Mingxiu and Wang, Hanxiao and Wu, Gaochang and Chai, Tianyou and Zhu, Xiatian},
  booktitle = {Proc. Int. Conf. Mach. Learn.},
  pages = 	 {74540--74564},
  year = 	 {2025},
  volume = 	 {267},
}

@inproceedings{mmrd,
  title={Rethinking reverse distillation for multi-modal anomaly detection},
  author={Gu, Zhihao and others},
  booktitle={Proc. AAAI Conf. Artif. Intell.},
  volume={38},
  number={8},
  pages={8445--8453},
  year={2024}
}

@inproceedings{pointmae,
  title={Masked Autoencoders for Point Cloud Self-Supervised Learning},
  author={Pang, Yatian and Wang, Wenxiao and Tay, Francis E. H. and Liu, Wei and Tian, Yonghong and Yuan, Li},
  booktitle={Proc. Eur. Conf. Comput. Vis.},
  pages={604--621},
  year={2022},
  
}

@inproceedings{easynet,
  title={{EasyNet}: An easy network for {3D} industrial anomaly detection},
  author={Chen, Ruitao and others},
  booktitle={Proc. ACM Int. Conf. Multimed.},
  pages={7038--7046},
  year={2023}
}

@ARTICLE{clipsurvey,
  author={Xu, Peng and Zhu, Xiatian and Clifton, David A.},
  journal={IEEE Trans. Pattern Anal. Mach. Intell.}, 
  title={Multimodal Learning With Transformers: A Survey}, 
  year={2023},
  volume={45},
  number={10},
  pages={12113-12132},
}

@inproceedings{gsclip,
  author    = {Deng, Zehao and Liu, An and Wang, Yan},
  title     = {{GS-CLIP}: Zero-shot {3D} Anomaly Detection by
               Geometry-Aware Prompt and Synergistic View
               Representation Learning},
  booktitle = {Proc. IEEE/CVF Conf. Comput. Vis. Pattern Recognit.},
  year      = {2026},
  pages     = {35587--35596}
}

@inproceedings{cheatdepth,
  title={Cheating depth: Enhancing {3D} surface anomaly detection via depth simulation},
  author={Zavrtanik, Vitjan and Kristan, Matej and Sko{\v{c}}aj, Danijel},
  booktitle={Proc. IEEE/CVF Winter Conf. Appl. Comput. Vis.},
  pages={2164--2172},
  year={2024}
}

@article{pointad,
  title={{PointAD}: Comprehending {3D} Anomalies from Points and Pixels for Zero-shot {3D} Anomaly Detection},
  author={Zhou, Qihang and Yan, Jiangtao and He, Shibo and Meng, Wenchao and Chen, Jiming},
  journal={Proc. Adv. Neural Inf. Process. Syst.},
  volume={37},
  pages={84866--84896},
  year={2024}
}

@inproceedings{pointclipv2,
  title={{PointCLIP V2}: Prompting {CLIP} and {GPT} for Powerful {3D} Open-world Learning}, 
  author={Zhu, Xiangyang and others},
  booktitle = {Proc. IEEE/CVF Int. Conf. Comput. Vis.},
  pages     = {2639--2650},
  year      = {2023}
}

@InProceedings{distillationad,
author    = {Deng, Hanqiu and Li, Xingyu},
title     = {Anomaly Detection via Reverse Distillation From One-Class Embedding},
booktitle={Proc. IEEE/CVF Conf. Comput. Vis. Pattern Recognit.},
year      = {2022},
pages     = {9737--9746}}

@inproceedings{lsfa,
  title={Self-supervised feature adaptation for {3D} industrial anomaly detection},
  author={Tu, Yuanpeng and others},
  booktitle={Proc. Eur. Conf. Comput. Vis.},
  pages={75--91},
  year={2024},
}

@inproceedings{adnas,
  title={Revisiting multimodal fusion for {3D} anomaly detection from an architectural perspective},
  author={Long, Kaifang and Xie, Guoyang and Ma, Lianbo and Liu, Jiaqi and Lu, Zhichao},
  booktitle={Proc. AAAI Conf. Artif. Intell.},
  volume={39},
  number={12},
  pages={12273--12281},
  year={2025}
}

@inproceedings{3dst,
  title={Anomaly detection in {3D} point clouds using deep geometric descriptors},
  author={Bergmann, Paul and Sattlegger, David},
  booktitle={Proc. IEEE/CVF Winter Conf. Appl. Comput. Vis.},
  pages={2613--2623},
  year={2023}
}

@InProceedings{shapeguided,
  title = 	 {Shape-Guided Dual-Memory Learning for 3{D} Anomaly Detection},
  author =       {Chu, Yu-Min and Liu, Chieh and Hsieh, Ting-I and Chen, Hwann-Tzong and Liu, Tyng-Luh},
  booktitle = {Proc. Int. Conf. Mach. Learn.},
  pages = 	 {6185--6194},
  year = 	 {2023},
  editor = 	 {Krause, Andreas and Brunskill, Emma and Cho, Kyunghyun and Engelhardt, Barbara and Sabato, Sivan and Scarlett, Jonathan},
  volume = 	 {202},
}

@article{fpfh,
  title={An empirical investigation of {3D} anomaly detection and segmentation},
  author={Horwitz, Eliahu and Hoshen, Yedid},
  journal={arXiv preprint arXiv:2203.05550},
  year={2022}
}

@inproceedings{g2sf,
  title={{G2SF}: Geometry-Guided Score Fusion for Multimodal Industrial Anomaly Detection},
  author={Tao, Chengyu and Cao, Xuanming and Du, Juan},
  booktitle={Proc. IEEE Int. Conf. Comput. Vis.},
  pages={20551--20560},
  year={2025}
}

@inproceedings{aaclip,
  title     = {{AA-CLIP}: Enhancing Zero-Shot Anomaly Detection via Anomaly-Aware {CLIP}},
  author={Ma, Wenxin and others},
  booktitle={Proc. IEEE/CVF Conf. Comput. Vis. Pattern Recognit.},
  pages     = {4744--4754},
  year      = {2025}
}

@inproceedings{adaptclip,
  title     = {{AdaptCLIP}: Adapting {CLIP} for Universal Visual Anomaly Detection},
  author={Gao, Bin-Bin and others},
  booktitle = {Proc. AAAI Conf. Artif. Intell.},
  volume    = {40},
  number    = {6},
  pages     = {4095--4103},
  year      = {2026},
}

@inproceedings{radar,
author={Miao, Bingchen and others},
title = {Robust Modality-Incomplete Anomaly Detection: A Modality-Instructive Framework with Benchmark},
year = {2025},
booktitle = {Proc. ACM Int. Conf. Multimed.},
pages = {7317–7326},
numpages = {10},
}

@article{muscv2,
author={Li, Xurui and Xue, Feng and Zhou, Yu},
  journal={IEEE Trans. Pattern Anal. Mach. Intell.}, 
title={ {MuSc-V2}: Zero-Shot Multimodal Industrial Anomaly Classification and Segmentation With Mutual Scoring of Unlabeled Samples},
year={2026},
volume={48},
number={9},
pages={10713-10727},
}

@article{depth2d2,
title = {Incomplete multimodal industrial anomaly detection via cross-modal distillation},
journal={Inf. Fusion},
volume = {126},
pages = {103572},
year = {2026},
issn = {1566-2535},
author = {Wenbo Sui and Daniel Lichau and Josselin Lefèvre and Harold Phelippeau},
}

\begin{IEEEbiography}[{\includegraphics[width=1in,height=1.25in,clip,keepaspectratio]{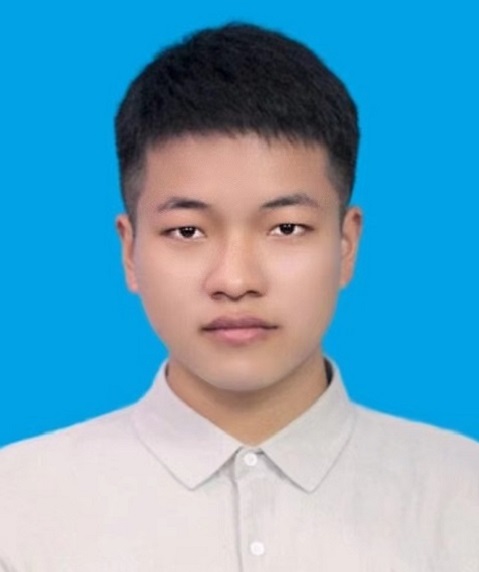}}]{Zhe Zhang}
	received the B.S. degree from the College of Information Science and Engineering, Northeastern University, China, in 2021. He is currently working toward a Ph.D. degree in the State Key Laboratory of Synthetical Automation for Process Industries, Northeastern University, Shenyang, China. He has published in leading venues such as IEEE TPAMI, ICML, and CVPR. His research interests include computer vision and deep learning, with an emphasis on anomaly detection, domain adaptation, zero-shot learning, and multimodal learning.
\end{IEEEbiography}

\begin{IEEEbiography}[{\includegraphics[width=1in,height=1.25in,clip,keepaspectratio]{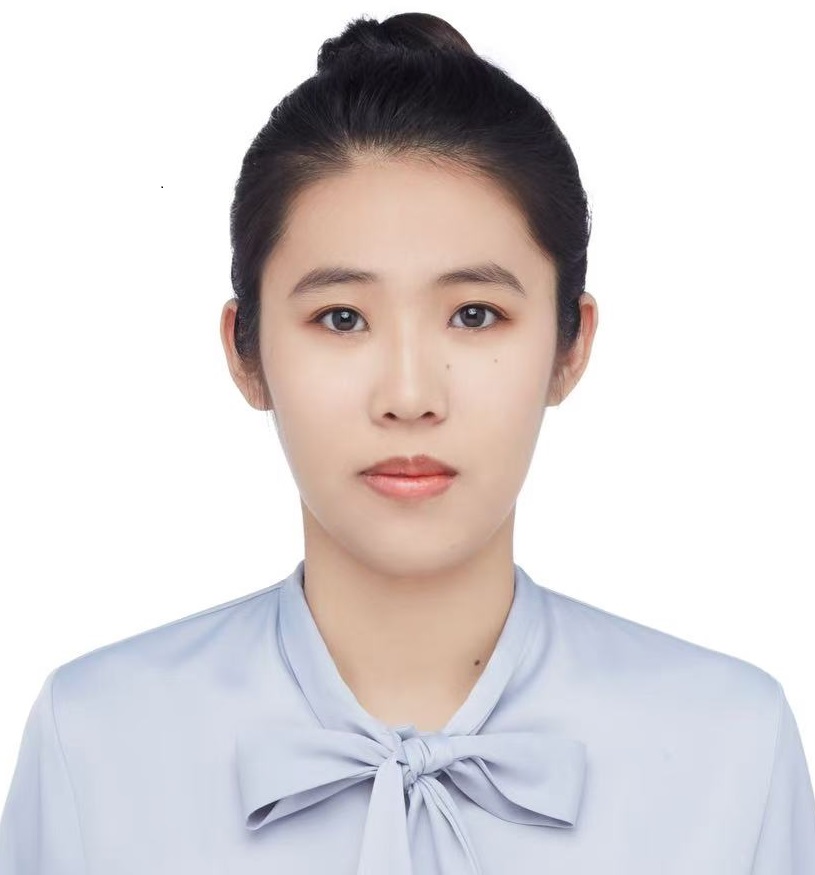}}]{Mingxiu Cai} received the M.S. degree from the School of Computer Science, Nanjing Audit University, China, in 2024.
	 She is currently working toward a Ph.D. degree in the State Key Laboratory of Synthetical Automation for Process Industries, Northeastern University, Shenyang, China. Her current research interests include computer vision, deep learning, multi-modal learning, and their applications in industrial fields.
\end{IEEEbiography}

\begin{IEEEbiography}[{\includegraphics[width=1in,height=1.25in,clip,keepaspectratio]{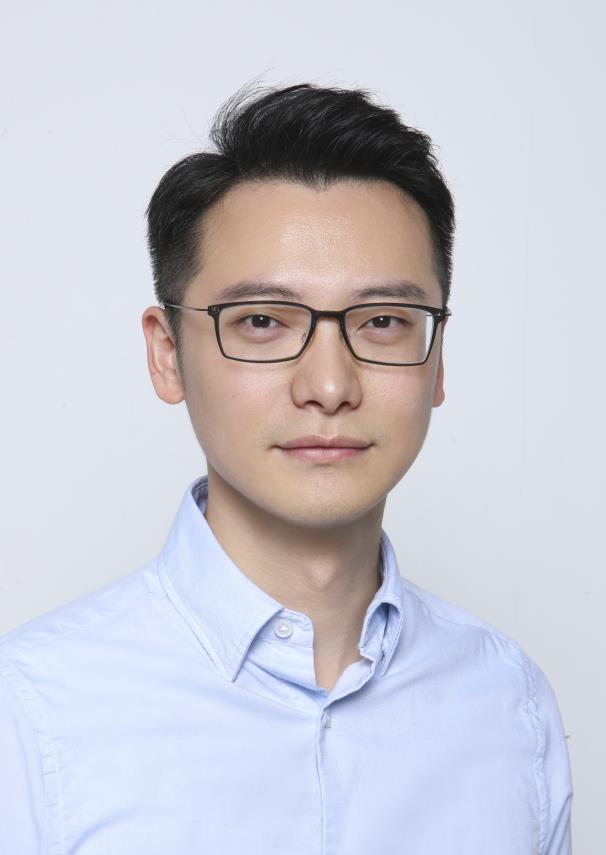}}]{Gaochang Wu}(Member, IEEE)
received the B.E. and M.S. degrees in mechanical engineering from Northeastern University, Shenyang, China, in 2013 and 2015, respectively, and the Ph.D. degree in control theory and control engineering from Northeastern University, Shenyang, China, in 2020. He is currently an associate professor in the State Key Laboratory of Synthetical Automation for Process Industries, Northeastern University. He was selected for the 2022-2024 Youth Talent Support Program of the Chinese Association of Automation. His current research interests include multimodal perception and recognition, light field imaging and processing, and computer vision in industrial scenarios.
\end{IEEEbiography}

\begin{IEEEbiography}[{\includegraphics[width=1in,height=1.25in,clip,keepaspectratio]{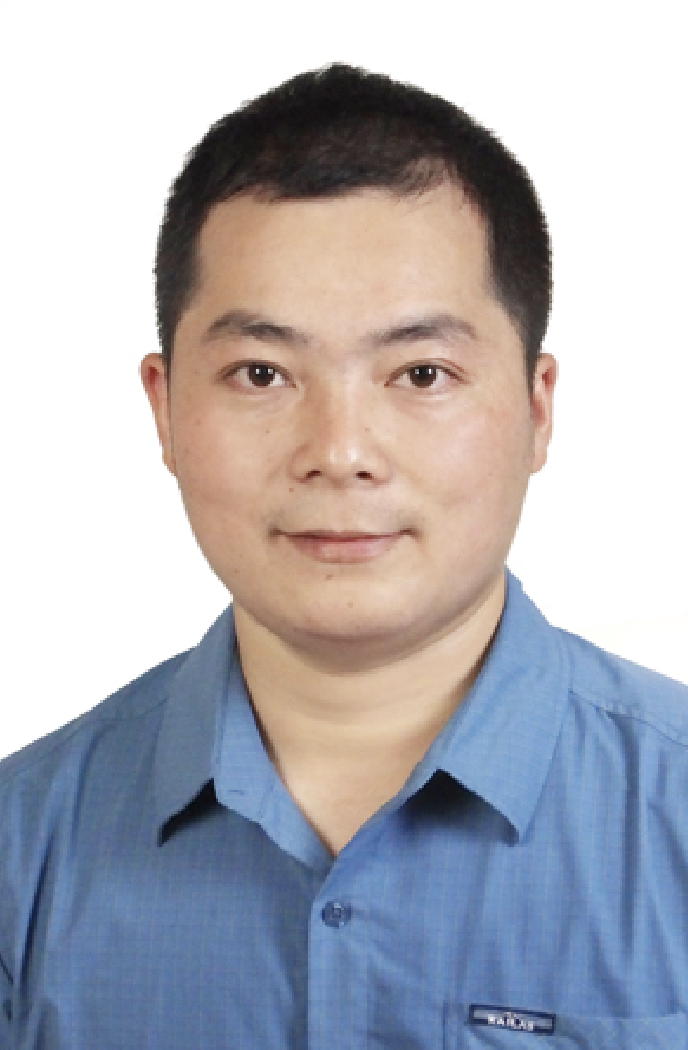}}]{Jing Zhang} (Senior Member, IEEE) is currently a professor at the School of Computer Science, Wuhan University, Wuhan, China. He previously served as a Research Fellow at the School of Computer Science, The University of Sydney. He has published over 100 papers in leading venues such as CVPR, ICCV, NeurIPS, IEEE TPAMI, and IJCV, with research focused on computer vision and deep learning. He is an Area Chair for NeurIPS and ICPR, a Senior Program Committee member for AAAI and IJCAI, and a guest editor for IEEE TBD, while also regularly reviewing for top-tier journals and conferences.
\end{IEEEbiography}

\begin{IEEEbiography}[{\includegraphics[width=1in,height=1.25in,clip,keepaspectratio]{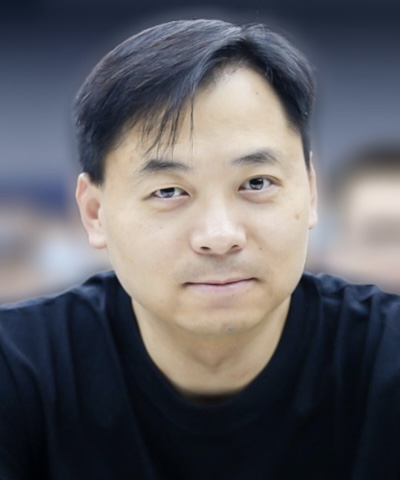}}]{Dacheng Tao} (Fellow, IEEE) is currently a Distinguished University Professor in the College of Computing \& Data Science at Nanyang Technological University. He mainly applies statistics and mathematics to artificial intelligence and data science, and his research is detailed in one monograph and over 200 publications in prestigious journals and proceedings at leading conferences, with best paper awards, best student paper awards, and test-of-time awards. His publications have been cited over 112K times and he has an h-index of 160+ on Google Scholar. He received the 2015 and 2020 Australian Eureka Prize, the 2018 IEEE ICDM Research Contributions Award, and the 2021 IEEE Computer Society McCluskey Technical Achievement Award. He is a Fellow of the Australian Academy of Science, AAAS, ACM and IEEE.
\end{IEEEbiography}

\begin{IEEEbiography}[{\includegraphics[width=1in,height=1.25in,clip,keepaspectratio]{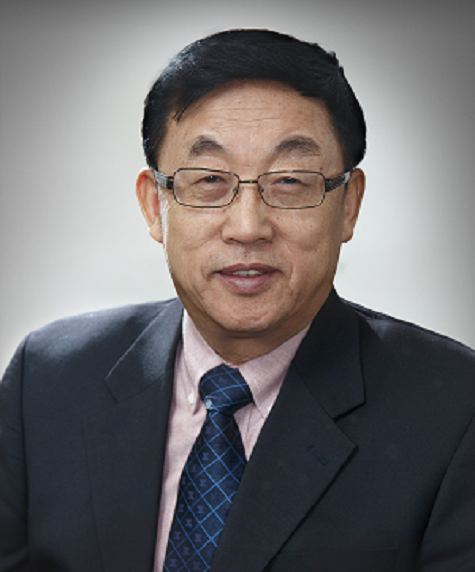}}]{Tianyou Chai}
	(Life Fellow, IEEE) received the Ph.D. degree in control theory and engineering from Northeastern University, Shenyang, China, in 1985. He became a Professor at Northeastern University in 1988. He is the Founder and the Director of the Center of Automation, Northeastern University, which became the National Engineering and Technology Research Center and the State Key Laboratory. He was the Director of the Department of Information Science, National Natural Science Foundation of China, from 2010 to 2018. He has developed control technologies with applications to various industrial processes. He has published more than 320 peer-reviewed international journal articles. His current research interests include modeling, control, optimization, and integrated automation of complex industrial processes.
	
	Dr. Chai is a member of the Chinese Academy of Engineering and a Fellow of the International Federation for Automatic Control (IFAC). His paper titled “Hybrid intelligent control for optimal operation of shaft furnace roasting process” was selected as one of the three best papers for the Control Engineering Practice Paper Prize for the term 2011–2013. For his contributions, he has won five prestigious awards of the National Natural Science, the National Science and Technology Progress, and the National Technological Innovation, the 2007 Industry Award for Excellence in Transitional Control Research from IEEE Multi-Conference on Systems and Control, and the 2017 Wook Hyun Kwon Education Award from the Asian Control Association. 
\end{IEEEbiography}

\begin{IEEEbiography}[{\includegraphics[width=1in,height=1.25in,clip,keepaspectratio]{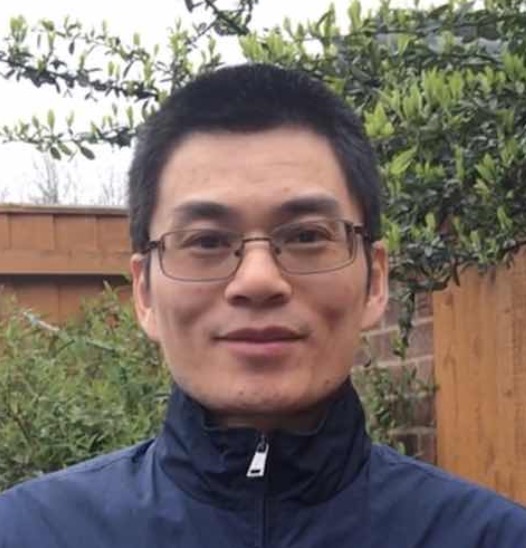}}]{Xiatian Zhu} received the Ph.D. degree from the Queen Mary University of London, London, U.K. He was a Research Scientist with Samsung AI Centre, Cambridge, U.K. He is currently a Reader (Associate Professor) with the Surrey Institute for People-Centred Artificial Intelligence and also with the Centre for Vision, Speech and Signal Processing, University of Surrey, Guildford, U.K. His research interests include computer vision and machine learning. He was the recipient of the Sullivan Doctoral Thesis Prize 2016.
\end{IEEEbiography}

\end{document}